\documentclass{article}

\usepackage{iclr2027_conference,times}
\iclrfinalcopy
\usepackage[utf8]{inputenc}
\usepackage[T1]{fontenc}
\usepackage{hyperref}
\usepackage{url}
\usepackage{booktabs, multirow}
\usepackage{amsmath}
\usepackage{amsfonts}
\usepackage{graphicx}
\usepackage{microtype}
\usepackage{xcolor}
\usepackage{multirow}
\usepackage{subcaption}
\usepackage{listings}
\usepackage{makecell}
\usepackage{longtable}
\usepackage{pifont}

\usepackage[table]{xcolor}

\usepackage[most]{tcolorbox}
\usepackage{graphicx}

\newtcolorbox{sellingpointbox}{
  colback=blue!10!white,
  colframe=blue!60!black,
  boxrule=0.7pt,
  arc=2pt,
  left=6pt,
  right=6pt,
  top=5pt,
  bottom=5pt
}

\newtcolorbox{keyequation}{
  colback=blue!8!white,
  colframe=blue!55!black,
  boxrule=0.6pt,
  arc=2pt,
  left=5pt,
  right=5pt,
  top=0pt,
  bottom=0pt,
  before skip=2pt,
  after skip=2pt,
before upper={
  \setlength{\abovedisplayskip}{2pt}
  \setlength{\belowdisplayskip}{2pt}
  \setlength{\abovedisplayshortskip}{2pt}
  \setlength{\belowdisplayshortskip}{2pt}
}
}

\newtcolorbox{appeq}{
  colback=green!8!white,
  colframe=green!55!black,
  boxrule=0.6pt,
  arc=2pt,
  left=5pt,
  right=5pt,
  top=3pt,
  bottom=3pt
}

\title{Curves, Not Points: Compact Structured Curve Approximation for Engagement Dynamics}

\author{
  Ashish Kumar \\
  Penn State University \\
  \texttt{azk640@psu.edu}
  \And
  Vasu Sharma \\
  PocketFM \\
  \texttt{vasu.sharma@pocketfm.com}
  \And
  Gang Tan \\
  Penn State University \\
  \texttt{gtan@psu.edu}
}

\begin{document}
\maketitle
\thispagestyle{fancy}
\lhead{}

\begin{abstract}
Predicting complete video-engagement trajectories requires choosing
an appropriate representation, ranging from independent pointwise
neural networks to time-series models. We show that structured curves
whose coordinates are learned from evolving video representations
outperform these alternatives by combining the geometric structure
of engagement trajectories with the predictive power of neural networks.
Our framework selects parameterized curve families and jointly optimizes their composition. We model audience occupancy of videos by combining
cumulative joining and exiting curves, with a causal GRU predicting
exit-curve coordinates from evolving video representations.
Our structured representation outperforms pointwise neural networks,
shared along-curve predictors, and established time-series and
event-time methods. We further demonstrate its effectiveness in
online prediction and session-union occupancy settings, and its
robustness to cross-audience transfer through watch-style conditioning.
Together, these results establish structured curves as an accurate,
flexible, and transferable representation of video engagement.
\end{abstract}

\begin{figure*}[h]
    \centering
    \includegraphics[width=\textwidth]{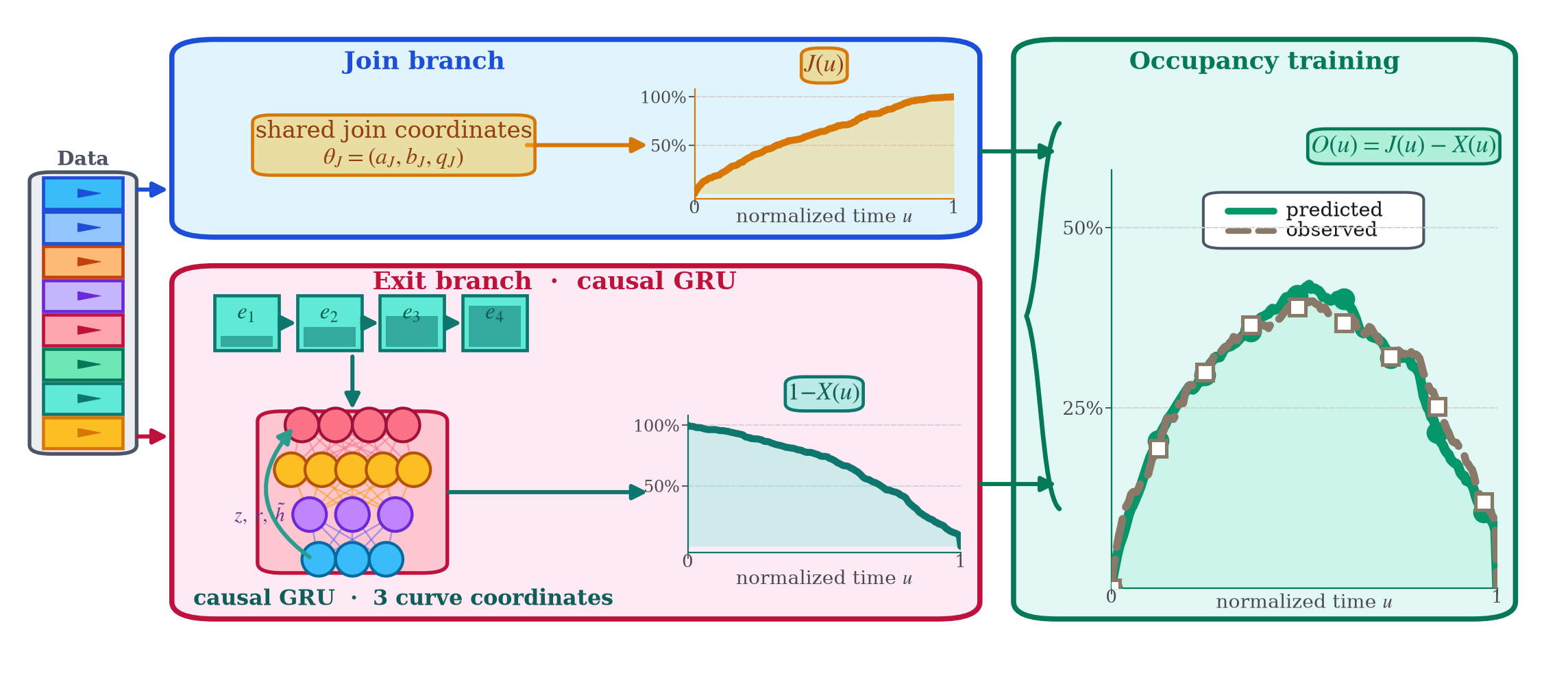}
\caption{Overview of our structured engagement prediction framework.}
    \label{fig:overview-live}
\end{figure*}

\section{Introduction}
\label{sec:introduction}

Online video engagement is central to content evaluation and recommendation.
Netflix identifies viewing engagement as its best proxy for member enjoyment
and links it to retention, acquisition, revenue, and profit
\cite{netflix2025we}. This is particularly consequential for professionally
produced content, where production is expensive and successful programs
can attract global audiences \cite{dunleavy2026creative}.
Engagement also drives video discovery: platforms such as YouTube rely on
personalized recommendation systems \cite{davidson2010youtube}, while
industrial recommendation research increasingly emphasizes watch-time
prediction \cite{zhao2024counteracting}.
Predicting how viewer engagement evolves throughout a video is therefore
important for understanding not only whether content attracts viewers,
but also how effectively it sustains their attention.

The central challenge in predicting complete engagement trajectories is
choosing an appropriate representation. Possible approaches include
independent neural networks that predict engagement at fixed time points,
a shared neural network that predicts values along the curve, or
established time-series and event-time models. We show that a
\emph{structured curve representation conditioned on evolving video
representations} outperforms these alternatives. The key intuition is
that engagement trajectories exhibit common geometric structure that
can be captured by parameterized curves, while neural networks can learn their parameters from evolving video content.
Our methodology therefore searches a library of candidate curve families,
learns their coordinates using neural networks, and selects the best
combination through joint optimization. For interactive live streams,
we separately model cumulative viewer joining and exiting, whose
difference gives audience occupancy (Fig.~\ref{fig:overview-live}).
A causal GRU predicts exit-curve coordinates from time-stamped video
representations, combining the geometric structure of engagement
trajectories with the predictive power of neural networks. We further evaluate our approach in online prediction, session-union occupancy, and cross-audience transfer settings to assess its flexibility and robustness.

\paragraph{Contributions.}
Our main contributions are:
\begin{itemize}
    \item \textbf{Structured engagement prediction.}
    On KuaiLive-M3, our structured curve representation outperforms
    independent pointwise neural networks, shared along-curve models,
    and established time-series and event-time baselines achieving a $5.51\%$ mean IAE error and $56.3\%$ $I_5$ coverage.

\item \textbf{Extensions to alternative prediction settings.}
Our approach extends to online prediction with uncertain video duration
and session-union occupancy accounting for intermediate departures
and re-entries, outperforming baselines with $5.87\%$ mean IAE
and $7.65\%$ mean sup-norm error, respectively.

    \item \textbf{Robustness to cross-audience transfer.}
    We demonstrate that structured curves can transfer
    engagement patterns between disjoint viewer populations,
    an important capability when predicting engagement across
    different audiences. We report a superior $1.90\%$ mean IAE error outperforming competing baselines.
\end{itemize}

\section{Related Work}
\label{sec:relatedwork}

Among methods closest to our prediction setting, we compare against three
representative time-series and event-time models. DeepTime
\cite{woo2023learning} is a time-series forecasting method that represents a
signal using a learned neural basis and adapts series-specific coefficients to
predict future values. Deep Survival Machines (DSM)
\cite{nagpal2021deep} models conditional time-to-event distributions using
covariate-dependent mixtures of parametric survival distributions.
Dynamic-DeepHit \cite{lee2019dynamic} uses recurrent representations of
longitudinal covariates to dynamically predict event-time risks.

Related video recommendation research uses watch time for supervision and
ranking \cite{zhao2019recommending}, develops watch-time predictors and
behavioral models \cite{lin2023tree,anwer2025predicting}, and addresses
duration bias, noisy feedback, and causal or counterfactual engagement
estimation \cite{zhan2022deconfounding,zheng2022dvr,
quan2023alleviating,zhang2023leveraging,zhao2023uncovering,
zhao2024counteracting,liu2026relative,jin2026invariant}.
Unlike our work, these studies primarily target watch-time estimation
or recommendation rather than complete engagement trajectories. Audience retention has also been studied empirically
\cite{altman2019measuring,krishnan2012video,
balachandran2002characterizing}, while functional data analysis
provides general methods for representing complete curves
\cite{ramsay1997functional}. Our formulation is related to classical
survival analysis \cite{kaplan1958nonparametric,
andersen2012statistical,klein2003survival,lin2002modeling,
weibull1951statistical}, although our curve families serve as
functional approximators, with parameter estimation related to
nonlinear least-squares methods
\cite{marquardt1963algorithm,kaltenbach2022levenberg}. Finally, prior live-streaming research models evolving audiences
and room representations primarily for recommendation
\cite{zhang2021deep,gao2023live,guo2026room}.
KuaiLive-M3 \cite{guo2026kuailive} provides the multimodal
live-stream data used in our evaluation.

\section{Methodology}
\label{sec:methodology}

\paragraph{Structured Curve Prediction.}
Our central idea is to represent complete engagement trajectories
using parametric curve families whose coordinates
are learned from observed video content, rather than predicting engagement independently at each time point. For a video (or live-stream room) $r$ of duration $L_r$, let $u=t/L_r\in[0,1]$ denote normalized time, and let
$N_r$ be the number of distinct viewers.
For viewer $i$, let $u^{\mathrm{in}}_{ir}$ and
$u^{\mathrm{out}}_{ir}$ denote their first entry and final
departure times, respectively. We define cumulative joining,
cumulative exiting, and occupancy as
\begin{keyequation}
\begin{align}
J_r(u)
&=\frac{1}{N_r}\sum_{i=1}^{N_r}
\mathbf{1}[u^{\mathrm{in}}_{ir}\leq u],\\
X_r(u)
&=\frac{1}{N_r}\sum_{i=1}^{N_r}
\mathbf{1}[u^{\mathrm{out}}_{ir}\leq u],\\
O_r(u)&=J_r(u)-X_r(u).
\end{align}
\end{keyequation}

Both $J_r$ and $1-X_r$ have common monotone geometric
structure, motivating their approximation by compact
curve families. We consider a library of approximately
$30$ parametric functions $F(u;\theta)$
(Appendix~\ref{app:curve-families}), treating them as
functional approximators rather than exact survival laws.
For each candidate family, we model joining using shared
coordinates $\theta_J$, and complementary exiting using
coordinates predicted by a GRU $g_\phi$ from the observed video-representation history $e_{r,\leq u}$:
\begin{keyequation}
\begin{align}
\widehat J_r(u)
&=1-F_J(u;\theta_J),\\
1-\widehat X_r(u)
&=F_X\bigl(u;g_\phi(e_{r,\leq u})+b\bigr),\\
\widehat O_r(u)
&=\widehat J_r(u)-\widehat X_r(u).
\label{eq:structured-prediction}
\end{align}
\end{keyequation}

We first train all candidate families independently for
$J$ and $1-X$ on the training split, retaining sets
$\mathcal F_J$ and $\mathcal F_X$ of the best-performing
families with nearly indistinguishable validation errors.
We then jointly train every combination in
$\mathcal F_J\times\mathcal F_X$ using
\begin{keyequation}
\begin{equation}
\mathcal L_{\mathrm{joint}}
=
\mathcal L_O
+\lambda_J\mathcal L_J
+\lambda_X\mathcal L_X
+\lambda_{\mathrm{ord}}\mathcal L_{\mathrm{ord}},
\label{eq:joint-loss}
\end{equation}
\end{keyequation}
where $\mathcal L_O,\mathcal L_J,\mathcal L_X$
are mean absolute trajectory losses, and
$\mathcal L_{\mathrm{ord}}
=\mathbb E_{r,u}[\max\{0,\widehat X_r(u)-\widehat J_r(u)\}]$
penalizes exits exceeding joins. We select the combination
with the lowest validation occupancy sup-norm error and
evaluate it on the held-out test split. On fixing the curve family, we then investigate class-conditioned variants. For a partition $\mathcal C$ into content-creator or
behavioral watch-style classes, we fit separate curve
coordinates for each class and combine their predictions
using class proportions $\pi_c$:
\begin{keyequation}
\begin{equation}
\widehat Y_r(u)=\sum_{c\in\mathcal C}\pi_c\,\widehat Y_{r,c}(u),
\qquad Y\in\{J,1-X\}.
\end{equation}
\end{keyequation}
The class-free model corresponds to a single class.
The effect of class conditioning is evaluated separately
in Section~\ref{sec:class-conditioning} and Section~\ref{subsec:cross-audienceTransfer}.

\paragraph{Curve-Level Error Metrics.}
For a trajectory $Y$ and its prediction $\widehat Y$,
we measure integrated absolute error and sup-norm error:
\begin{keyequation}
\begin{equation}
E_{\mathrm{IAE}}=100\int_0^1|Y(u)-\widehat Y(u)|\,du,
\qquad
E_{\mathrm{sup}}=100\sup_{u\in[0,1]}|Y(u)-\widehat Y(u)|.
\label{eq:iae}
\end{equation}
\end{keyequation}
IAE equals the average pointwise absolute error over
normalized time (Appendix~\ref{app:iae-average-error}).
For an evaluation set $\mathcal D$, we also report
\begin{keyequation}
\begin{equation}
I_\tau=\frac{100}{|\mathcal D|}\sum_{d\in\mathcal D}\mathbf{1}[E_{\mathrm{IAE},d}\leq\tau],
\qquad
C_\tau=\frac{100}{|\mathcal D|}\sum_{d\in\mathcal D}\mathbf{1}[E_{\mathrm{sup},d}\leq\tau].
\label{eq:iae-coverage}
\end{equation}
\end{keyequation}
Thus, $I_\tau$ measures coverage within $\tau$ percentage
points of average error, while $C_\tau$ requires the
entire trajectory to remain within that tolerance.

\paragraph{Selected Curve Family.}
Applying this methodology to KuaiLive-M3
\cite{guo2026kuailive}, we select
the three-parameter cure-Kumaraswamy family for both
joining and complementary exiting:
\begin{keyequation}
\begin{equation}
K(u;a,b,q)
=q+(1-q)(1-u^a)^b,
\qquad a,b>0,\quad q\in[0,1].
\label{eq:cure-kumar}
\end{equation}
\end{keyequation}
The resulting occupancy predictor is
\begin{keyequation}
\begin{equation}
\widehat O_r(u)
=
1-K(u;\theta_J)
+
K\bigl(u;g_\phi(e_{r,\leq u})+b\bigr)-1.
\end{equation}
\end{keyequation}


\section{Experiments and Results.}
\label{sec:experiments}

We evaluate structured curves on the KuaiLive-M3 dataset comparing against neural and time-series baselines, and study curve selection, component ablations, duration robustness, and geometric validity.
\subsection{Structured Curves Representation VS Other Retention Representations.}
\label{sec:rq-live-prediction}

We compare our structured curve representation against three
baseline representation paradigms on KuaiLive-M3. First,
\emph{independent pointwise} models use $N$ separate neural
networks (MLP, RNN, or GRU), each predicting engagement at
a fixed timestamp. Second, \emph{shared along-curve} models
use a single neural network to parameterize the entire
engagement curve. Third, \emph{time-series and event-time}
methods include DeepTime, DSM, and Dynamic-DeepHit.
Table~\ref{tab:live-baselines} reports their performance.

Our structured representation outperforms all baselines,
achieving the lowest mean $E_{\mathrm{IAE}}$ ($5.51\%$)
and mean $E_{\mathrm{sup}}$ ($13.63\%$), and the highest
$I_5$ coverage ($56.3\%$). Among independent pointwise predictors, GRUs outperform MLPs and RNNs, with the lowest IAE
attained at $N=10$ and $N=100$; performance deteriorates
for larger $N$, potentially due to the limited training data for increasing parameter count. 
Shared along-curve neural networks generally underperform
independent pointwise predictors, potentially due to their
smaller parameter counts and consequently lower model capacity.
Time-series and event-time baselines perform worse: DeepTime is content-agnostic, while DSM and Dynamic-DeepHit, despite using video representations, model event-time distributions rather than occupancy directly, requiring additional reconstruction which loses accuracy (see Appendix \ref{app:wellposedness-timeseries} for a more in-depth discussion). The key message is as follows:

\begin{sellingpointbox}
\noindent
\textcolor{blue!70!black}{\textbf{Audience engagement represented as a structured curve of time, conditioned on evolving video representations outperforms all other representation baselines.}}
\end{sellingpointbox}


\definecolor{livepw}{HTML}{93C5FD}
\definecolor{liveac}{HTML}{FCD34D}
\definecolor{livets}{HTML}{C4B5FD}
\definecolor{liveours}{HTML}{6EE7B7}

\definecolor{livepw}{HTML}{93C5FD}
\definecolor{liveac}{HTML}{FCD34D}
\definecolor{livets}{HTML}{C4B5FD}
\definecolor{liveours}{HTML}{6EE7B7}

\begin{table}[t]
\centering
\caption{Comparison of structured curve prediction against baseline representations. Lower mean \(E_{\mathrm{IAE}}\) and mean \(E_{\mathrm{sup}}\) are better;
higher \(I_5\) is better. (Best scores in bold, second-best underlined.)}
\label{tab:live-baselines}
\small
\setlength{\tabcolsep}{5pt}

\begin{tabular}{lccccc}
\toprule
\textbf{Group}
& \textbf{Method}
& \(\mathbf{\textbf{mean }E_{\mathrm{IAE}}}\)
& \(\mathbf{\textbf{mean }E_{\mathrm{sup}}}\)
& \(\mathbf{I_5}\)
& \textbf{\# Params.} \\
\midrule

\rowcolor{livepw!45}
& MLP (\(N=10\))
& 16.20\% & 26.20\% & 12.0\% & 83,890 \\
\rowcolor{livepw!45}
& RNN (\(N=10\))
& 6.40\% & 15.80\% & 43.0\% & 125,490 \\
\rowcolor{livepw!45}
& GRU (\(N=10\))
& \underline{6.00\%} & \underline{14.90\%} & \underline{49.0\%} & 373,810 \\
\rowcolor{livepw!45}
& GRU (\(N=100\))
& \underline{6.00\%} & 19.60\% & 48.0\% & 3,738,100 \\
\rowcolor{livepw!45}
& GRU (\(N=500\))
& 6.10\% & 22.40\% & 46.0\% & 18,690,500 \\
\rowcolor{livepw!45}
\multirow{-6}{*}{\shortstack[l]{\textit{Independent}\\\textit{pointwise}\\\textit{neural network}}}
& GRU (\(N=3000\))
& 6.40\% & 25.80\% & 37.0\% & 112,143,000 \\

\midrule

\rowcolor{liveac!45}
& MLP
& 16.26\% & 26.10\% & 12.3\% & 8,389 \\
\rowcolor{liveac!45}
& RNN
& 6.80\% & 19.30\% & 33.5\% & 12,549 \\
\rowcolor{liveac!45}
\multirow{-3}{*}{\shortstack[l]{\textit{Shared neural}\\\textit{network along}\\\textit{curve}}}
& GRU
& 6.39\% & 18.20\% & 41.4\% & 37,381 \\

\midrule

\rowcolor{livets!45}
& DeepTime
& 8.31\% & 15.59\% & 32.5\% & 6922 \\
\rowcolor{livets!45}
& DSM
& 12.08\% & 25.64\% & 14.9\% & 20,772 \\
\rowcolor{livets!45}
\multirow{-3}{*}{\shortstack[l]{\textit{Time-series \&}\\\textit{event-time}}}
& Dynamic-DeepHit
& 12.88\% & 27.10\% & 10.4\% & 455,244 \\

\midrule

\rowcolor{liveours!45}
\textit{\textbf{Structured curves (ours)}}
& \makecell{cure-Kumaraswamy \\ $\times$ cure-Kumaraswamy}
& \textbf{5.51\%}
& \textbf{13.63\%}
& \textbf{56.3\%}
& 37,452 \\

\bottomrule
\end{tabular}
\end{table}

\subsection{Structured Curve Family Selection.}
\label{app:live-model-selection}

\begin{figure*}[t]
    \centering
    \begin{subfigure}[t]{0.32\textwidth}
        \centering
        \includegraphics[width=\linewidth]{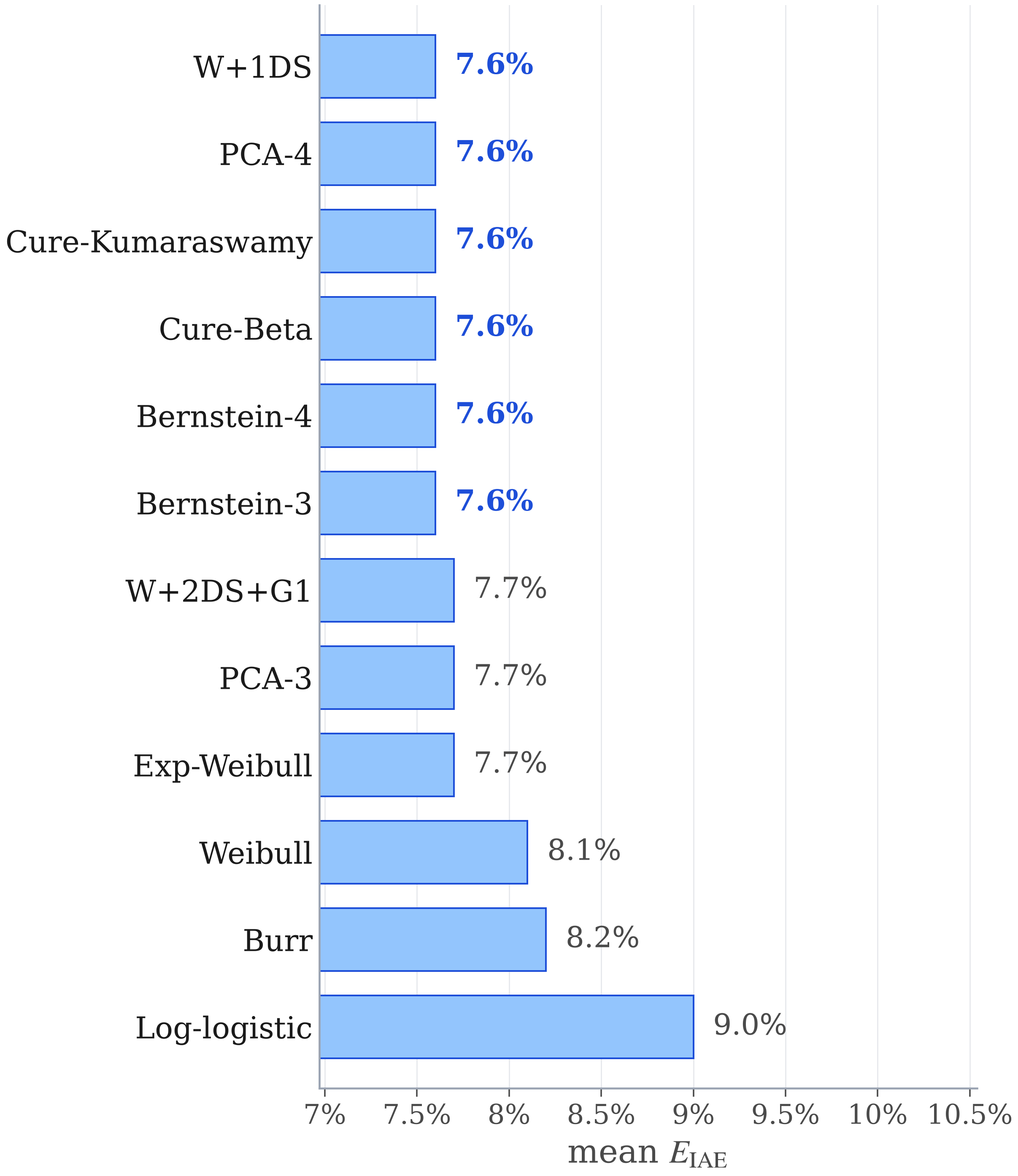}
        \caption{Joining ($J$).}
        \label{fig:app-live-j-family}
    \end{subfigure}
    \hfill
    \begin{subfigure}[t]{0.32\textwidth}
        \centering
        \includegraphics[width=\linewidth]{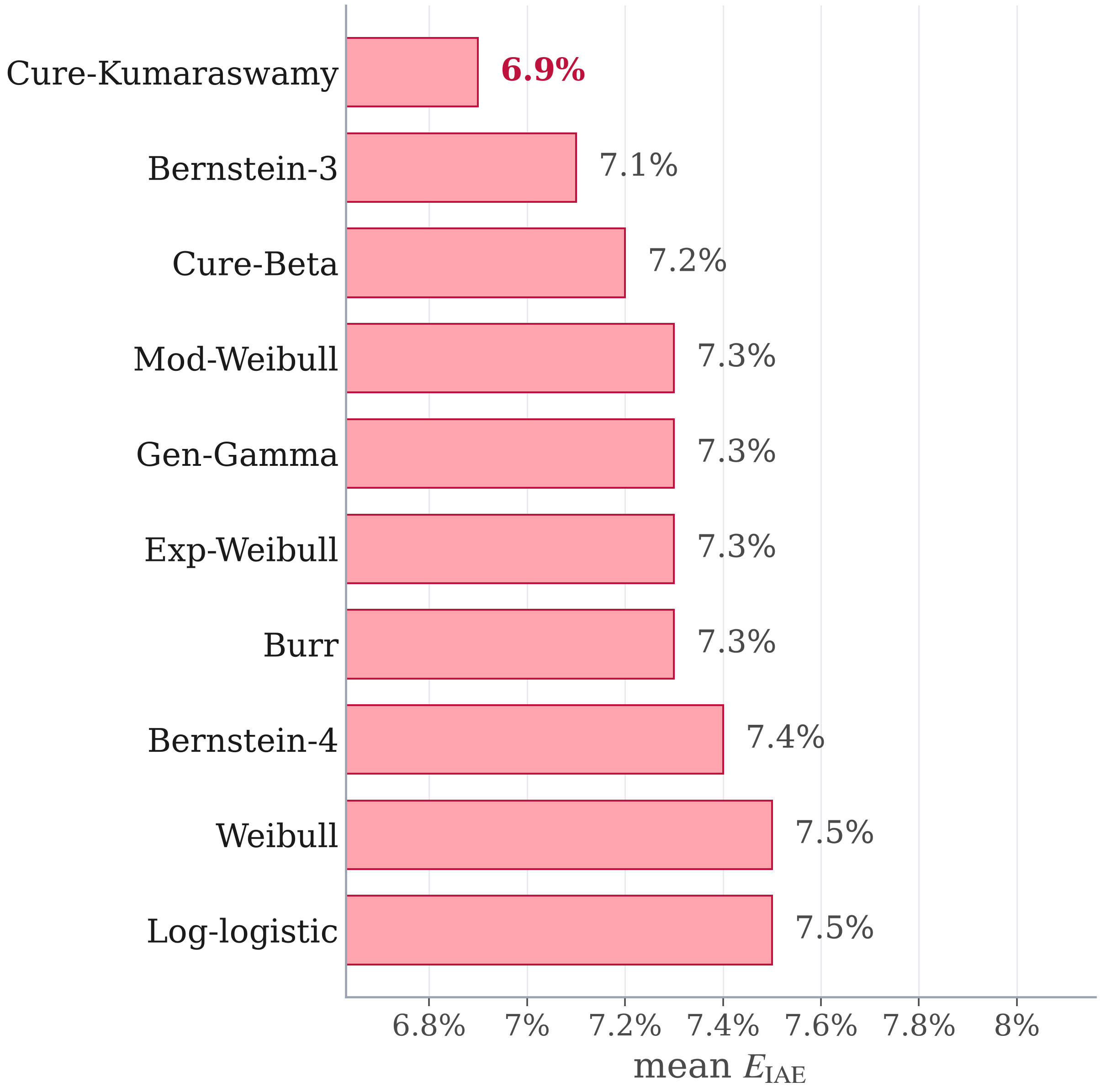}
        \caption{Complementary exiting ($1-X$).}
        \label{fig:app-live-x-family}
    \end{subfigure}
    \hfill
    \begin{subfigure}[t]{0.32\textwidth}
        \centering
        \includegraphics[width=\linewidth]{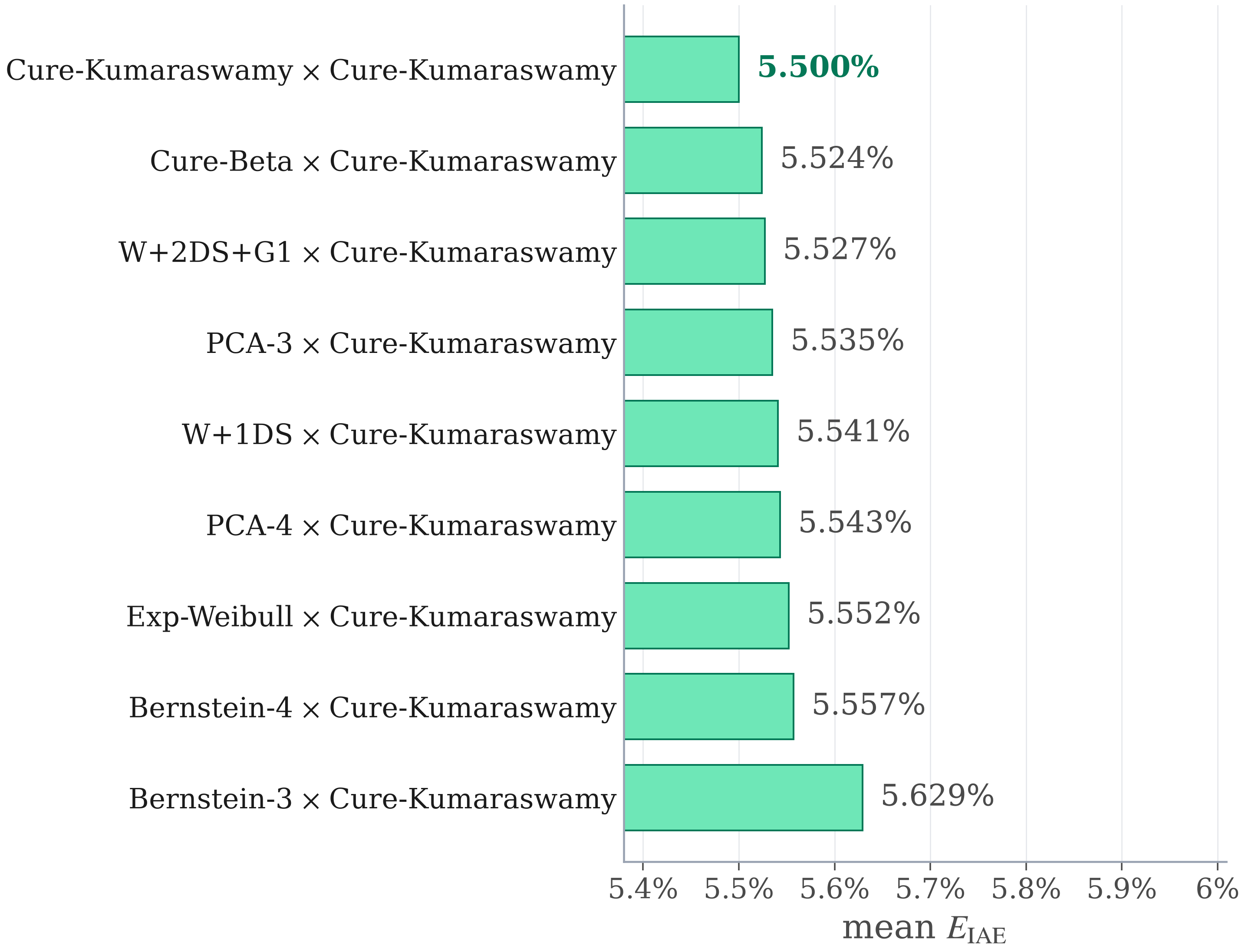}
        \caption{Joint occupancy ($O=J-X$).}
        \label{fig:app-live-joint-family}
    \end{subfigure}
    \caption{Structured Curve-Family Selection: Mean $E_{\text{IAE}}$ for $J$, $1-X$, and jointly trained $O$ on the validation split.}
    \label{fig:app-live-family-selection}
\end{figure*}

In order to pick our curve templates, we evaluated all candidate curve families from Appendix~\ref{app:curve-families} for joining dynamics $J$ and complementary exiting dynamics $1-X$ on the validation split and report the top-performing families for each in Fig.~\ref{fig:app-live-family-selection}. For $J$, we pick $9$ families (Cure-Kumaraswamy, Cure-Beta, W+2DS+G1, Exp-Weibull, PCA-3, W+1DS, PCA-4, Bernstein-3, and Bernstein-4) with nearly indistinguishable errors, whereas Cure-Kumaraswamy is clearly preferred for $1-X$. We then jointly optimize all $9$ combinations for occupancy $O=J-X$ on the validation split, where Cure-Kumaraswamy $\times$ Cure-Kumaraswamy achieves the lowest mean IAE, which we pick as our template curve. (Test-split results for the chosen template family were reported in Table~\ref{tab:live-baselines})

\subsection{Component Ablations.}
\label{sec:component-ablations}

We ablate joint optimization and class conditioning; and evaluate the oracle performance ceiling of engagement-optimized video representations.

\subsubsection{Joint Optimization vs.\ Plugin Composition.}
\begin{figure}[t]
    \centering
    \includegraphics[width=0.8\textwidth]{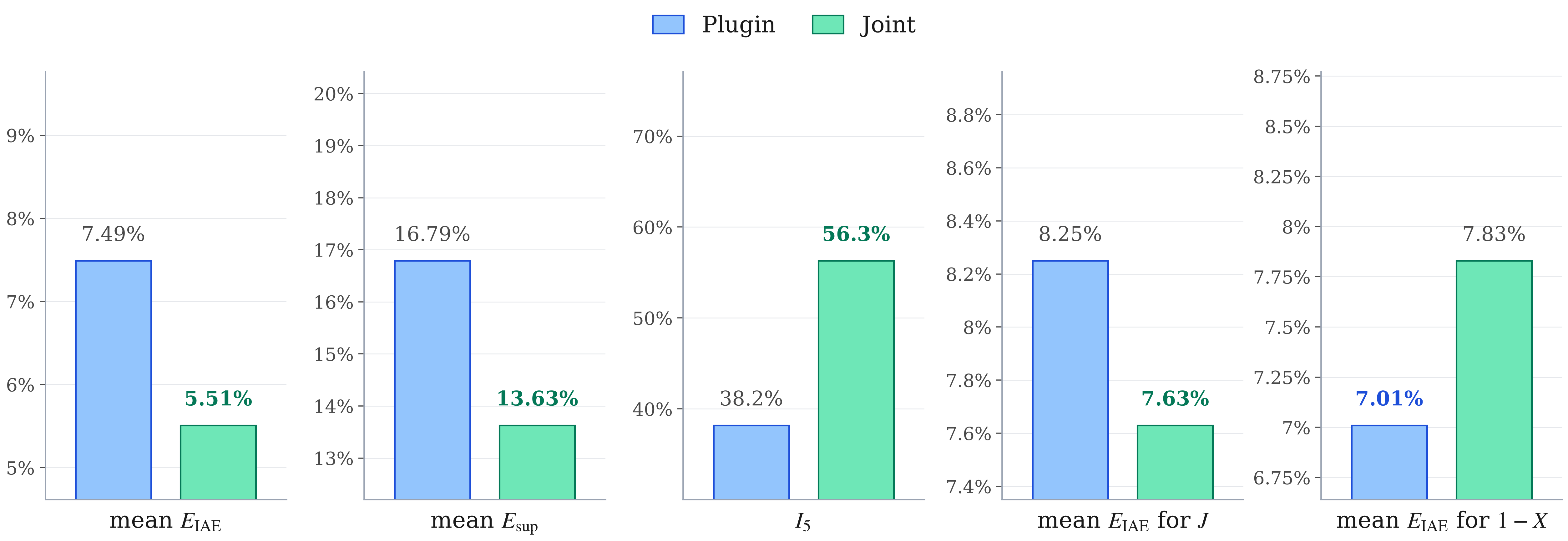}
    \caption{Plugin composition versus joint optimization using Cure-Kumaraswamy $\times$ Cure-Kumaraswamy.}
    \label{fig:app-live-plugin-vs-joint}
\end{figure}

Figure~\ref{fig:app-live-plugin-vs-joint} compares independently-trained-and-frozen joining and exiting models (plugin composition) against joint optimization for occupancy $O=J-X$ to investigate any benefits of joint training once the curve templates are chosen. We find that joint optimization is crucial, reducing occupancy mean IAE from $7.30\%$ to $5.51\%$ and increasing $I_5$ from $37.1\%$ to $56.3\%$, despite slightly worsening the prediction accuracy of the individual exiting component.

\subsubsection{Class Conditioning Does Not Improve Prediction Accuracy.}
\label{sec:class-conditioning}

Our main occupancy model does not use class conditioning, as we show here that introducing class-specific parameters provides no significant improvement in prediction accuracy. For a general class partition $\mathcal{C}$ of the train split, we fit separate joining parameters $\theta^J_c$ and complementary-exiting GRU parameters $(\phi_c,b_c)$ using only training rooms belonging to class $c\in\mathcal{C}$. Let $\pi^J_c$ and $\pi^X_c$ denote the corresponding class frequencies in the train split, which remain fixed during evaluation. We then predict retention using class-weighted mixtures:

\begin{keyequation}
\begin{equation}
\widehat{J}(u)
=\sum_{c=1}^{K_J}\pi^J_c\,F(u;\theta^J_c),
\qquad
1-\widehat{X}_r(u)
=\sum_{c=1}^{K_X}\pi^X_c\,
F\bigl(u;g_{\phi_c}(e_{r,\le u})+b_c\bigr)
\label{eq:class-mixture}
\end{equation}
\end{keyequation}

where $K_J$ and $K_X$ are the numbers of joining and exiting classes, respectively, $F$ is the cure-Kumaraswamy family, and $e_{r,\le u}$ denotes the observed room representations up to time $u$. The class-free model is recovered when $K_J=K_X=1$.

\begin{figure}[t]
    \centering
    \includegraphics[width=0.8\textwidth]{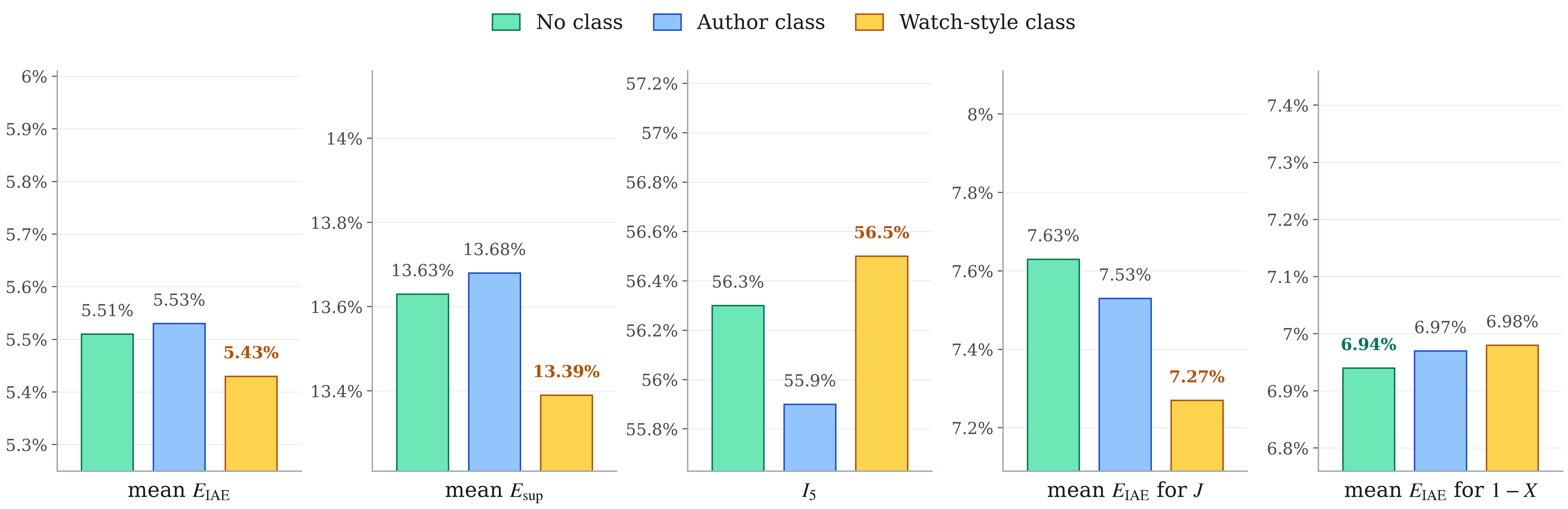}
    \caption{Effect of author and watch-style class conditioning on engagement prediction. }
    \label{fig:live-class-ablation}
\end{figure}

We investigate two class definitions constructed from training data: \emph{content creator classes}, based on content creator gender, age, and follower count, and \emph{watch-style classes}, obtained by clustering viewers according to early-skipping probability, completion probability, median normalized viewing duration, and viewing-duration variability. Figure~\ref{fig:live-class-ablation} shows that watch-style classes decreases mean IAE by less than $0.1\%$, wheras author-classes actually do worse than their no-class counterparts. This supports our choice of a class-free model.

\subsubsection{Oracle Performance Ceiling for Video Representations}
\label{sec:rq-live-oracle}

\begin{figure}[t]
    \centering
    \includegraphics[width=0.75\linewidth]{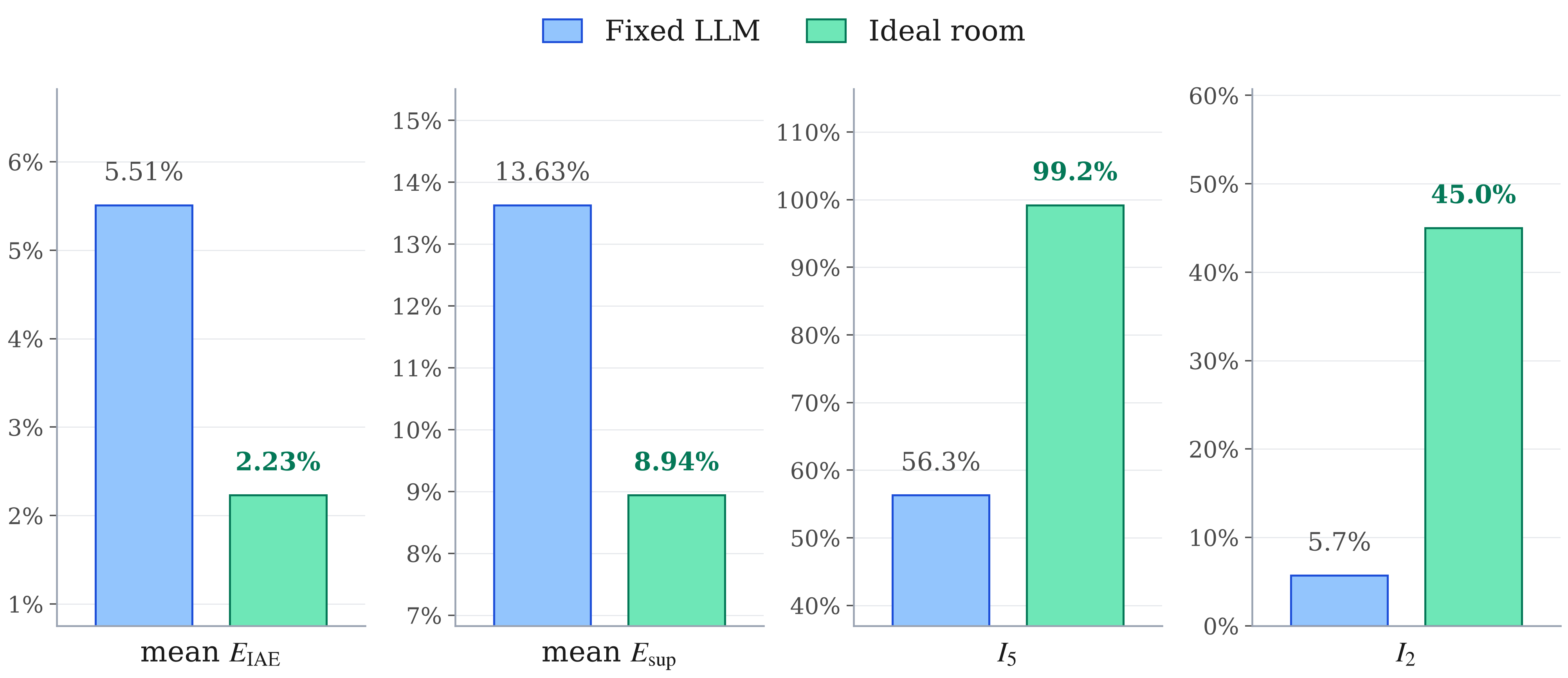}
    \captionof{figure}{Occupancy prediction for given room representations vs ideal room representation.}
    \label{fig:app-live-oracle}
\end{figure}

The KuaiLive-M3 dataset provides fixed video representations generated by a closed-source LLM, which cannot be jointly fine-tuned for our engagement prediction objective. To assess the potential benefit of engagement-optimized representations, we consider an oracle setting in which the GRU-predicted curve coordinates are replaced by freely learnable coordinates, optimized directly for each test room under the occupancy objective. This provides us an optimistic reconstruction ceiling for our structured curve model. As shown in Figure~\ref{fig:app-live-oracle}, mean $E_{\mathrm{IAE}}$ decreases from $5.51\%$ to $2.23\%$ (a $59.5\%$ reduction), while $I_5$ increases from $56.3\%$ to $99.2\%$ (a $76.2\%$ relative improvement). These results reveal substantial headroom for further improving occupancy prediction through engagement-optimized video representations.

\subsection{Effect of Room Duration on Prediction Accuracy.}
\label{app:live-duration}

\begin{figure}[t]
    \centering
    \begin{minipage}[t]{0.48\textwidth}
        \centering
        \includegraphics[width=\linewidth]{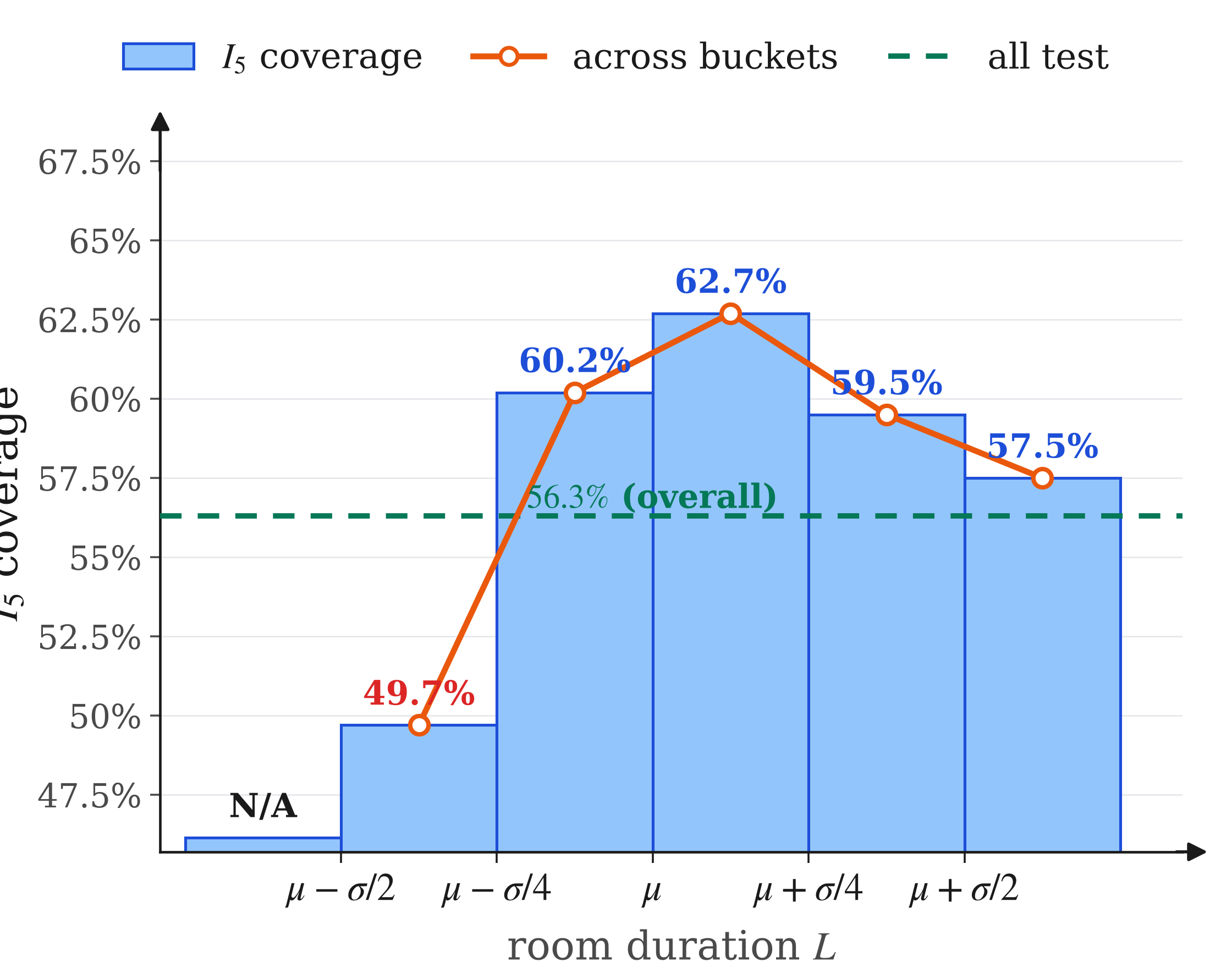}
        \captionof{figure}{Effect of room duration on prediction accuracy, measured by $I_5$ coverage.}
        \label{fig:app-live-duration}
    \end{minipage}
    \hfill
    \begin{minipage}[t]{0.48\textwidth}
        \centering
        \includegraphics[width=\linewidth]{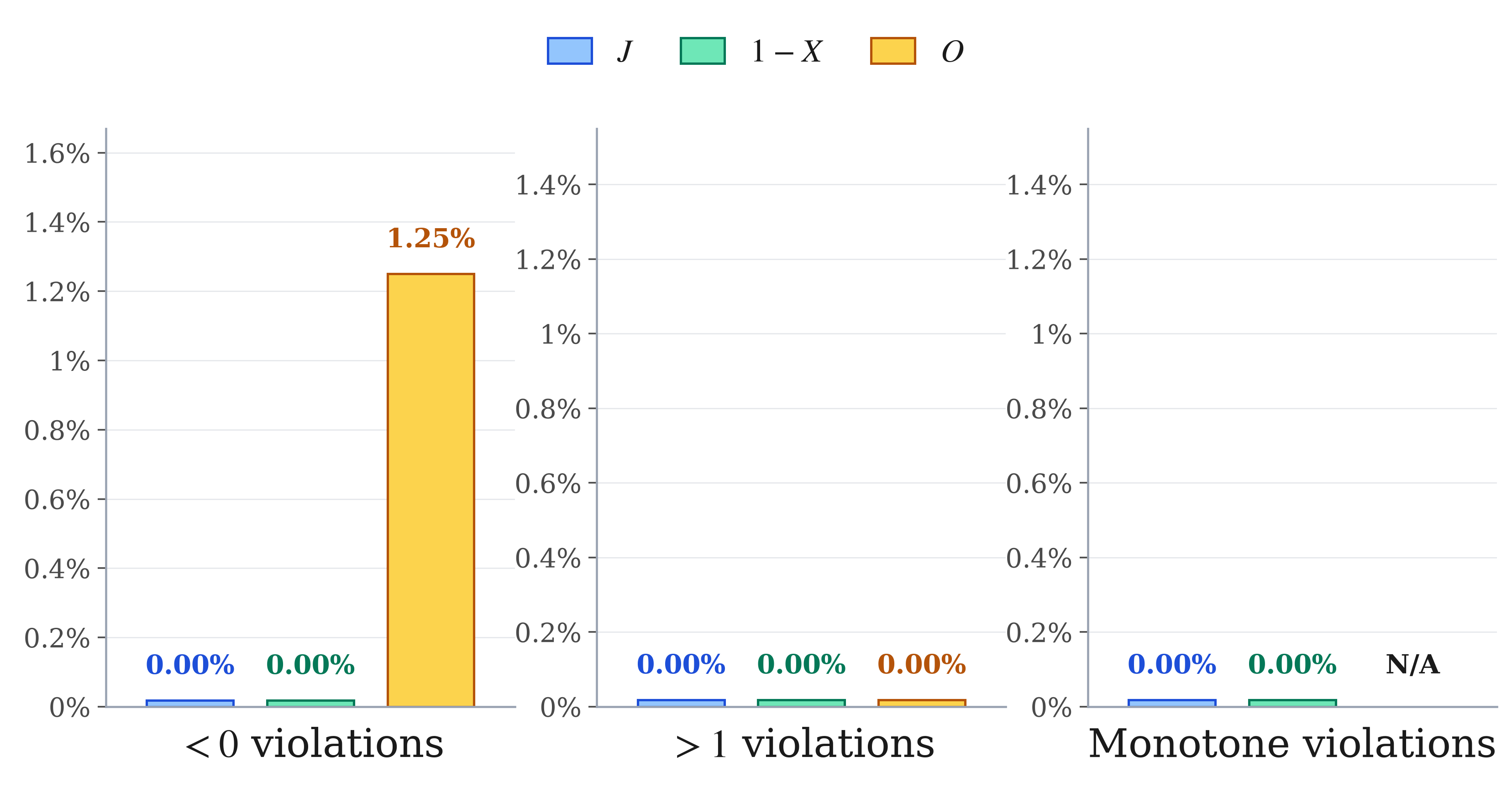}
        \captionof{figure}{Geometric Constraint violations of fitted curves.}
        \label{fig:geometry-summary}
    \end{minipage}
\end{figure}

We classify rooms by duration $L$, using the mean $\mu=6.39$ h and standard deviation $\sigma=13.88$ h on the test split, to assess whether prediction accuracy is relatively stable with room length or varies greatly. We report in Figure~\ref{fig:app-live-duration} that retention prediction is most accurate for rooms near or above the mean duration, but deteriorates substantially for shorter rooms. This drop in prediction accuracy can be attributed to shorter rooms providing less observed content for estimating engagement dynamics and exhibiting more rapid changes in normalized time, making these dynamics harder to capture.

\subsection{Geometric Validity of the Fitted Curves.}
\label{sec:rq-geometry}

We examine whether the fitted curves satisfy the intended range and monotonicity constraints, despite being used as flexible approximators rather than exact survival distributions. Figure~\ref{fig:geometry-summary} shows no range or monotonicity violations for $J$ and $1-X$, while occupancy $O=J-X$ is negative at only $1.25\%$ of evaluated time points. Thus, despite being used as flexible approximators, the fitted curves exhibit near-perfect geometric validity in practice, with negligible constraint violations.



\section{Extensions of the Base Model.}
\label{sec:extensions}

We extend our model to online prediction without knowing video length, predicting session-union occupancy, and robustness to cross-audience transfer.

\subsection{Online Retention Prediction.}
\label{subsec:online}

\begin{figure}[t]
    \centering
    \begin{minipage}[t]{0.49\textwidth}
        \centering
        \includegraphics[width=\linewidth]{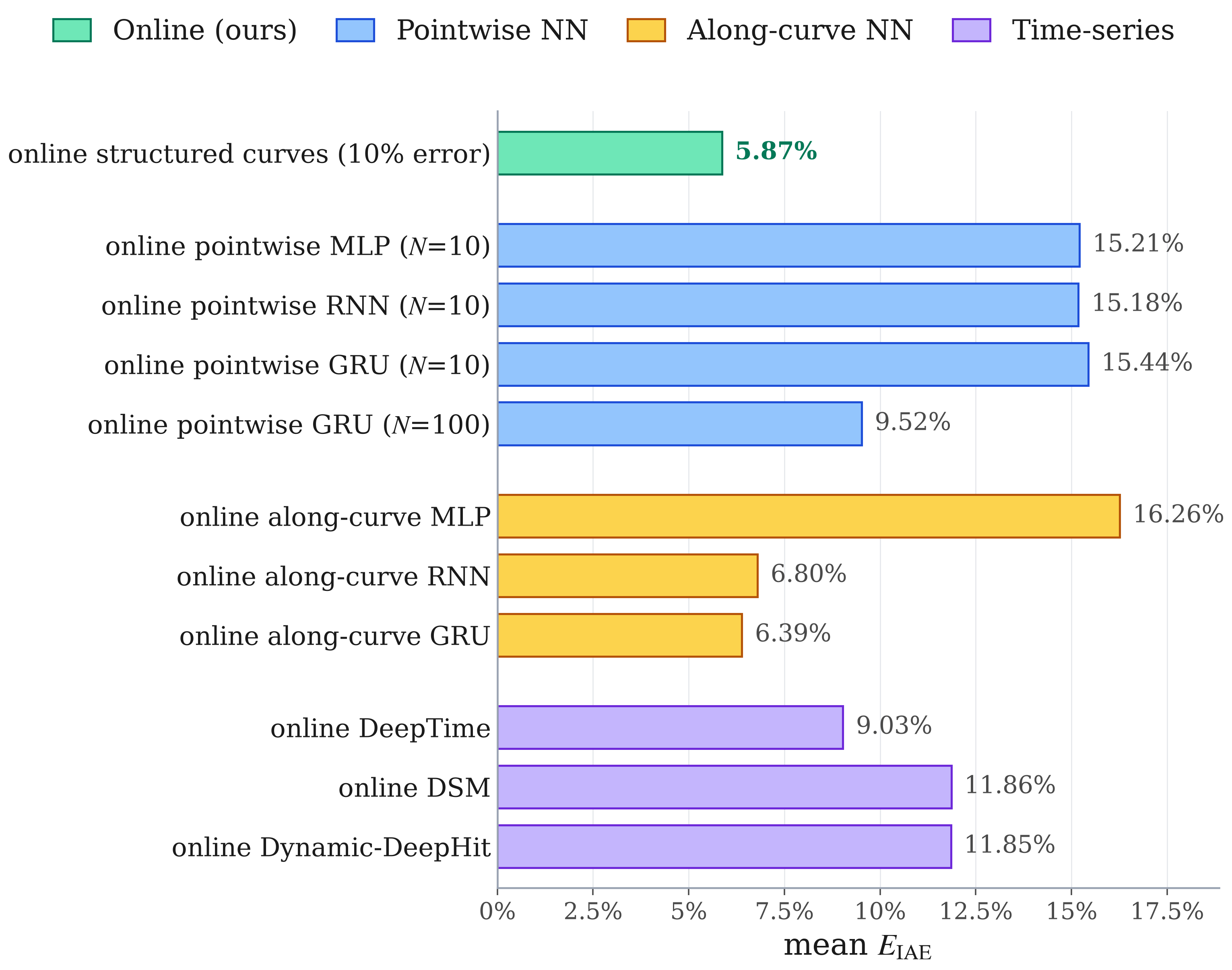}
        \captionof{figure}{Online occupancy prediction: Comparison of mean $E_{\text{IAE}}$ against baselines.}
        \label{fig:live-online-baselines}
    \end{minipage}
    \hfill
    \begin{minipage}[t]{0.49\textwidth}
        \centering
        \includegraphics[width=\linewidth]{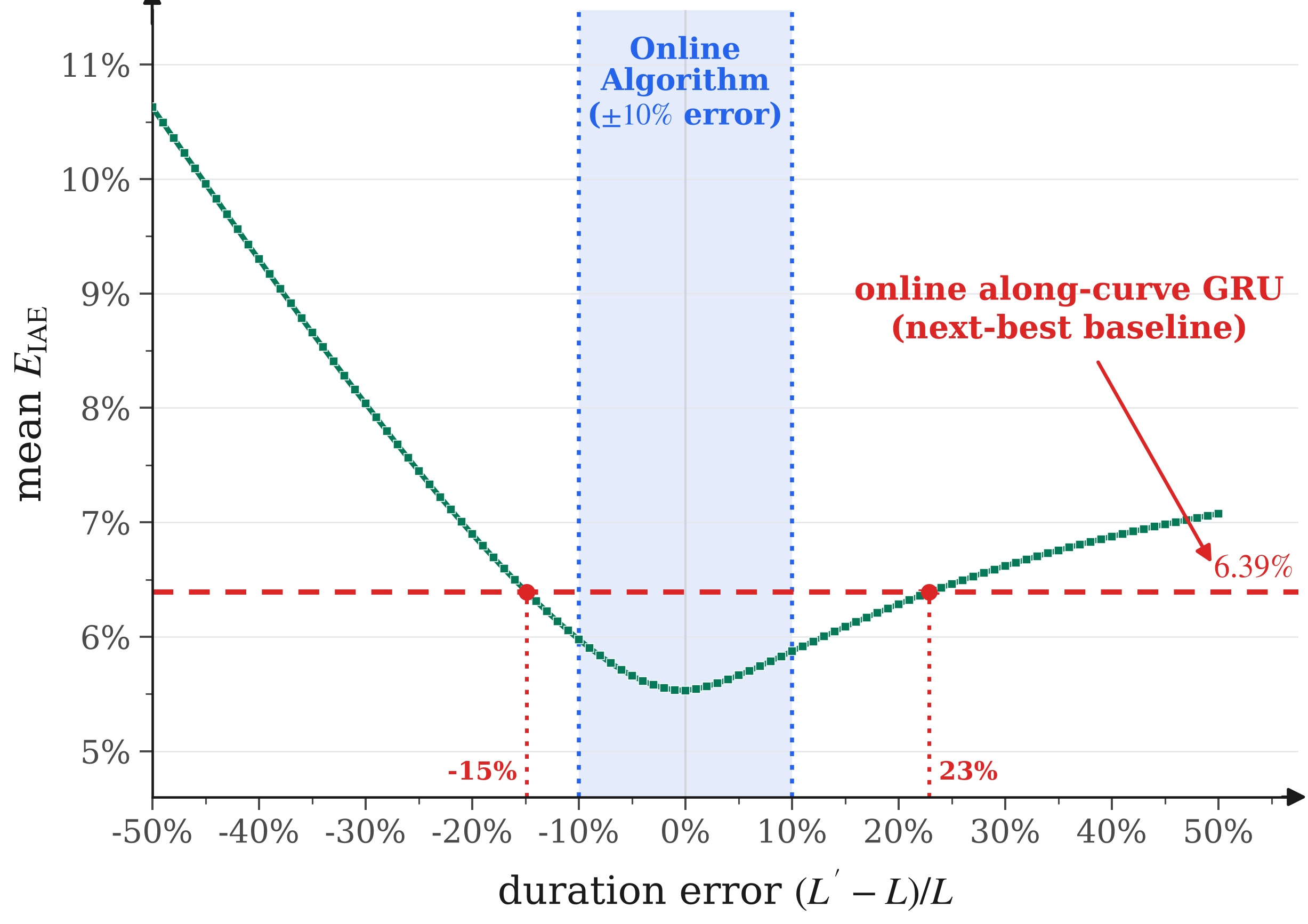}
        \captionof{figure}{Sensitivity of online occupancy prediction to planned-duration error.}
        \label{fig:live-duration-error}
    \end{minipage}
\end{figure}

Our primary model is not directly applicable to online prediction because it uses normalized time $u=t/L$, which requires the final room duration $L$, which is unknown during a live stream. To address this, we propose an online extension in which the content creator specifies an approximate planned duration $L'$ before streaming, replacing $u$ with $t/L'$ without changing the remaining model. For comparison, we adapt pointwise neural networks and time-series methods to use absolute-time clocks, while shared along-curve neural networks are already online. Figure~\ref{fig:live-online-baselines} shows that as long as the creator's planned duration $L'$ is within a $10\%$ error bound of the actual duration $L$, our online algorithm outperforms all online baselines. Figure~\ref{fig:live-duration-error} further explores sensitivity to larger planned-duration errors, demonstrating that the $10\%$  error bound is infact, conservative.

\subsection{Prediction of Session-Union Occupancy.}
\label{subsec:session-union}

\begin{figure}[t]
    \centering
    \begin{minipage}[t]{0.49\textwidth}
        \centering
        \includegraphics[width=\linewidth]{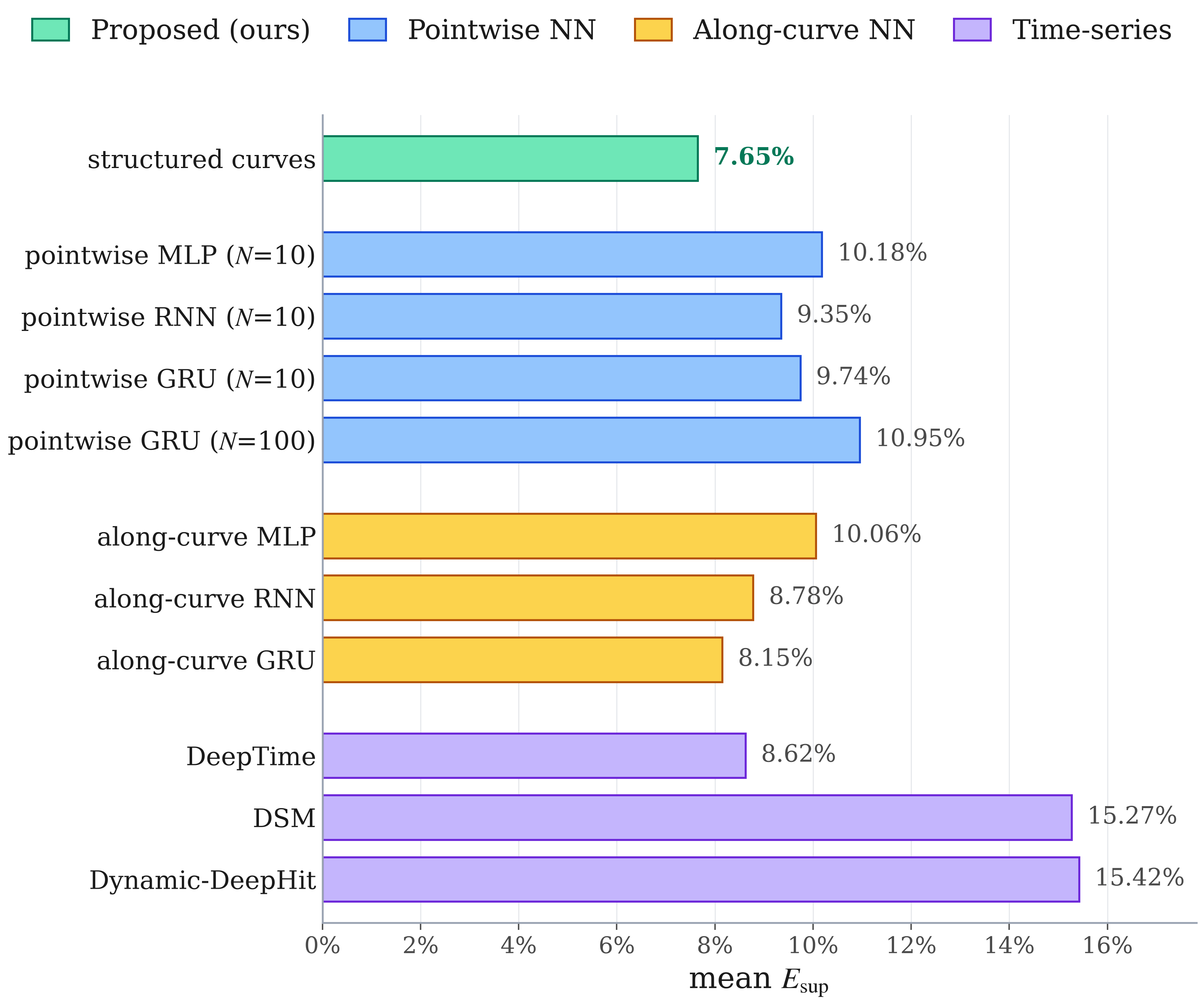}
        \captionof{figure}{Session-union occupancy prediction: Comparison of mean sup-norm error across baseline representations.}
        \label{fig:live-session-occupancy}
    \end{minipage}
    \hfill
    \begin{minipage}[t]{0.49\textwidth}
        \centering
        \includegraphics[width=\linewidth]{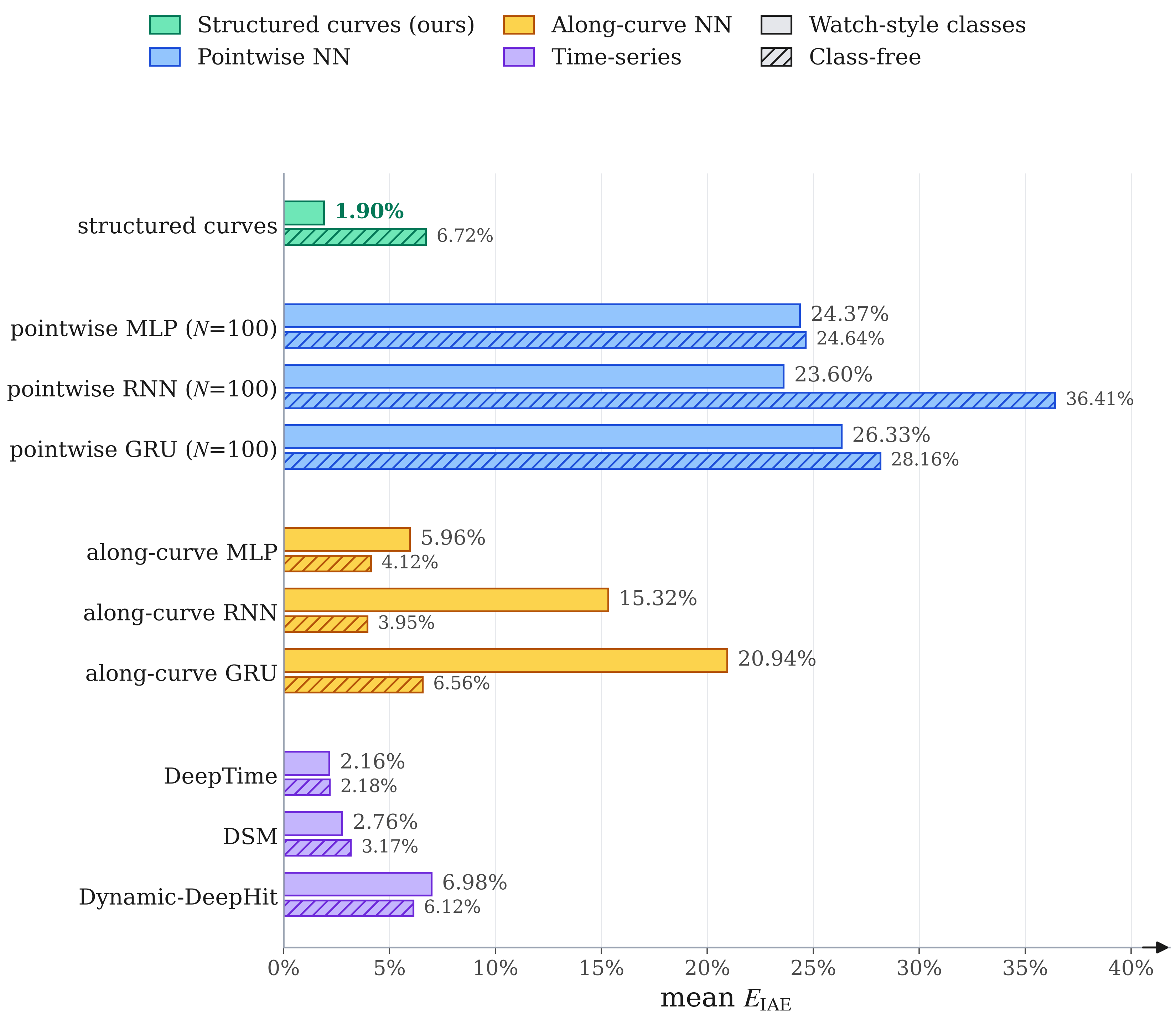}
        \captionof{figure}{Comparison of cross-audience transfer error $E_{\mathrm{IAE}}$ for structured curves against baselines using watch-style classes (solid) and no-classes (hatched).}
        \label{fig:kuairec-baselines}
    \end{minipage}
\end{figure}

Our primary model measures occupancy between each viewer's first entry and final departure, ignoring intermediate departures and re-entries, as these may arise from external factors (e.g., phone calls, connectivity interruptions, bathroom breaks etc) unrelated to the observed video content. For completeness, we also evaluate \emph{session-union occupancy}, which counts viewers only during their actual viewing sessions, explicitly accounting for intermediate departures and re-entries. We retrain our model and all baselines on this target, with results reported in Figure~\ref{fig:live-session-occupancy}. We find that our structured model achieves the lowest mean $E_{\mathrm{sup}}$ error ($7.65\%$) among all baselines. The generally lower prediction errors relative to our primary occupancy target may be attributed to reduced occupancy levels and smaller absolute fluctuations when intermediate absences are included.

\subsection{Robustness to Cross-Audience Transfer.}
\label{subsec:cross-audienceTransfer}

We investigate whether our structured curve model generalizes across audiences, where curve families and shared coordinates are learned from one viewer population and then transferred to another. Such robustness is particularly valuable for streaming platforms, where engagement patterns learned from viewers in one country may need to generalize to audiences in other countries.

We use the KuaiRec dataset \cite{gao2022kuairec}, which provides retention trajectories for short-form videos observed under two disjoint viewer populations: \textit{KuaiRec-small} and \textit{KuaiRec-big}. This enables us to learn on \textit{KuaiRec-small} and predict on \textit{KuaiRec-big}. Model selection identifies a \textcolor{gray}{\textbf{Burr XII curve with Gaussian and sinusoidal residual corrections using $K$ watch-style classes}}:

\begin{keyequation}
\begin{equation}
\widehat O_{v,a}(u)
=
\sum_{c=1}^{K}
\pi_{v,a,c}
\left[
\left(
1+\left(\frac{u}{\lambda_v}\right)^{c_c}
\right)^{-k_c}
+
\alpha_c\,\mathcal N\!\left(u;0.20,0.12^2\right)
+
\beta_c\sin(3\pi u)
\right],
\label{eq:kuairec-approximator}
\end{equation}
\end{keyequation}

Above, $v$ denotes a video, $a$ denotes an audience, $c$ denotes a class, $u\in[0,1]$ is normalized video time, $\pi_{v,a,c}$ is the proportion of viewers of video \(v\), in audience \(a\), belonging to watch-style class \(c\), $(\lambda_v, c_c, k_c, \alpha_c, \beta_c)$ are learnt parameters and $\mathcal N(u;\mu,\sigma^2)$ is the normal distribution on $u$ with mean $\mu$ and standard deviation $\sigma$. The model includes a single video-specific parameter $\lambda_v$ to capture video-level variation in the absence of video representations in the KuaiRec dataset, while $(c_c,k_c,\alpha_c,\beta_c)$ are shared within each watch-style class. During cross-audience transfer, the source mixture weights $\pi_{v,\mathrm{small},c}$ are replaced by the observed target-audience weights $\pi_{v,\mathrm{big},c}$; this preserves cross-audience generalization because these weights are audience-composition covariates, analogous to target-domain mixture proportions in domain adaptation, rather than parameters fitted to the target retention trajectory.

Figure~\ref{fig:kuairec-baselines} compares the cross-audience transfer accuracy of structured curves and other baselines, both with and without watch-style classes. Our class-conditioned structured model achieves the lowest mean $E_{\mathrm{IAE}}$ of $1.90\%$, outperforming the next-best baseline, class-free DeepTime ($2.16\%$). Importantly, introducing watch-style classes reduces our model's mean $E_{\mathrm{IAE}}$ from $6.72\%$ to $1.90\%$, a $71.7\%$ reduction. In contrast, class conditioning has mixed effects on the other baselines, improving some, leaving others nearly unchanged, and worsening several. Thus with respect to cross-audience transfer robustness, we draw the following conclusion:

\begin{sellingpointbox}
\noindent
\textcolor{blue!70!black}{\textbf{Class conditioning does not improve same-audience prediction accuracy (Section~\ref{sec:class-conditioning}), but is necessary for cross-audience prediction when using structured curve representations.}}
\end{sellingpointbox}

Additional KuaiRec ablations and robustness analyses are reported in Appendix~\ref{app:kuairec-add}.

\section{Conclusion}
\label{sec:conclusion}

We show that representing engagement as structured curves conditioned on evolving video representations outperforms pointwise neural networks and content-agnostic time-series models. Our framework extends effectively to online prediction and session-union occupancy, while watch-style class conditioning enables robust cross-audience transfer. These results establish structured curve representations as an optimal and flexible approach to predicting complete engagement trajectories.

\section*{Data and Code Availability}
An anonymized repository containing the code required to reproduce the reported experiments is present \href{https://anonymous.4open.science/r/RetentionCurves-A266/}{here}.

\section*{AI Disclosure}
Generative AI tools were used to assist with code development and
manuscript writing and editing. The authors reviewed and verified all
AI-assisted code and text. Generative AI tools were not used to make
experimental conclusions or independently validate results. The authors
take responsibility for the final content of the paper.

\pagebreak
\bibliographystyle{plainnat}
\bibliography{references}

\appendix

\section{Integrated Absolute Error as Average Error Under a Uniform Distribution}
\label{app:iae-average-error}

For a target trajectory \(Y:[0,1]\rightarrow\mathbb{R}\) and prediction
\(\widehat Y:[0,1]\rightarrow\mathbb{R}\), define the pointwise absolute error at point $u \in [0,1]$
as \(e(u)=|Y(u)-\widehat Y(u)|\). The integrated absolute error is then

\[
E_{\mathrm{IAE}}
=
100 \cdot \int_0^1 e(u)\,du.
\]

Consider a uniform partition of \([0,1]\) into \(N\) intervals of width
\(\Delta u=1/N\), and choose one point \(u_j^\ast\) from each interval. The
corresponding Riemann sum is
\( 100 \cdot \sum_{j=1}^{N} e(u_j^\ast)\Delta u
= 100 \cdot 
\frac{1}{N}\sum_{j=1}^{N} e(u_j^\ast)\). Hence,

\[
E_{\mathrm{IAE}}
= 100 \cdot \Bigg(
\lim_{N\rightarrow\infty}
\frac{1}{N}
\sum_{j=1}^{N}
\left|
Y(u_j^\ast)-\widehat Y(u_j^\ast)
\right| \Bigg)
\]

Therefore, on the normalized domain \([0,1]\), IAE is exactly the expected
absolute pointwise error when \(u\sim\mathrm{Uniform}[0,1]\). On a finite uniform evaluation grid
\(u_1,\ldots,u_N\), it is approximated by

\[
E_{\mathrm{IAE}}
\approx 100 \cdot \Bigg(
\frac{1}{N}
\sum_{j=1}^{N}
\left|
Y(u_j)-\widehat Y(u_j)
\right| \Bigg)
\]

Thus IAE is the average absolute trajectory error over normalized progress.

\section{Library of Curve Families.}
\label{app:curve-families}

We consider a library of $30$ low-dimensional template families for a remaining-mass curve $F(u)$, where $u\in[0,1]$ denotes normalized time. \textcolor{gray}{\textbf{We select these families to systematically investigate the trade-off between approximation accuracy and model complexity, covering classical parametric survival distributions, polynomial and basis expansions, oscillatory and localized residual corrections, and hazard-based representations.}} The families are grouped below according to their functional form. The identifier shown in parentheses after each family name is the corresponding term used in the implementation and in the reported results.

\paragraph{Weibull (\texttt{weibull}).}
The two-parameter Weibull family, with \(\lambda>0\) and \(k>0\), is
\begin{appeq}
\[
F(u)
=
\exp\!\left[-\left(\frac{u}{\lambda}\right)^k\right].
\tag{A.1}
\]
\end{appeq}

\paragraph{Log-logistic (\texttt{loglogistic2}).}
The two-parameter log-logistic family, with \(\lambda>0\) and \(k>0\), is
\begin{appeq}
\[
F(u)
=
\frac{1}{1+\left(\frac{u}{\lambda}\right)^k}.
\tag{A.2}
\]
\end{appeq}

\paragraph{Burr XII (\texttt{burr3}).}
The three-parameter Burr XII family, with \(\lambda,c,k>0\), is
\begin{appeq}
\[
F(u)
=
\left[
1+\left(\frac{u}{\lambda}\right)^c
\right]^{-k}.
\tag{A.3}
\]
\end{appeq}
\paragraph{Exponentiated Weibull (\texttt{expweibull3}).}
The three-parameter exponentiated Weibull family, with
\(\lambda,k,\alpha>0\), is
\begin{appeq}
\[
F(u)
=
1-
\left[
1-\exp\!\left(
-\left(\frac{u}{\lambda}\right)^k
\right)
\right]^\alpha.
\tag{A.4}
\]
\end{appeq}
\paragraph{Generalized gamma (\texttt{gengamma3}).}
Let
\(\Gamma(\alpha)=\int_0^\infty z^{\alpha-1}e^{-z}\,dz\).
The generalized-gamma family, with \(\lambda,\alpha,p>0\), is
\begin{appeq}
\[
F(u)
=
\frac{1}{\Gamma(\alpha)}
\int_{(u/\lambda)^p}^{\infty}
z^{\alpha-1}e^{-z}\,dz.
\tag{A.5}
\]
\end{appeq}
\paragraph{Modified Weibull (\texttt{modweibull3}).}
The modified Weibull family is
\begin{appeq}
\[
F(u)
=
\exp\!\left[-a u^b \exp(cu)\right],
\qquad a>0,\quad b>0.
\tag{A.6}
\]
\end{appeq}

\paragraph{Cure-Kumaraswamy (\texttt{cure\_kumar3}).}
The cure-Kumaraswamy family, with \(a,b>0\) and cure fraction
\(q\in(0,1)\), is
\begin{appeq}
\[
F(u)
=
q+(1-q)(1-u^a)^b.
\tag{A.7}
\]
\end{appeq}

\paragraph{Cure-Beta (\texttt{cure\_beta3}).}
Let
\(B(a,b)=\int_0^1 z^{a-1}(1-z)^{b-1}\,dz\).
The cure-Beta family, with \(a,b>0\) and \(q\in(0,1)\), is
\begin{appeq}
\[
F(u)
=
q+(1-q)
\left[
1-
\frac{1}{B(a,b)}
\int_0^u
z^{a-1}(1-z)^{b-1}\,dz
\right].
\tag{A.8}
\]
\end{appeq}

\paragraph{Degree-three Bernstein (\texttt{bernstein3}).}
Let \(\alpha_0=1\) and
\(\alpha_i=\prod_{j=1}^{i}\sigma_j\), where
\(\sigma_j\in(0,1)\).  The degree-three Bernstein family is
\begin{appeq}
\[
F(u)
=
(1-u)^3
+
3u(1-u)^2\alpha_1
+
3u^2(1-u)\alpha_2
+
u^3\alpha_3.
\tag{A.9}
\]
\end{appeq}

\paragraph{Degree-four Bernstein (\texttt{bernstein4}).}
Using the same cumulative-product parameterization
\(\alpha_i=\prod_{j=1}^{i}\sigma_j\), the degree-four Bernstein family is
\begin{appeq}
\[
F(u)
=
(1-u)^4
+
4u(1-u)^3\alpha_1
+
6u^2(1-u)^2\alpha_2
+
4u^3(1-u)\alpha_3
+
u^4\alpha_4.
\tag{A.10}
\]
\end{appeq}

\paragraph{Weibull with one damped sine (\texttt{w1ds}).}
A damped-sine component has the form
\(a_\ell e^{-d_\ell u}\sin(\omega_\ell u+\phi_\ell)\), with
\(d_\ell\geq0\).  The one-sine family is
\begin{appeq}
\[
F(u)
=
\exp\!\left[-\left(\frac{u}{\lambda}\right)^k\right]
+
a_1e^{-d_1u}\sin(\omega_1u+\phi_1).
\tag{A.11}
\]
\end{appeq}

\paragraph{Weibull with two damped sines (\texttt{w2ds}).}
The two-sine family is
\begin{appeq}
\[
F(u)
=
\exp\!\left[-\left(\frac{u}{\lambda}\right)^k\right]
+
\sum_{\ell=1}^{2}
a_\ell e^{-d_\ell u}\sin(\omega_\ell u+\phi_\ell).
\tag{A.12}
\]
\end{appeq}

\paragraph{Weibull with three damped sines (\texttt{w3ds}).}
The three-sine family is
\begin{appeq}
\[
F(u)
=
\exp\!\left[-\left(\frac{u}{\lambda}\right)^k\right]
+
\sum_{\ell=1}^{3}
a_\ell e^{-d_\ell u}\sin(\omega_\ell u+\phi_\ell).
\tag{A.13}
\]
\end{appeq}

\paragraph{Weibull with four damped sines (\texttt{w4ds}).}
The four-sine family is
\begin{appeq}
\[
F(u)
=
\exp\!\left[-\left(\frac{u}{\lambda}\right)^k\right]
+
\sum_{\ell=1}^{4}
a_\ell e^{-d_\ell u}\sin(\omega_\ell u+\phi_\ell).
\tag{A.14}
\]
\end{appeq}

\paragraph{Two damped sines with one Gaussian (\texttt{w2ds\_g1}).}
A Gaussian component has the form
\(A_\ell\exp(-((u-\mu_\ell)/\sigma_\ell)^2)\), with
\(\mu_\ell\in[0,1]\) and \(\sigma_\ell>0\).  The one-Gaussian variant is
\begin{appeq}
\[
F(u)
=
\exp\!\left[-\left(\frac{u}{\lambda}\right)^k\right]
+
\sum_{\ell=1}^{2}
a_\ell e^{-d_\ell u}\sin(\omega_\ell u+\phi_\ell)
+
A_1
\exp\!\left[
-\left(\frac{u-\mu_1}{\sigma_1}\right)^2
\right].
\tag{A.15}
\]
\end{appeq}

\paragraph{Two damped sines with two Gaussians (\texttt{w2ds\_g2}).}
The two-Gaussian variant is
\begin{appeq}
\[
F(u)
=
\exp\!\left[-\left(\frac{u}{\lambda}\right)^k\right]
+
\sum_{\ell=1}^{2}
a_\ell e^{-d_\ell u}\sin(\omega_\ell u+\phi_\ell)
+
\sum_{\ell=1}^{2}
A_\ell
\exp\!\left[
-\left(\frac{u-\mu_\ell}{\sigma_\ell}\right)^2
\right].
\tag{A.16}
\]
\end{appeq}

\paragraph{Two damped sines with three Gaussians (\texttt{w2ds\_g3}).}
The three-Gaussian variant is
\begin{appeq}
\[
F(u)
=
\exp\!\left[-\left(\frac{u}{\lambda}\right)^k\right]
+
\sum_{\ell=1}^{2}
a_\ell e^{-d_\ell u}\sin(\omega_\ell u+\phi_\ell)
+
\sum_{\ell=1}^{3}
A_\ell
\exp\!\left[
-\left(\frac{u-\mu_\ell}{\sigma_\ell}\right)^2
\right].
\tag{A.17}
\]
\end{appeq}

\paragraph{Direct basis expansions
(\texttt{pca2}, \texttt{pca3}, \texttt{pca4}, \texttt{pca5}).}
Let \(\mu(u)\) denote a reference curve and
\(\phi_1,\ldots,\phi_r\) denote basis functions.  The rank-\(r\) direct
basis family is
\begin{appeq}
\[
F(u)
=
\mu(u)
+
\sum_{j=1}^{r}c_j\phi_j(u),
\qquad
r\in\{2,3,4,5\}.
\tag{A.18}
\]
\end{appeq}

The choices \(r=2,3,4,5\) correspond respectively to
\texttt{pca2}, \texttt{pca3}, \texttt{pca4}, and \texttt{pca5}.

\paragraph{Weibull residual basis
(\texttt{weibull\_respc1}, \texttt{weibull\_respc2}).}
Let \(\mu_R(u)\) denote a reference residual and
\(\psi_1,\psi_2\) denote residual basis functions.  The rank-\(r\) family is
\begin{appeq}
\[
F(u)
=
\exp\!\left[-\left(\frac{u}{\lambda}\right)^k\right]
+
\mu_R(u)
+
\sum_{j=1}^{r}c_j\psi_j(u),
\qquad
r\in\{1,2\}.
\tag{A.19}
\]
\end{appeq}

The choices \(r=1\) and \(r=2\) correspond respectively to
\texttt{weibull\_respc1} and \texttt{weibull\_respc2}.

\paragraph{Monotone Weibull residual basis
(\texttt{weibull\_respc1\_monotone},
\texttt{weibull\_respc2\_monotone}).}
The monotone variants use a common residual-basis curve followed by a projection
\begin{appeq}
\[
F_{\mathrm{mono}}(u_i)
=
\min_{j\leq i}
\operatorname{clip}\!\left(F(u_j),0,1\right),
\qquad
r\in\{1,2\}.
\tag{A.20}
\]
\end{appeq}
The rank-one and rank-two variants correspond respectively to
\texttt{weibull\_respc1\_monotone} and
\texttt{weibull\_respc2\_monotone}.

\paragraph{Weibull hazard basis
(\texttt{weibull\_hazpc1}, \texttt{weibull\_hazpc2}).}
Let
\(r_j=\exp(\mu_\rho(u_j)+\sum_{m=1}^{r}c_m\rho_m(u_j))\)
be a positive multiplier on the interval
\([u_j,u_{j+1}]\).  For \(u\in[u_j,u_{j+1}]\), the rank-\(r\) family is
\begin{appeq}
\[
F(u)
=
\exp\!\left\{
-\sum_{i<j}
r_i
\left[
\left(\frac{u_{i+1}}{\lambda}\right)^k
-
\left(\frac{u_i}{\lambda}\right)^k
\right]
-
r_j
\left[
\left(\frac{u}{\lambda}\right)^k
-
\left(\frac{u_j}{\lambda}\right)^k
\right]
\right\},
\qquad
r\in\{1,2\}.
\tag{A.21}
\]
\end{appeq}
The choices \(r=1\) and \(r=2\) correspond respectively to
\texttt{weibull\_hazpc1} and \texttt{weibull\_hazpc2}.

\paragraph{Log-hazard basis
(\texttt{loghazard\_pc2}, \texttt{loghazard\_pc3},
\texttt{loghazard\_pc4}).}
Let
\(\delta_j=\exp(\mu_H(u_j)+\sum_{m=1}^{r}c_m\eta_m(u_j))\).
For \(u\in[u_j,u_{j+1}]\), define
\(\gamma=(u-u_j)/(u_{j+1}-u_j)\).  The rank-\(r\) family is
\begin{appeq}
\[
F(u)
=
\exp\!\left[
-\sum_{i<j}\delta_i
-\gamma\delta_j
\right],
\qquad
r\in\{2,3,4\}.
\tag{A.22}
\]
\end{appeq}
The choices \(r=2,3,4\) correspond respectively to
\texttt{loghazard\_pc2}, \texttt{loghazard\_pc3}, and
\texttt{loghazard\_pc4}.

\section{Additional Experiments on KuaiRec.}
\label{app:kuairec-add}

\begin{figure}[t]
    \centering
    \begin{minipage}[t]{0.48\textwidth}
        \centering
        \includegraphics[width=\linewidth]{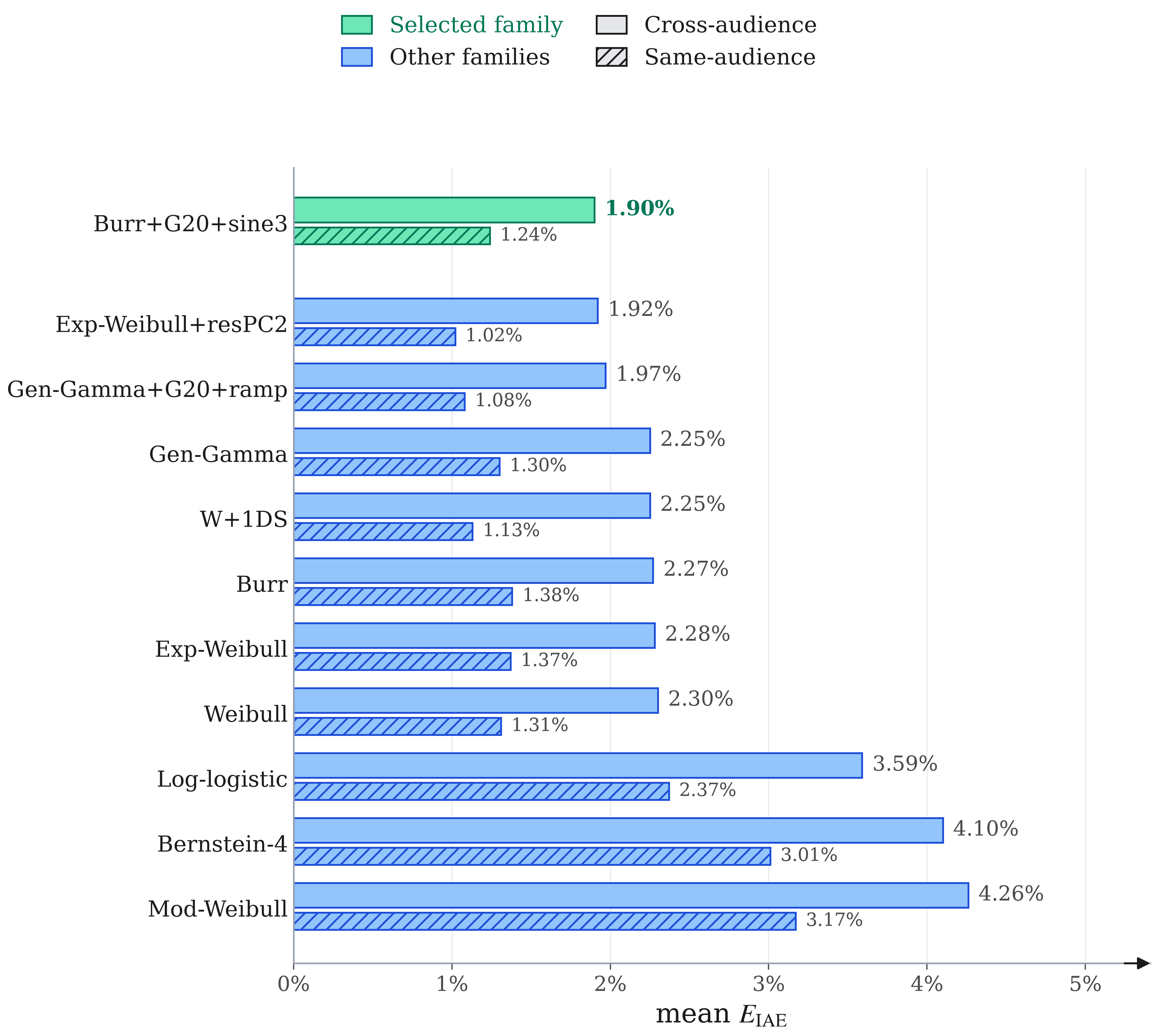}
        \captionof{figure}{Transfer mean $E_{\mathrm{IAE}}$ on selected family vs baselines (hatched is same-audience)}
        \label{fig:app-kuairec-classmix-transfer}
    \end{minipage}
    \hfill
    \begin{minipage}[t]{0.45\textwidth}
        \centering
        \includegraphics[width=\linewidth]{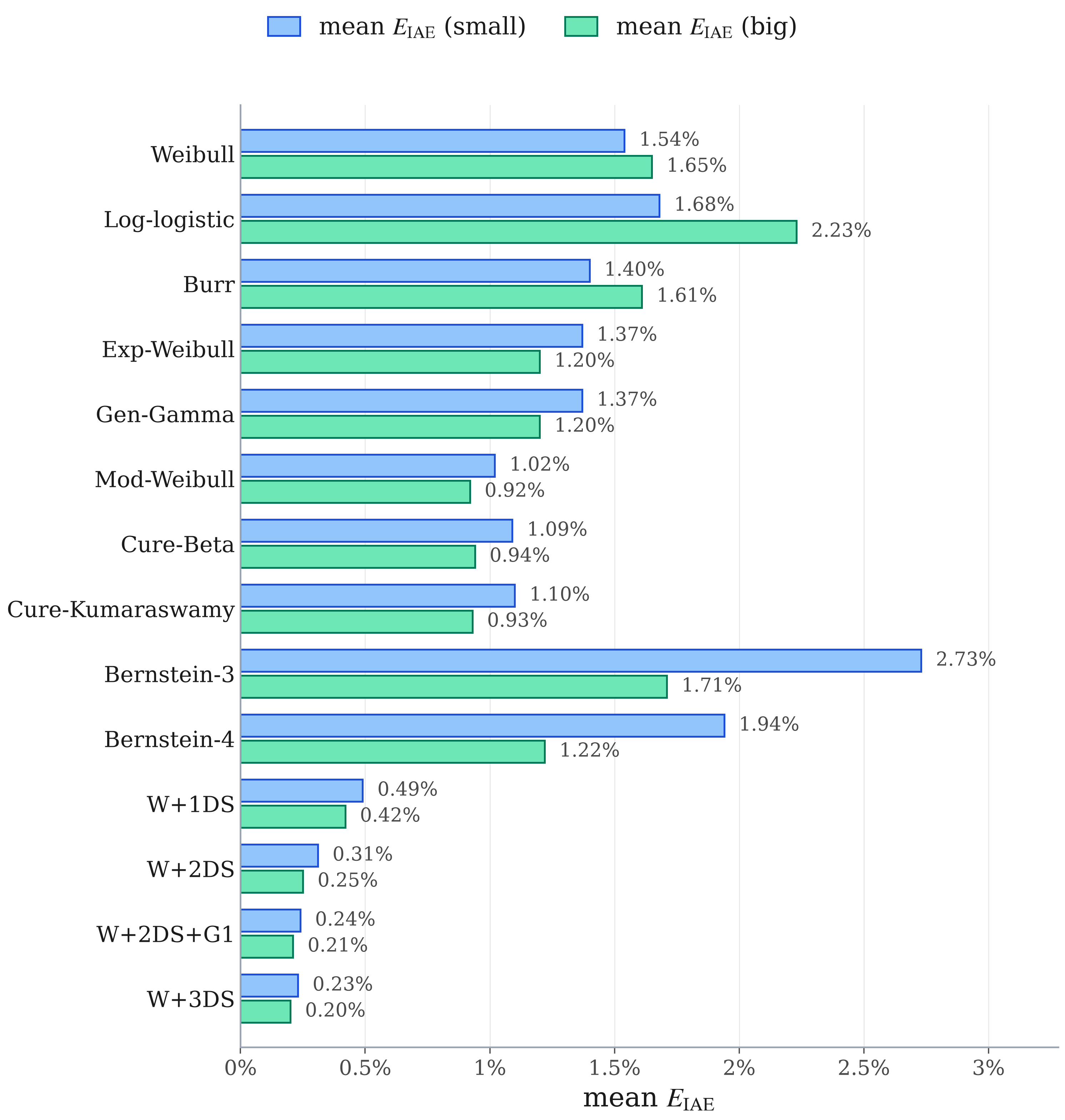}
        \captionof{figure}{Mean $E_{\mathrm{IAE}}$ on KuaiRec-small vs KuaiRec-big.}
        \label{fig:app-kuairec-onevec-recon}
    \end{minipage}
    \vspace{0.9em}

    \begin{minipage}[t]{0.45\textwidth}
        \centering
        \includegraphics[width=\linewidth]{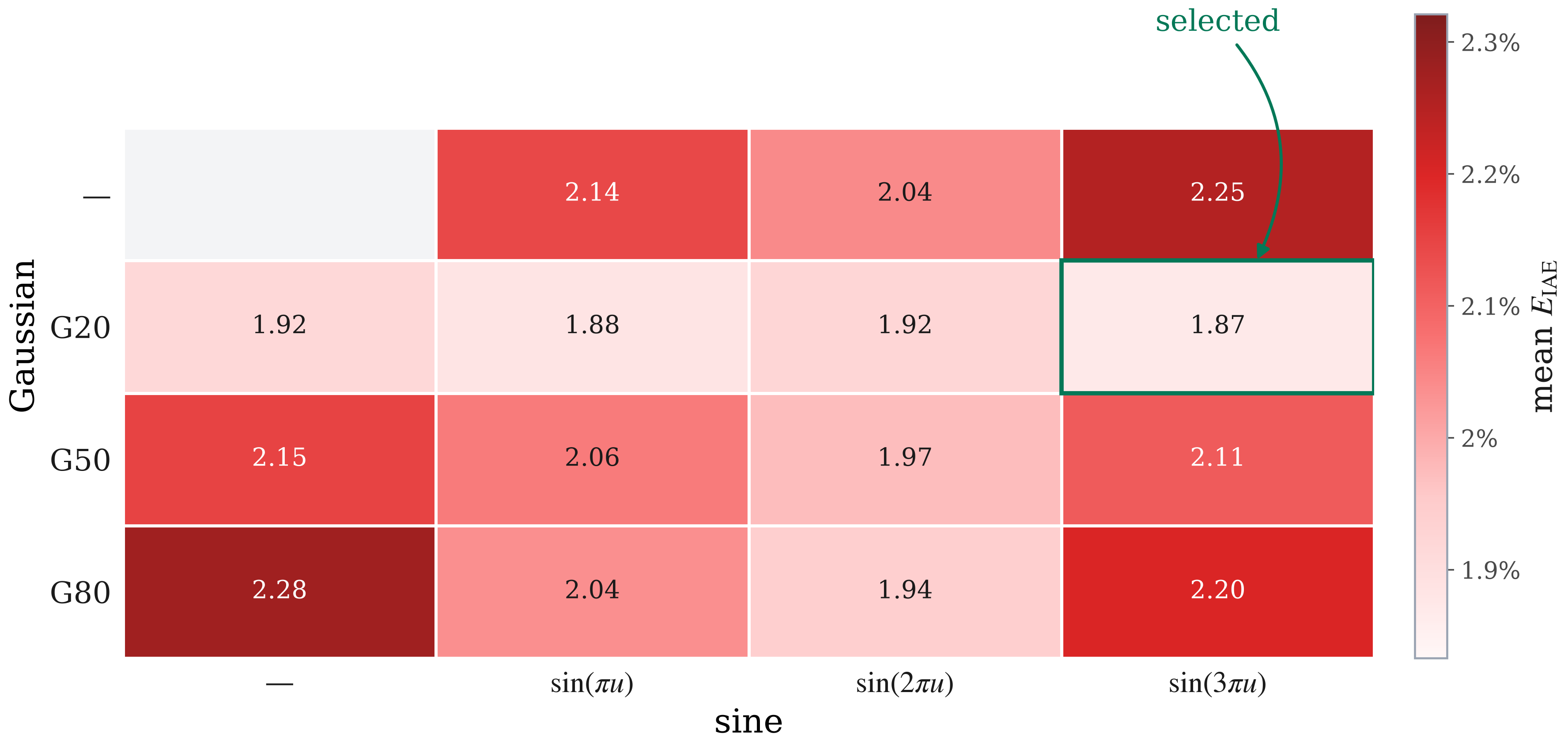}
        \captionof{figure}{Heatmap of mean $E_{\mathrm{IAE}}$ over residual curve families for Weibull base curve.}
        \label{fig:app-kuairec-atoms}
    \end{minipage}
    \hfill
    \begin{minipage}[t]{0.45\textwidth}
        \centering
        \includegraphics[width=\linewidth]{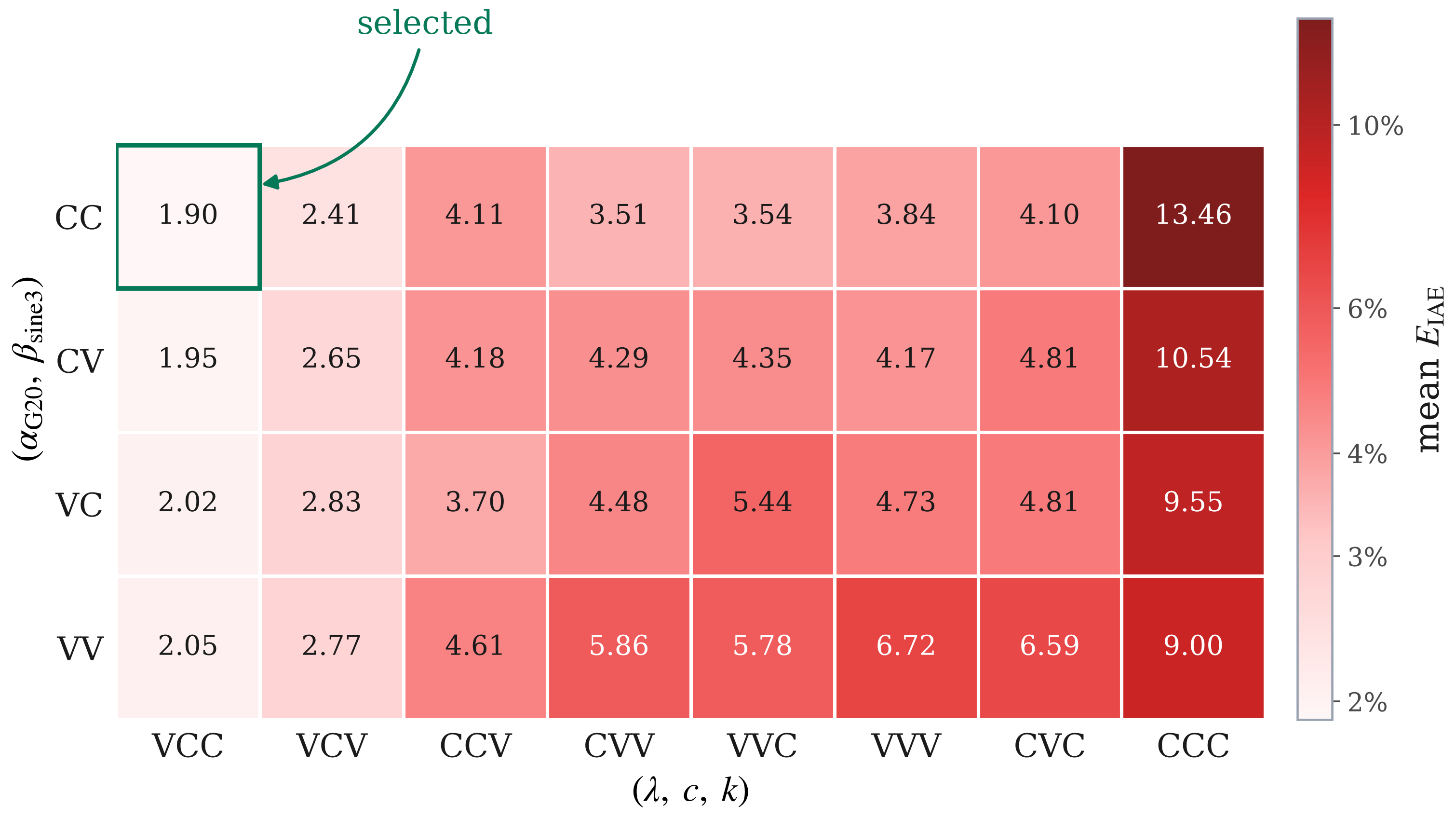}
        \captionof{figure}{Heatmap of mean $E_{\mathrm{IAE}}$ over $32$ mask combinations over $5$ parameters for selected curve. }
        \label{fig:app-kuairec-burr-mask}
    \end{minipage}

    \vspace{0.9em}

    \begin{minipage}[t]{0.45\textwidth}
        \centering
        \includegraphics[width=\linewidth]{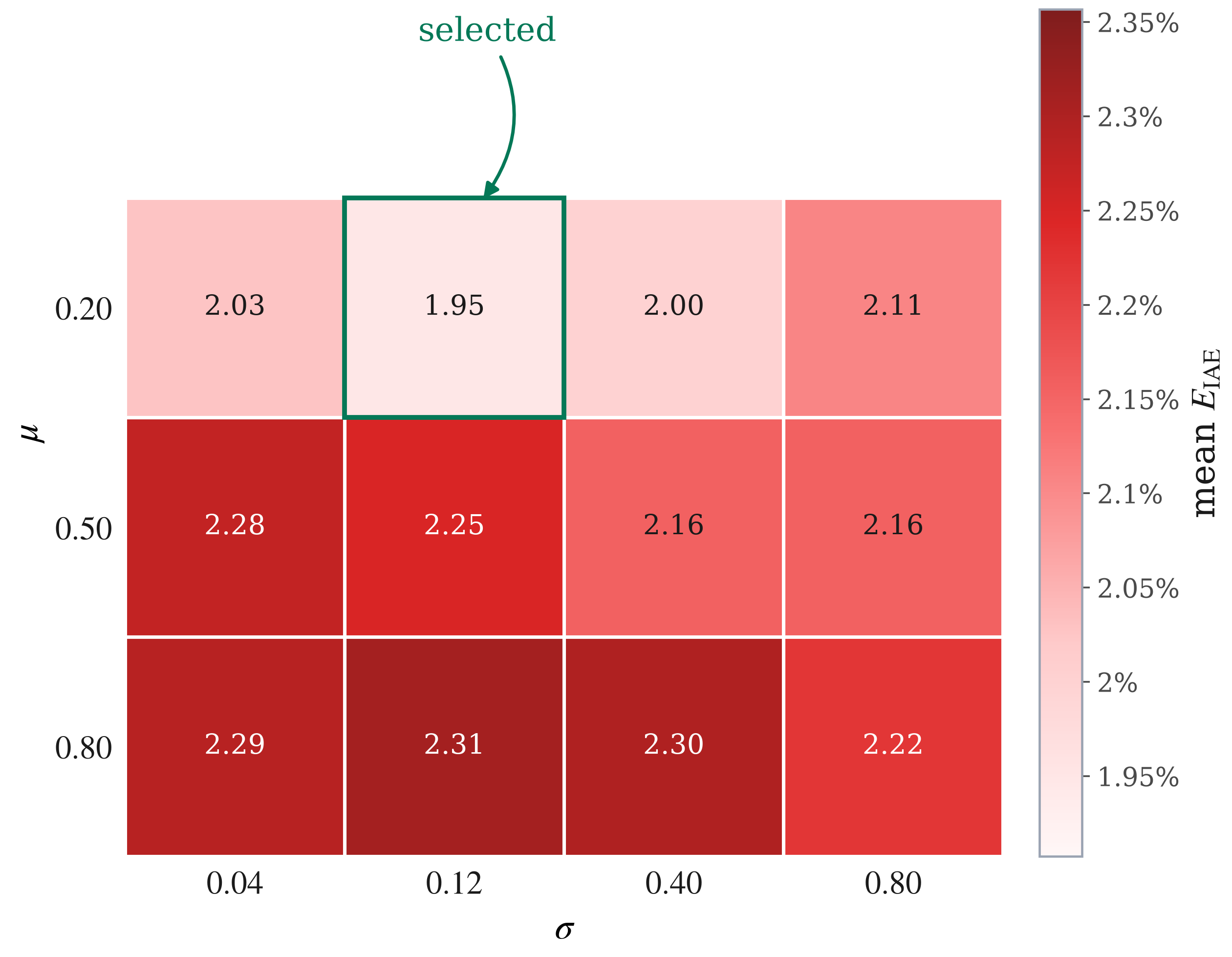}
        \captionof{figure}{Heatmap of mean $E_{\mathrm{IAE}}$ over mean and standard deviation of selected Gaussian residual curve.}
        \label{fig:app-kuairec-gaussian-grid}
    \end{minipage}
    \hfill
    \begin{minipage}[t]{0.45\textwidth}
        \centering
        \includegraphics[width=\linewidth]{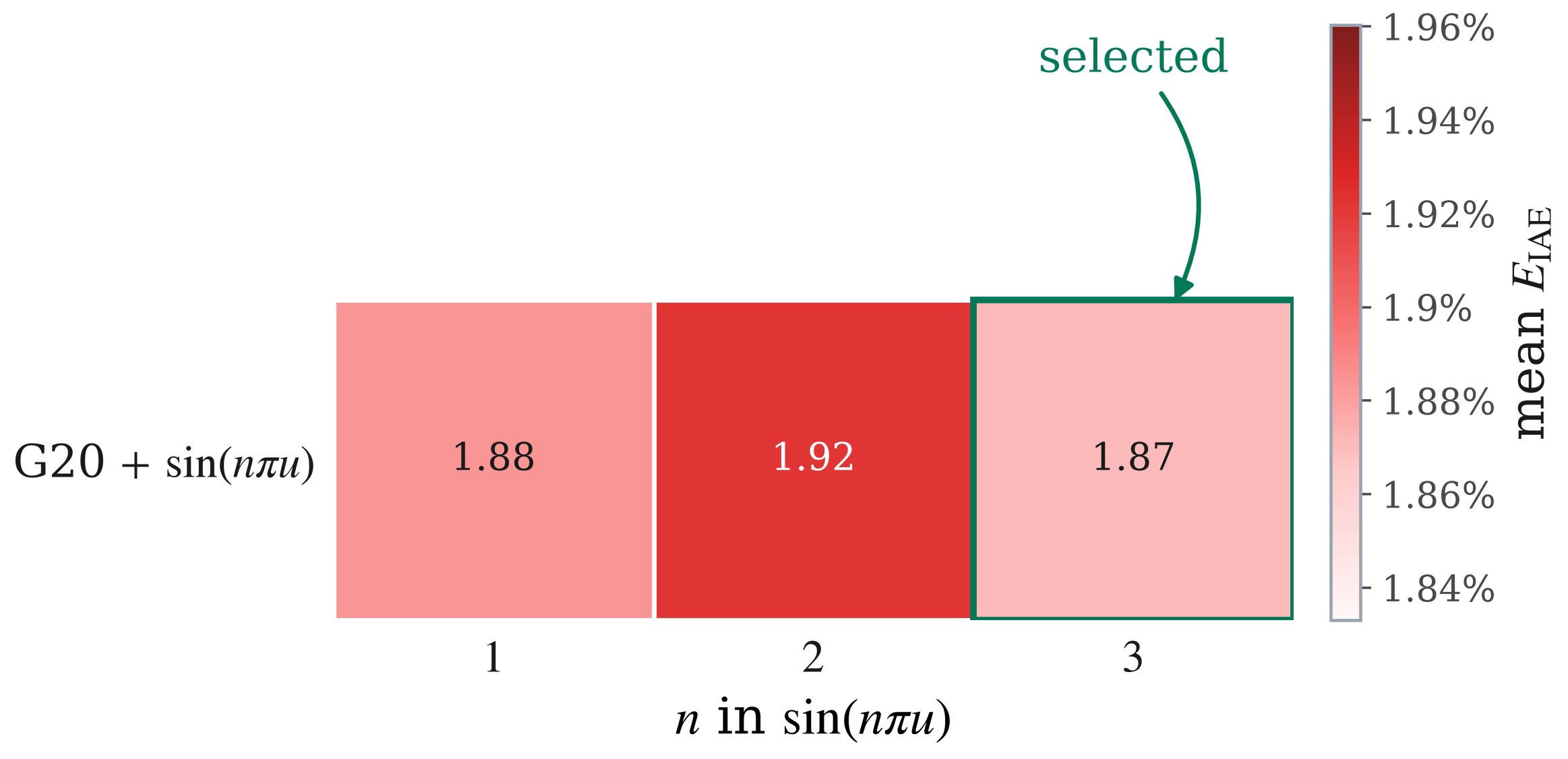}
        \captionof{figure}{Heatmap of mean $E_{\mathrm{IAE}}$ over amplitude of selected sinusoidal residual curve.}
        \label{fig:app-kuairec-sine-n}
    \end{minipage}
\end{figure}

\paragraph{Curve-Family Selection and Reconstruction.}
We compare alternative structured curve families to determine which functional forms best support cross-audience transfer. Figure~\ref{fig:app-kuairec-classmix-transfer} shows that the selected Burr XII family with Gaussian and sinusoidal residuals achieves the lowest transfer mean $E_{\mathrm{IAE}}$ of $1.90\%$, although several alternatives perform comparably. We also evaluate within-audience reconstruction by fitting each curve family separately to KuaiRec-small and KuaiRec-big. Figure~\ref{fig:app-kuairec-onevec-recon} shows that more flexible families can achieve extremely low reconstruction errors, but such accuracy does not necessarily imply successful cross-audience transfer - this can be attributed to overfitting on the same audience. Thus, transfer performance, rather than reconstruction accuracy alone, guides our model selection in KuaiRec.

\paragraph{Curve-Parameter and Residual Ablations.}
We investigate how the choice of residual functions, their fixed constants, and the allocation of learned coordinates affect transfer accuracy. Figure~\ref{fig:app-kuairec-atoms} compares Gaussian and sinusoidal residual combinations, selecting G20 with $\sin(3\pi u)$. Figure~\ref{fig:app-kuairec-gaussian-grid} examines Gaussian means and standard deviations, selecting $(\mu,\sigma)=(0.20,0.12)$, while Figure~\ref{fig:app-kuairec-sine-n} selects the sinusoidal frequency $n=3\pi$. We additionally search video-specific ($V$) versus watch-style-specific ($C$) parameter allocations. Figure~\ref{fig:app-kuairec-burr-mask} supports the selected allocation $(\lambda,c,k,\alpha,\beta)=(V,C,C,C,C)$, confirming that separating video-specific variation from shared behavioral variation is important for accurate transfer.

\begin{figure}[t]
    \centering
    \begin{minipage}[t]{0.48\textwidth}
        \centering
        \includegraphics[width=\linewidth]{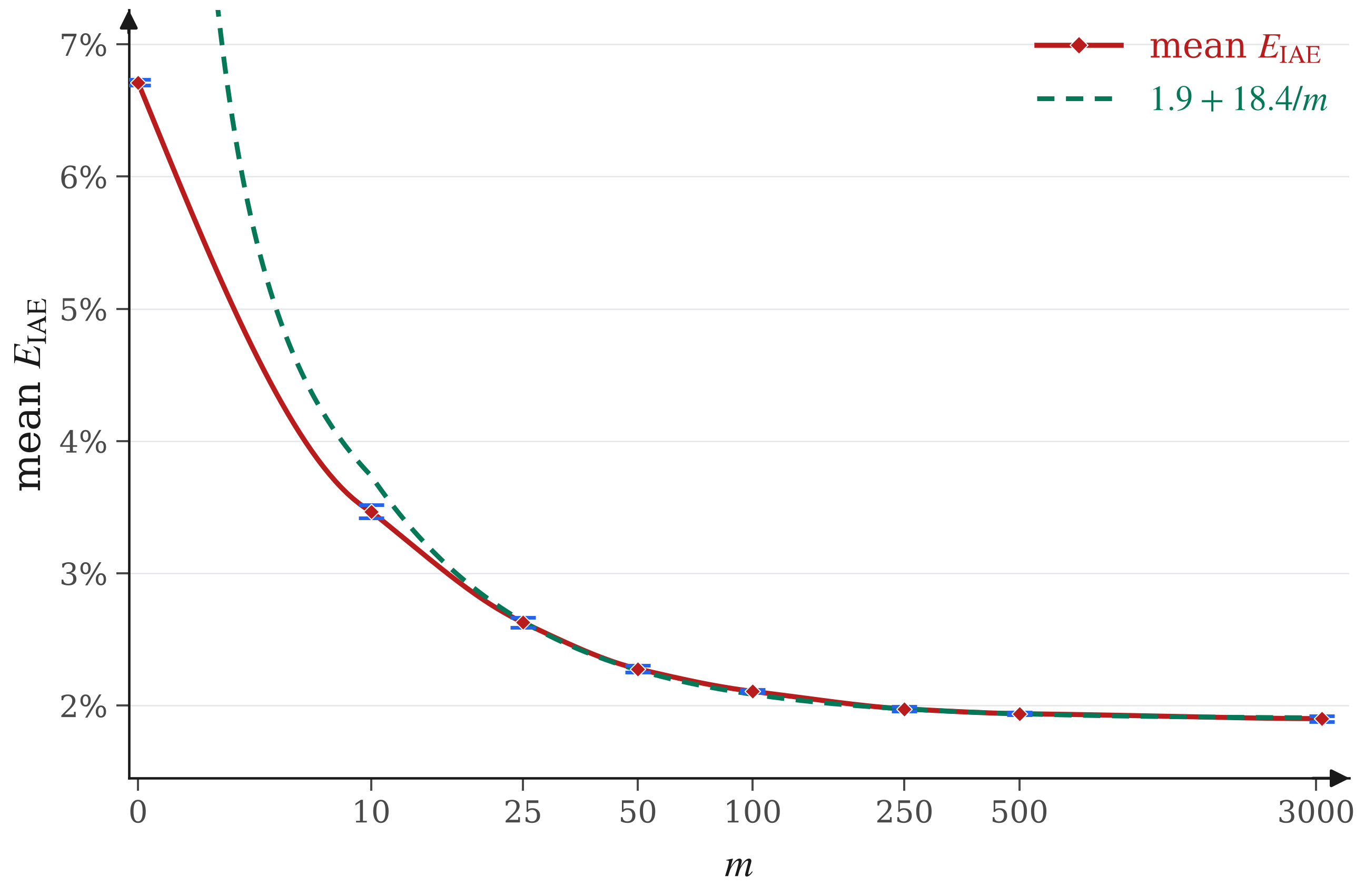}
        \captionof{figure}{Transfer mean $E_{\mathrm{IAE}}$ vs target-audience watches per video $m$. }
        \label{fig:app-kuairec-information}
    \end{minipage}
    \hfill
    \begin{minipage}[t]{0.48\textwidth}
        \centering
        \includegraphics[width=\linewidth]{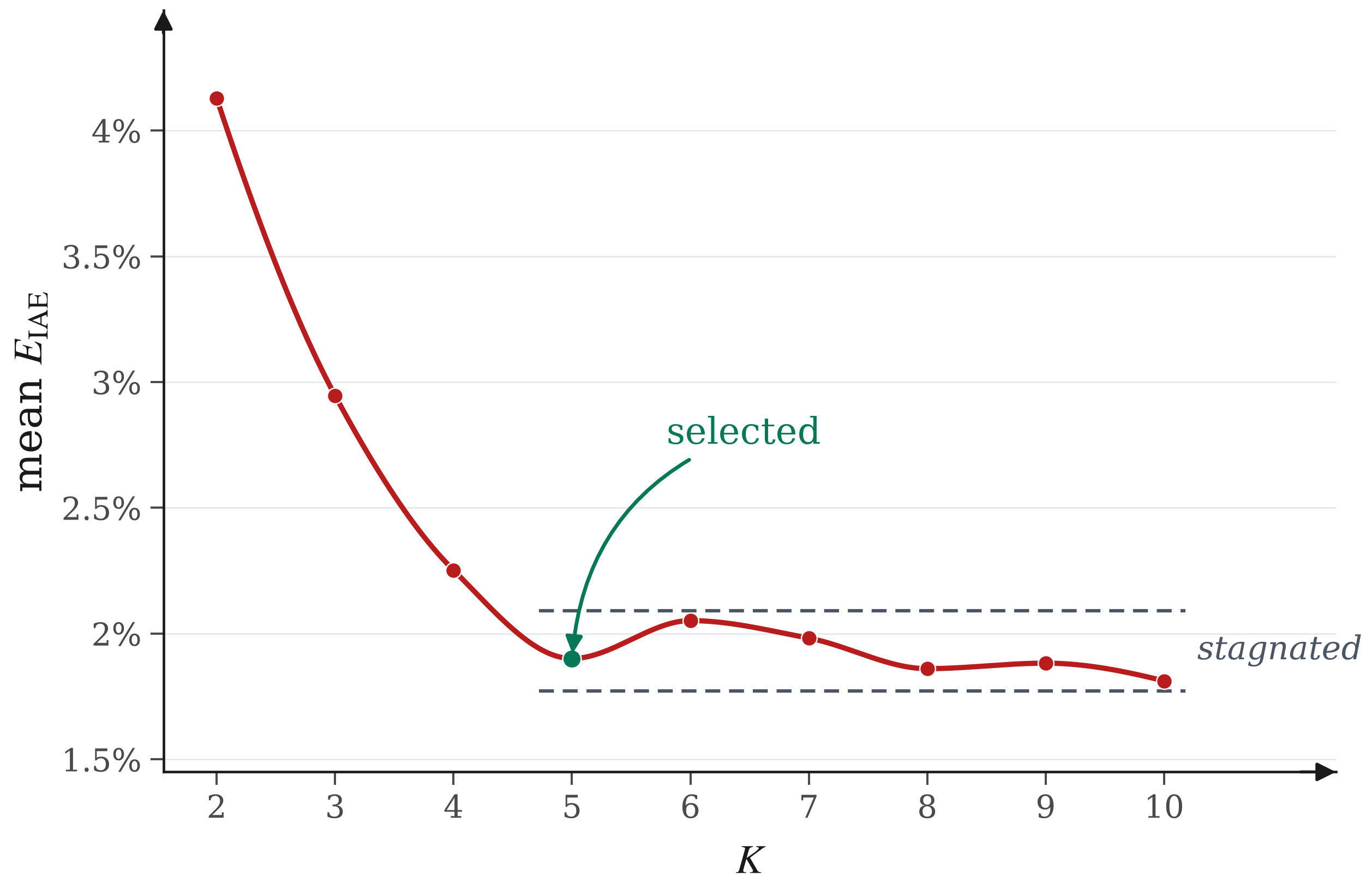}
        \captionof{figure}{Transfer mean $E_{\mathrm{IAE}}$ vs number of watch-style classes $K$. }
        \label{fig:app-kuairec-k}
    \end{minipage}

    \vspace{0.9em}

    \begin{minipage}[t]{0.48\textwidth}
        \centering
        \includegraphics[width=\linewidth]{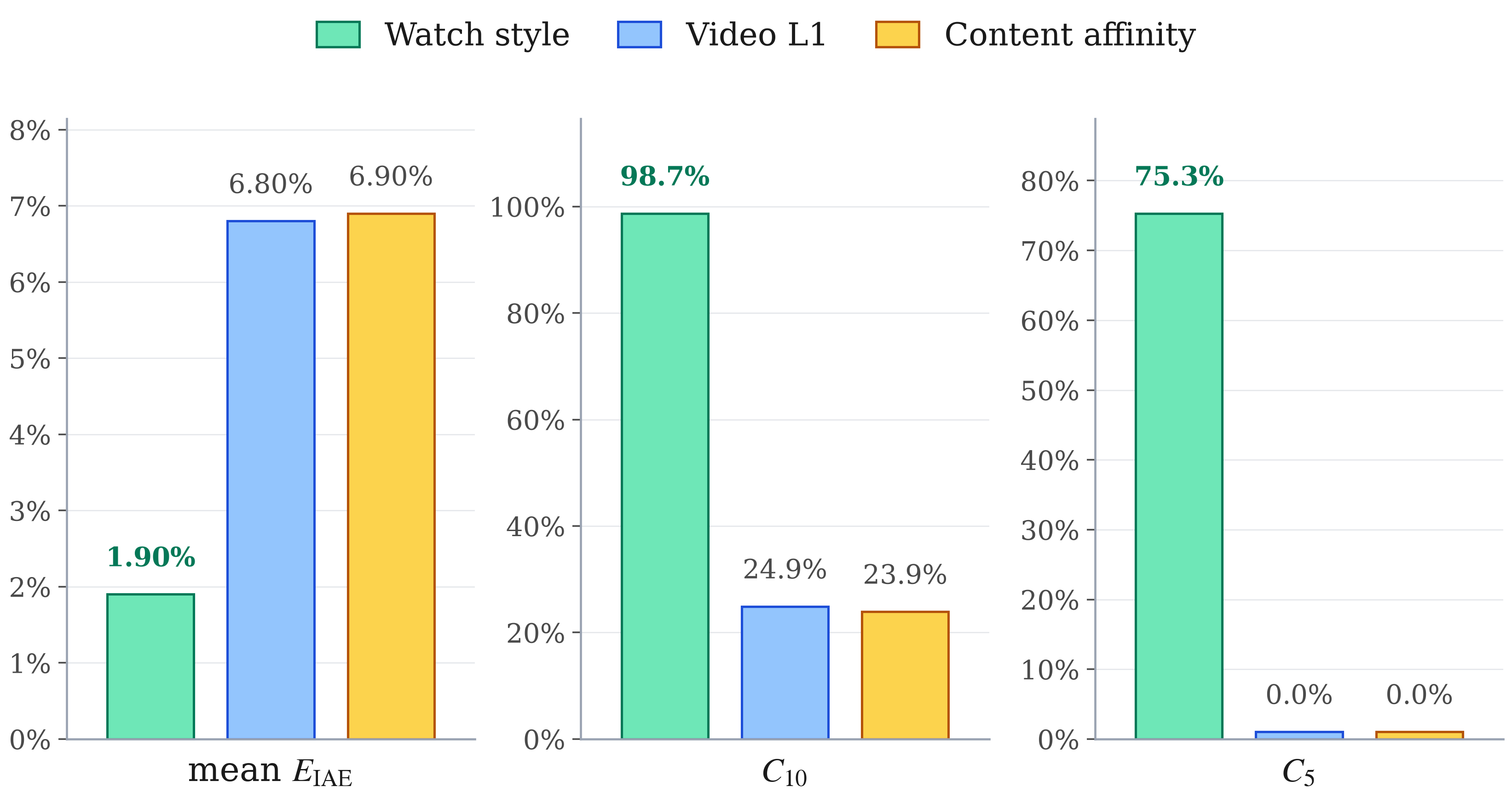}
        \captionof{figure}{Effect of Type of class division on transfer mean $E_{\mathrm{IAE}}$ for 3 types of classes: watch style, video category and content affinity.}
        \label{fig:app-kuairec-taxonomies}
    \end{minipage}
    \hfill
    \begin{minipage}[t]{0.45\textwidth}
        \centering
        \includegraphics[width=\linewidth]{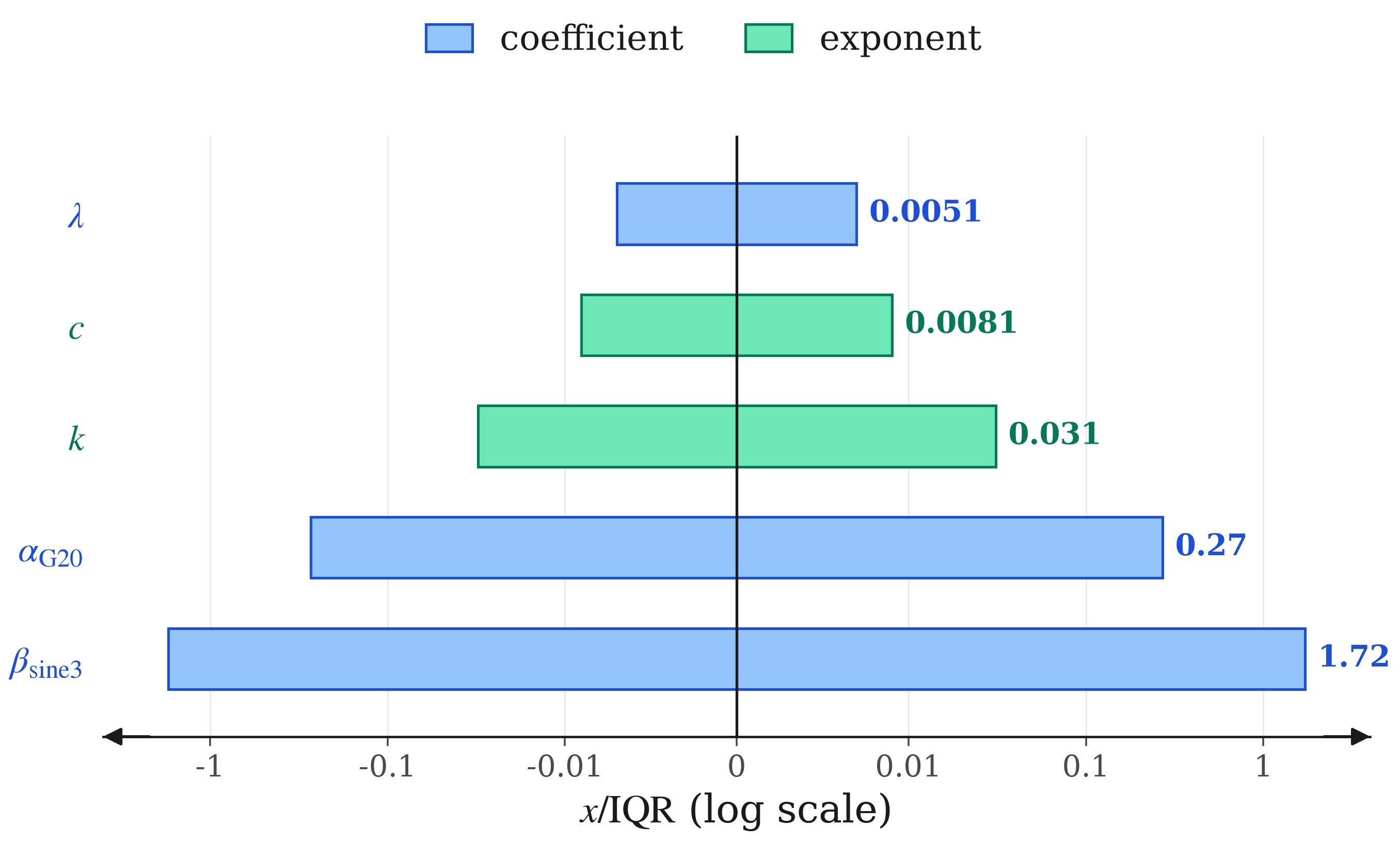}
        \captionof{figure}{Sensitivity of fitted parameters on log scale.}
        \label{fig:app-kuairec-sensitivity}
    \end{minipage}

    \begin{minipage}[t]{0.56\textwidth}
        \centering
        \includegraphics[width=\linewidth]{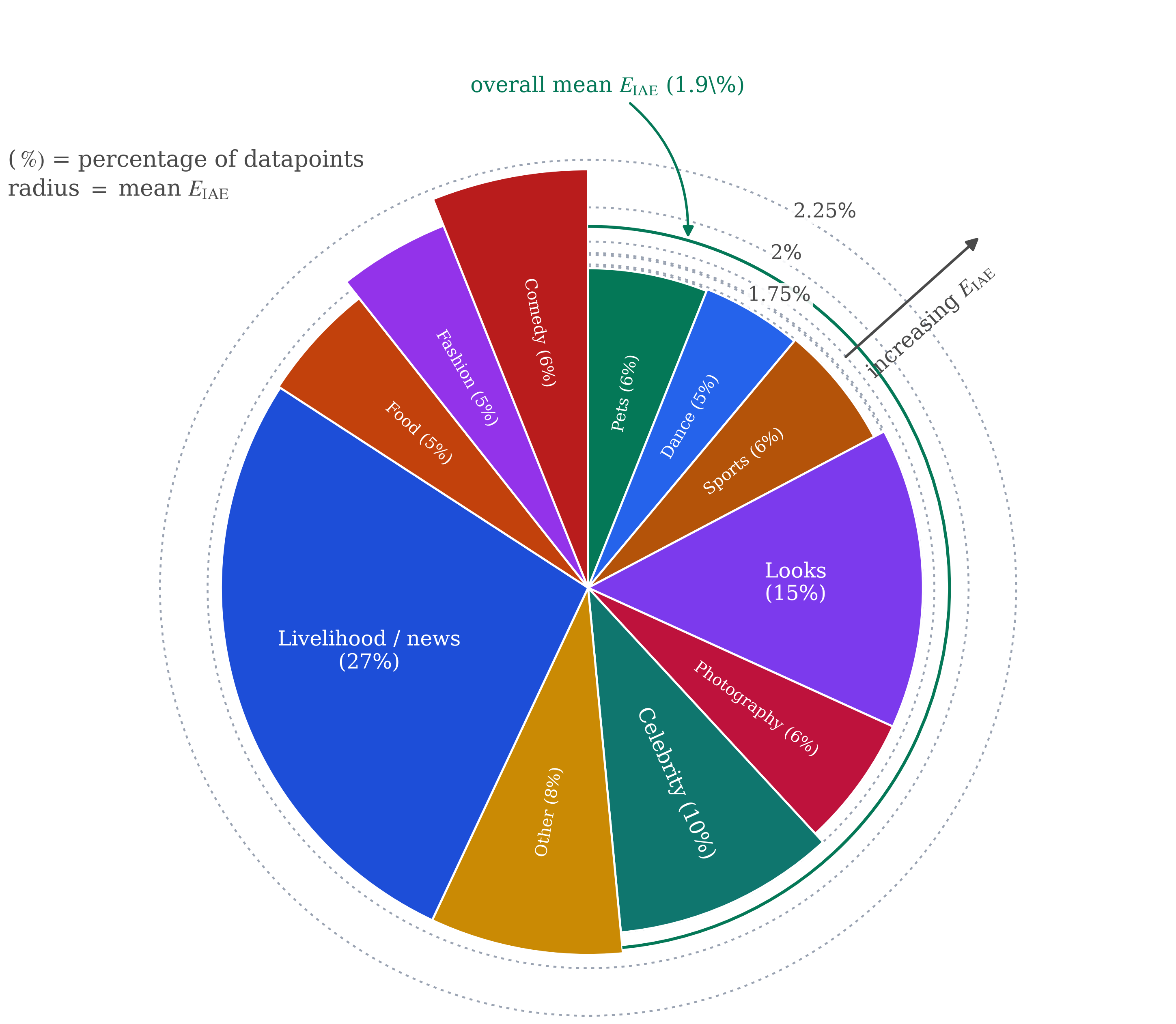}
        \captionof{figure}{Transfer mean $E_{\mathrm{IAE}}$ by video category.}
        \label{fig:app-kuairec-categories}
    \end{minipage}
    \hfill
    \begin{minipage}[t]{0.40\textwidth}
        \centering
        \includegraphics[width=\linewidth]{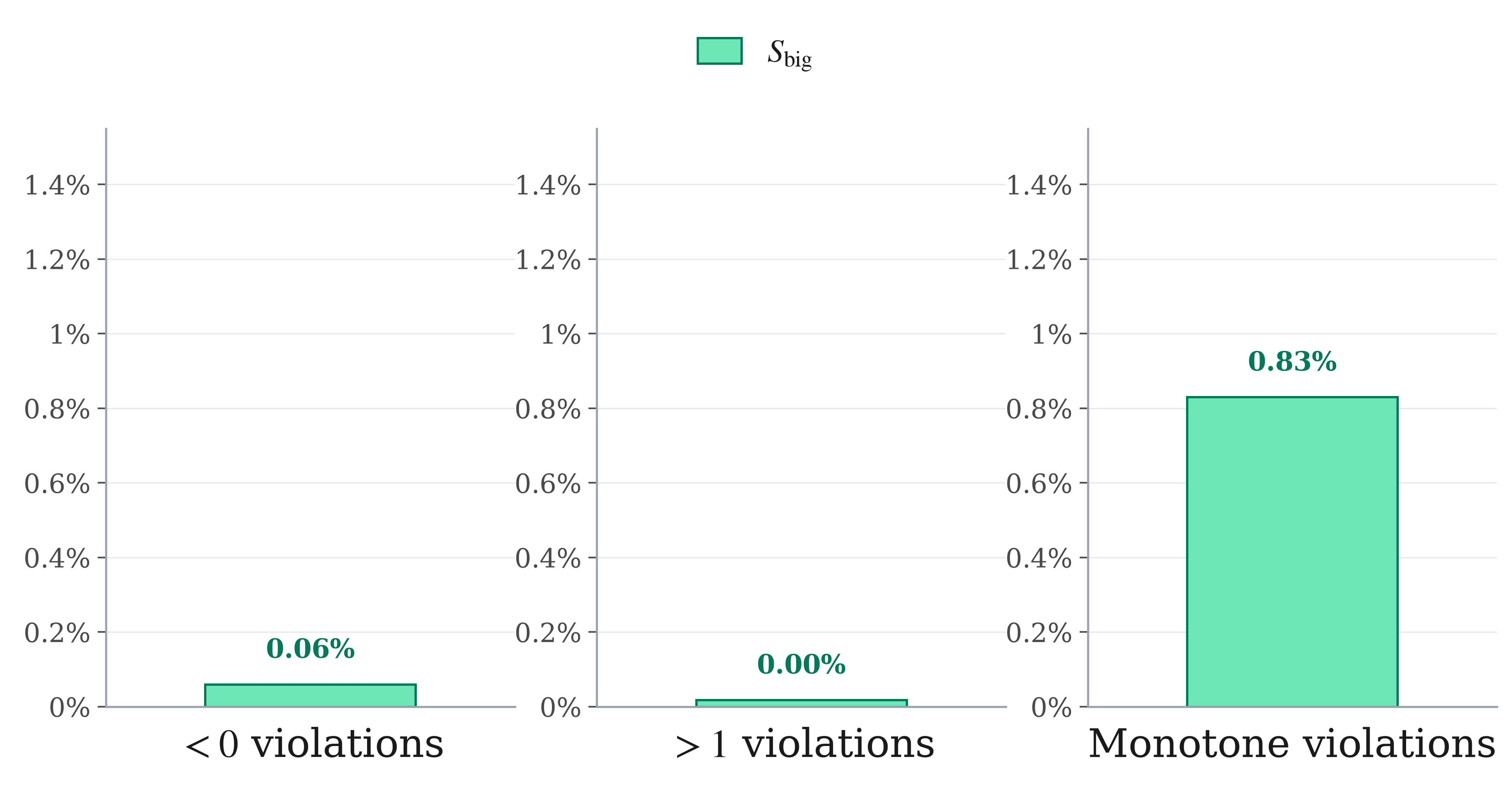}
        \captionof{figure}{Geometric constraint violations for KuaiRec transfer.}
        \label{fig:app-kuairec-geometry}
    \end{minipage}
\end{figure}

\paragraph{Parameter Sensitivity.}
We evaluate the sensitivity of the selected model by perturbing each fitted parameter and measuring the largest change that increases reconstruction error by at most $5\%$. Figure~\ref{fig:app-kuairec-sensitivity} reports these perturbations normalized by each parameter's interquartile range. The Burr parameters $(\lambda,c,k)$ are considerably more sensitive than the Gaussian and sinusoidal residual amplitudes, indicating that the base curve coordinates are more tightly constrained.

\paragraph{Target-Audience Information Budget.}
Our transfer method uses the target-audience watch-style proportions $\pi_{v,\mathrm{big},c}$. To determine how much target-audience information is necessary, we estimate these proportions using only $m$ target-audience watches per video, without observing their retention trajectories. Figure~\ref{fig:app-kuairec-information} shows that mean transfer $E_{\mathrm{IAE}}$ decreases rapidly as $m$ increases, approaching the full-mixture performance of $1.90\%$. In particular, $m=250$ achieves approximately $1.97\%$, indicating that accurate cross-audience transfer requires relatively limited target-audience information. Furthermore, we see that the mean transfer closely follows the curve $E_{\mathrm{IAE}} = 1.9 + \frac{18.4}{m} \propto \frac{1}{m}$.

\paragraph{Number and Definition of Classes.}
We examine the effect of the number $K$ of watch-style classes and alternative class definitions on transfer accuracy. Figure~\ref{fig:app-kuairec-k} shows that increasing $K$ from $2$ to $5$ substantially improves performance, after which the error largely stabilizes; we therefore select $K=5$ to balance accuracy and model complexity. Figure~\ref{fig:app-kuairec-taxonomies} further compares behavioral watch-style classes against video-category and content-affinity classes. Watch-style classes achieve $1.90\%$ mean $E_{\mathrm{IAE}}$, compared with $6.80\%$ and $6.90\%$ for the alternatives, demonstrating that behavioral class definitions are particularly important for cross-audience transfer.

\paragraph{Robustness Across Video Categories.}
We evaluate whether the selected model's transfer accuracy varies substantially across video-content categories. Figure~\ref{fig:app-kuairec-categories} reports the mean $E_{\mathrm{IAE}}$ for each category, together with its proportion of the evaluation set. Prediction errors remain close to the overall mean of $1.90\%$, with relatively small differences across categories. This suggests that the learned watch-style representation transfers effectively across diverse video content.

\paragraph{Geometric Validity.}
Finally, we examine whether the predicted retention curves satisfy their intended geometric constraints before projection. Figure~\ref{fig:app-kuairec-geometry} shows that only $0.06\%$ of evaluated points violate nonnegativity, none exceed one, and $0.83\%$ violate monotonicity. Thus, the selected approximator remains geometrically well behaved despite being optimized as a flexible functional representation rather than an exact survival distribution.

\section{Adapting Prior Work Time-Series and Event-Time Baselines to Video Engagement Prediction}
\label{app:wellposedness-timeseries}

We describe how established time-series and event time baselines DeepTime~\cite{woo2023learning},
Deep Survival Machines (DSM)~\cite{nagpal2021deep},
and Dynamic-DeepHit~\cite{lee2019dynamic} are used for engagement prediction. \textcolor{gray}{\textbf{DeepTime is content-agnostic, whereas our DSM and Dynamic-DeepHit adaptations incorporate room representations at inference time, as detailed below. For the KuaiRec cross-transfer experiments, all three receive the audience source-curve from Kuairec-small.}}

\paragraph{DeepTime for Predicting Engagement.}
DeepTime represents a time series using a weighted combination of the output of a learnt neural network. Let $\tau\in[0,1]$ denote normalized time, and let
$g_{\varphi}:[0,1]\to\mathbb{R}^{d}$ be a neural network parameterized by $\varphi$. The
predicted retention $\widehat{y}(\tau)$ at $\tau$ is
\[
    \widehat{y}(\tau)
    =
    w^\top g_{\varphi}(\tau),
\]
where $w\in\mathbb{R}^{d}$ is a learnt coefficient vector obtained by ridge regression on the training data. As DeepTime does not have any mechanism to input room-representations at inference time, it's adaptation is content-agnostic.

For KuaiRec cross transfer experiment, the coefficient $w$ is obtained by ridge regression of $g_{\varphi}$ on that video's small-audience curve $\widehat S^{\mathrm{small}}$, and the same $w$ is used at test time to predict $\widehat S^{\mathrm{big}}$. Thus the source curve is given at inference in the KuaiRec setting.

\paragraph{Deep Survival Machines (DSM) for Predicting Engagement.}
DSM was originally designed to predict distributions of random event times. We adapt it to predict complete engagement trajectories as follows. Fix $\Delta\in(0,1)$ (we use $\Delta=0.1$), and let
$m=\lceil 1/\Delta\rceil-1$. For each $i\in\{1,\ldots,m\}$,
define the random event time
\[
U_{i\Delta}(r)
=
\inf\left\{
u\geq u_r^*:
O_r(u)\leq i\Delta\max_{v\in[0,1]}O_r(v)
\right\},
\]
where $u_r^*$ is the normalized time of peak occupancy in room $r$.
If the threshold is never reached, the observation is right-censored
at $u=1$. For each $i$, DSM models the survival function of $U_{i\Delta}$
as a mixture of $K$ Weibull distributions:
\[
S_i(u)
=
P(U_{i\Delta}>u)
=
\sum_{k=1}^{K}
\pi_{i,k}
\exp\left[
-\left(\frac{u}{\eta_{i,k}}\right)^{\beta_{i,k}}
\right],
\qquad
\sum_{k=1}^{K}\pi_{i,k}=1,
\]
where $\pi_{i,k}\geq0$ are mixture weights, $\eta_{i,k}>0$
are scale parameters, and $\beta_{i,k}>0$ are shape parameters.
Thus, each $S_i$ has $3K-1$ independent parameters. To learn these parameters, we collect one event-time observation
$u_r^i$ from each training room $r$, representing the first
post-peak crossing of the $i\Delta$ occupancy threshold, or
$u_r^i=1$ if censored. Let $\mathcal R_i^{\mathrm{obs}}$ and
$\mathcal R_i^{\mathrm{cen}}$ denote the observed and censored
training rooms, respectively. We minimize the negative
log-likelihood
\[
\mathcal L_i
=
-\sum_{r\in\mathcal R_i^{\mathrm{obs}}}
\log\!\left(-S_i'(u_r^i)\right)
-\sum_{r\in\mathcal R_i^{\mathrm{cen}}}
\log S_i(1).
\]
where $S_i'(u)$ denotes the derivative of $S_i(u)$ with respect to $u$. Once trained, we can calculate a predicted threshold-crossing time from each mixture
\[
\bar u_i
=
\min\left\{1,\mathbb E[U_{i\Delta}]\right\}
=
\min\left\{1,\int_0^\infty S_i(u)\,du\right\}.
\]
We apply isotonic regression to enforce
$\bar u_m\leq\cdots\leq\bar u_1$. Additionally, we train a neural network $f_{\phi}:\mathbb{R}^{256}\to[0,\infty)$
that maps a room to its peak occupancy.
The input is the concatenation of the mean and the last of that room's $128$-dimensional segment embeddings (all segments of the room).
We fit $f_{\phi}$ on training rooms and, at inference, evaluate it on the test room's embeddings. The predicted occupancy curve $\widehat O_r(u)$ is then obtained by linearly interpolating through the points \( \bar u_{m+1} := 0, \bar u_m, \hdots, \bar u_1 \) followed by normalization. Specifically, 
\[
\widehat O_r(u)
=
f_{\phi}(v_r) \cdot 
\begin{cases}
(k+1)\Delta
-\dfrac{u-\bar u_{k+1}}{\bar u_k-\bar u_{k+1}}
\Delta,
& \bar u_{k+1}\leq u\leq\bar u_k,\quad 1\leq k\leq m,\\[8pt]
\Delta,
& \bar u_1<u\leq 1,
\end{cases}
\]
where $v_r\in\mathbb{R}^{256}$ is the concatenation of the mean and final $128$-dimensional segment representations of room $r$. Thus DSM inputs the room-representations of the test rooms to make a prediction at inference-time and hence is not content-agnostic.

For KuaiRec cross-audience transfer, DSM uses the video's
small-audience retention curve $x_v=\widehat S_v^{\mathrm{small}}$
as its covariate, with conditional survival function
\[
S_i(u\mid x_v)
=
\sum_{k=1}^{K}\pi_{i,k}(x_v)
\exp\left[
-\left(\frac{u}{\eta_{i,k}(x_v)}\right)^{\beta_{i,k}(x_v)}
\right].
\]
During training, hitting times $U_{i\Delta}$ are obtained from
the corresponding big-audience curves. At test time, the
interpolant (peak $1$; no video embeddings) reconstructs the
predicted big-audience curve using only the source-audience
covariate, without accessing the target retention curve.

\paragraph{Dynamic-DeepHit for Predicting Engagement.}
Dynamic-DeepHit was originally designed to predict distributions of random event times from longitudinal observations. We adapt it to predict complete engagement trajectories using the same random event times $U_{i\Delta}$, $i\in\{1,\ldots,m\}$, defined for DSM above. Unlike DSM, Dynamic-DeepHit represents event-time distributions discretely. Dynamic-DeepHit partitions the normalized time interval $[0,1]$ into $N$ equal bins (we use $N=50$),
\[
I_j=\left[\frac{j-1}{N},\frac{j}{N}\right],
\qquad j\in\{1,\ldots,N\}.
\]
It then uses $N$ neural networks -- Let $x_{\leq j}$ denote all $128$-dimensional segment embeddings of the room with normalized time at most $j/N$ (mean and last segment). Network $j$ maps $x_{\leq j}$ to an $\mathbb{R}^{m}$ vector of logits
for the $m$ hitting times at bin $I_j$.
Stacking these outputs, adding a separate outcome for right-censored events, and applying a softmax over all $N+1$ outcomes for each event $i$ yields
$p\in\mathbb{R}^{m(N+1)}$ with
\[
p_{i,j}=P\left(U_{i\Delta}\in I_j\right),
\qquad
p_{i,\mathrm{cen}}=P(U_{i\Delta}>1),
\qquad
p_{i,j},p_{i,\mathrm{cen}}\geq 0,
\qquad
\sum_{j=1}^{N}p_{i,j}+p_{i,\mathrm{cen}}=1,
\]
for $i\in\{1,\ldots,m\}$ and $j\in\{1,\ldots,N\}$.
Thus there are $N$ independent probabilities per event-time distribution. As in DSM, we collect one event-time observation $u_r^i$ from each training room $r$, representing the first post-peak crossing of the $i\Delta$ occupancy threshold, or $u_r^i=1$ if censored. Let $\mathcal R_i^{\mathrm{obs}}$ and $\mathcal R_i^{\mathrm{cen}}$ denote the observed and censored training rooms, respectively. Censoring occurs only at $u_r^i=1$. We learn these probabilities from the observed and censored event times across training rooms, using the negative log-likelihood
\[
\mathcal L_i
=
-\sum_{r\in\mathcal R_i^{\mathrm{obs}}}
\log p_{i,j(r)}
-\sum_{r\in\mathcal R_i^{\mathrm{cen}}}
\log p_{i,\mathrm{cen}},
\]
where $j(r)$ is the bin containing $u_r^i$,
and $\mathcal R_i^{\mathrm{obs}}$ and $\mathcal R_i^{\mathrm{cen}}$
denote rooms with observed and right-censored threshold crossings,
respectively. The training objective additionally includes Dynamic-DeepHit's ranking loss, computed using the cumulative probabilities over the $N$ observed event-time bins. Once trained, we calculate the expected threshold-crossing times, capped at the observation horizon,
\[
\bar u_i
=
\mathbb E[\min(U_{i\Delta},1)]
=
\sum_{j=1}^{N}\tau_j p_{i,j}
+p_{i,\mathrm{cen}},
\]
where $\tau_j$ is the midpoint of bin $I_j$.
We apply isotonic regression to enforce
$\bar u_m\leq\cdots\leq\bar u_1$.
The predicted occupancy curve is then reconstructed exactly as in the DSM adaptation, by linearly interpolating through
$\bar u_{m+1}:=0,\bar u_m,\ldots,\bar u_1$
and normalization by a learned NN-predicted peak occupancy $f_\phi(v_r)$. Thus Dynamic-DeepHit also takes the room representations of the test rooms to make a prediction and is not content-agnostic.

For KuaiRec cross transfer, Dynamic-DeepHit receives the same source curve $\widehat S^{\mathrm{small}}$ as a length-one visit (linearly mapped), with hitting times $U_{i\Delta}$ from $\widehat S^{\mathrm{big}}$ and the interpolant constructed as in the DSM transfer setting. Thus Dynamic-DeepHit receives the source audience curve in the KuaiRec setting.

\section{On the Well-Posedness, Validity and Sufficiency of Specific Research Questions.}
\label{app:wellposednessARQ}

In assessing the sufficiency of the experimental evaluation, it is important to distinguish between additional experiments necessary to substantiate the stated contributions and experiments that would merely strengthen or extend the work. The latter constitute valuable directions for future research but are distinct from the evidence required to establish the claims of this paper. We believe that our extensive experimental evaluation provides sufficient and compelling evidence to substantiate the stated contributions. Below, we further discuss the sufficiency of our experimental evaluation, the validity of our methodological choices, and the well-posedness of specific research questions.

\subsection{On the Well-Posedness of the Fixed-Prefix Forecasting Question.}
\label{app:dynamic-vs-fixed-prefix}

\begin{figure*}[t]
    \centering
    \includegraphics[width=\textwidth]{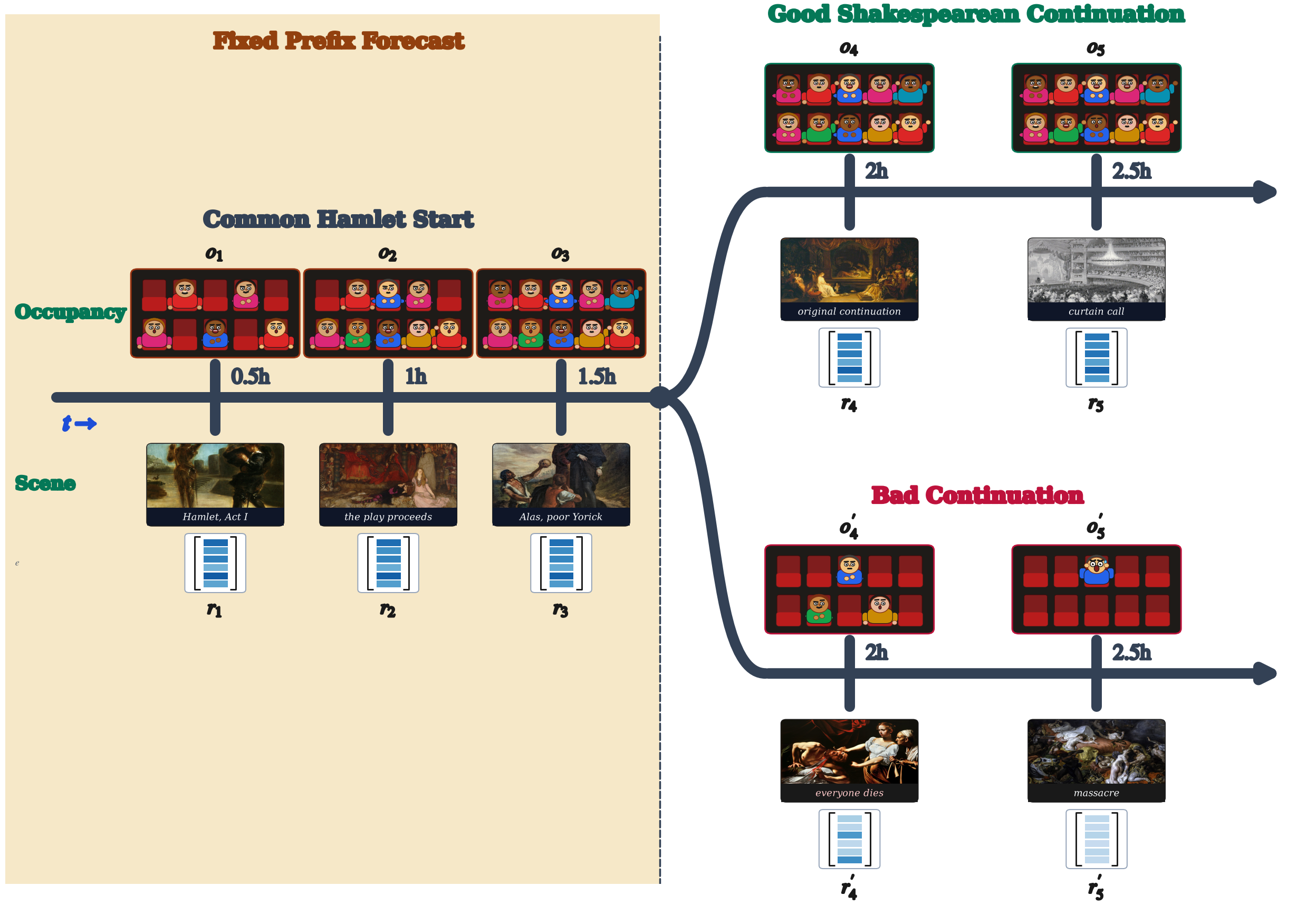}
    \caption{Fixed-prefix forecasting is ill-posed: Identical observed prefixes can lead to different future occupancy trajectories depending on subsequent video content.}
    \label{fig:fixed-prefix-ambiguity}
\end{figure*}

The fixed-prefix forecasting problem, which we do not study, asks us to predict future engagement using only the room representations observed up to a fixed cutoff. We hereby show via an example that without additional suitable assumptions about future content, this problem is not well-posed. Consider the example in Figure~\ref{fig:fixed-prefix-ambiguity}, where a live stream begins with a performance of Shakespeare's Hamlet. Time progresses from left to right, with audience occupancy shown above the timeline and the corresponding scenes and their video representations below it. After the common opening scenes, the performance may follow two different continuations: a good continuation that faithfully follows the original play, maintaining audience engagement, or a bad continuation that abruptly turns into a chaotic parody in which everyone dies, causing upset viewers to leave. Both continuations share the same initial representations $r_1,r_2,r_3$, but differ in their subsequent representations $(r_4,r_5)$ and $(r'_4,r'_5)$, yielding different occupancies $(o_4,o_5)$ and $(o'_4,o'_5)$.

Fixed-prefix forecasting asks for a function $f$ satisfying
\[
f(r_1,r_2,r_3)=(o_4,o_5)
\quad\text{and}\quad
f(r_1,r_2,r_3)=(o'_4,o'_5).
\]
However, $o_4\neq o'_4$ and $o_5\neq o'_5$, so no deterministic function $f$ can satisfy both requirements. In contrast, our dynamically updated prediction problem seeks a function $f$ satisfying
\[
\begin{aligned}
f(r_1,r_2,r_3,r_4)&=o_4,\\
f(r_1,r_2,r_3,r'_4)&=o'_4,\\
f(r_1,r_2,r_3,r_4,r_5)&=o_5,\\
f(r_1,r_2,r_3,r'_4,r'_5)&=o'_5.
\end{aligned}
\]
These requirements are consistent because the inputs distinguish the two continuations. The fundamental distinction is that future room content is not uniquely determined by its observed prefix. After producing $r_1,r_2,r_3$, the content creator may \underline{choose} entirely different subsequent content, yielding different possible representations $r_4$ and corresponding audience responses. Hence, the same observed prefix can admit arbitrarily different future occupancy trajectories, making exact fixed-prefix forecasting ill-posed in general. 

\subsection{On the Scope and Scale of Experimental Validation.}
\label{app:large-scale-validation}

A natural question is whether additional large-scale datasets
are needed to validate structured curve prediction. However,
such evaluations require datasets containing the specific
information needed for our prediction tasks. As shown in Table~\ref{tab:dataset-availability},
our primary prediction task requires both engagement
trajectories and time-stamped content representations.
Among the examined datasets, KuaiLive-M3 provides both,
whereas KuaiRand, Tenrec, YouTube-8M, and KuaiRec lack
at least one of these requirements. Consequently, these
datasets cannot directly support the same content-conditioned
prediction experiment. KuaiRec nevertheless provides
retention data for the same videos under disjoint viewer
populations, enabling our complementary cross-audience
transfer experiment.

\begin{table}[t]
\centering
\caption{Dataset suitability for engagement prediction: availability of retention trajectories, time-stamped video embeddings, and cross-audience observations.}
\label{tab:dataset-availability}
\small
\setlength{\tabcolsep}{5pt}
\begin{tabular}{lccc}
\toprule
\textbf{Dataset}
& \makecell{\textbf{Retention}\\\textbf{data}}
& \makecell{\textbf{Time-stamped}\\\textbf{embeddings}}
& \makecell{\textbf{Cross-audience}\\\textbf{data}} \\
\midrule
KuaiLive-M3
& \textcolor{green!60!black}{\ding{51}}
& \textcolor{green!60!black}{\ding{51}}
& \textcolor{red}{\ding{55}} \\
KuaiRand
& \textcolor{green!60!black}{\ding{51}}
& \textcolor{red}{\ding{55}}
& \textcolor{red}{\ding{55}} \\
Tenrec
& \textcolor{red}{\ding{55}}
& \textcolor{red}{\ding{55}}
& \textcolor{red}{\ding{55}} \\
YouTube-8M
& \textcolor{red}{\ding{55}}
& \textcolor{green!60!black}{\ding{51}}
& \textcolor{red}{\ding{55}} \\
KuaiRec
& \textcolor{green!60!black}{\ding{51}}
& \textcolor{red}{\ding{55}}
& \textcolor{green!60!black}{\ding{51}} \\
\bottomrule
\end{tabular}
\end{table}

Importantly, our experiments are already large-scale.
We evaluate KuaiLive-M3 using all \textcolor{blue}{$\mathbf{20,214}$} eligible
live room datapoints (each containing at least $50$ distinct viewers), wheras KuaiRec contains \textcolor{blue}{$\mathbf{10,728}$} video datapoints. Together, these experiments provide
large-scale empirical validation of structured curve
prediction and its robustness to cross-audience transfer.
Additional production deployment studies would assess
operational effectiveness, a distinct question from
predictive accuracy on held-out real-world data.

\subsection{On the Generalizability of Dataset-Specific Curve Families.}
\label{app:dataset-specific-curves}

A natural question is whether selecting different curve families
for KuaiLive-M3 and KuaiRec limits the generalizability of our
approach. We argue that these choices reflect fundamental
differences between the two engagement settings, rather than
a limitation of structured curve representations.

\begin{figure*}[t]
    \centering

    \begin{subfigure}[t]{0.48\textwidth}
        \centering
        \includegraphics[width=\linewidth]{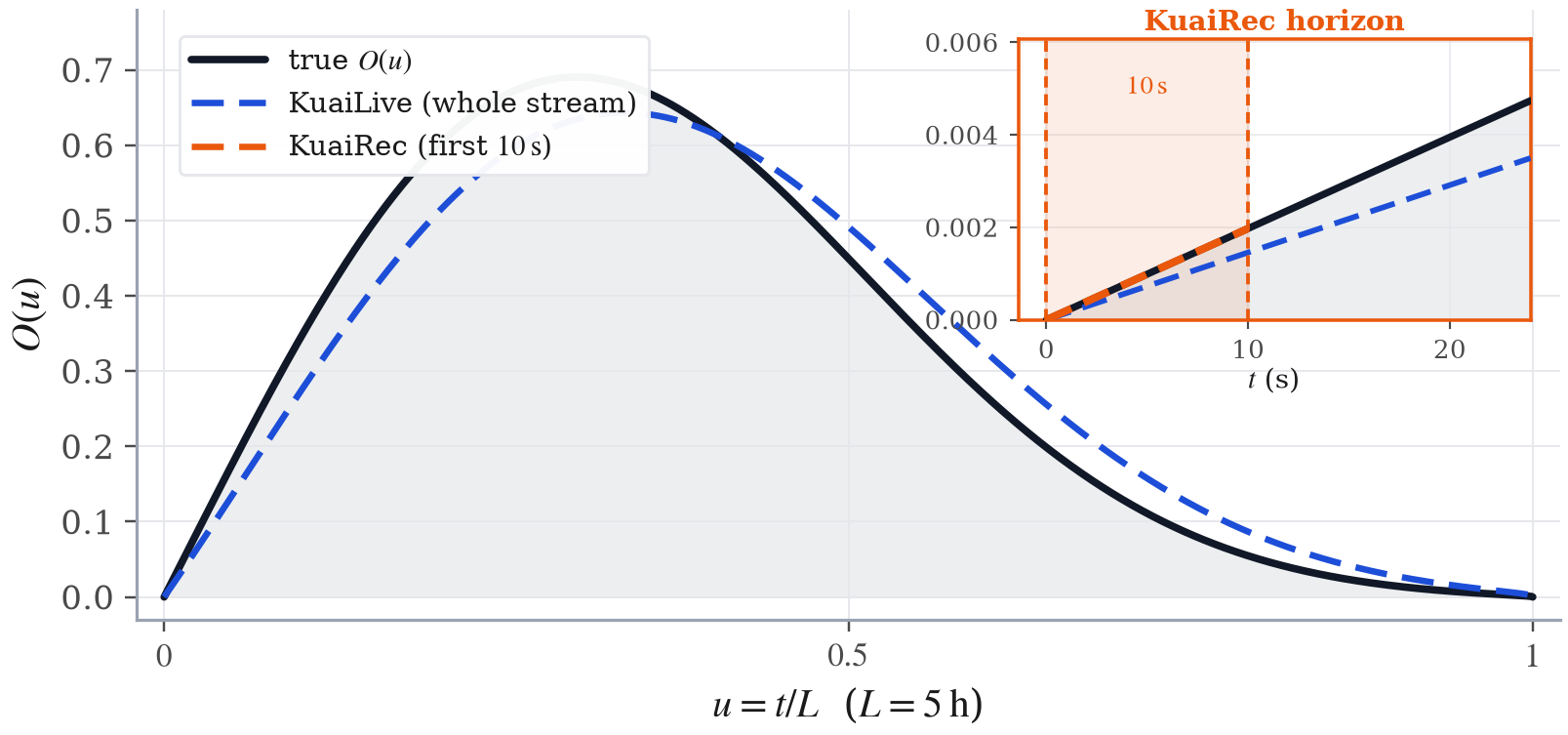}
        \caption{Illustration of the different prediction horizons
        in short-form videos and live streams.}
        \label{fig:app-o-approx-horizon}
    \end{subfigure}
    \hfill
    \begin{subfigure}[t]{0.48\textwidth}
        \centering
        \includegraphics[width=\linewidth]{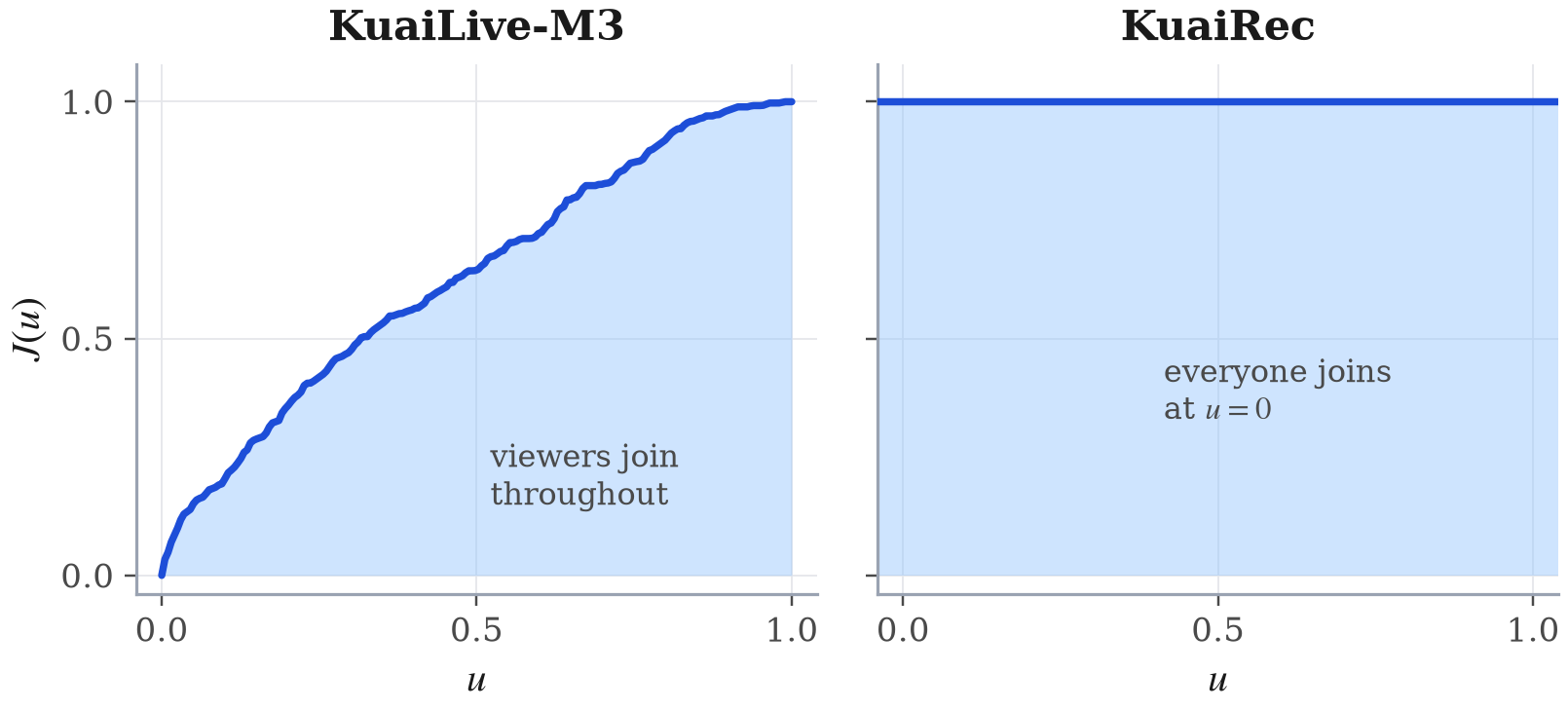}
        \caption{Cumulative joining dynamics: gradual arrivals
        in KuaiLive-M3 versus immediate entry in KuaiRec.}
        \label{fig:app-j-join-compare}
    \end{subfigure}

    \vspace{0.5em}
    \begin{subfigure}[t]{0.48\textwidth}
        \centering
        \includegraphics[width=\linewidth]{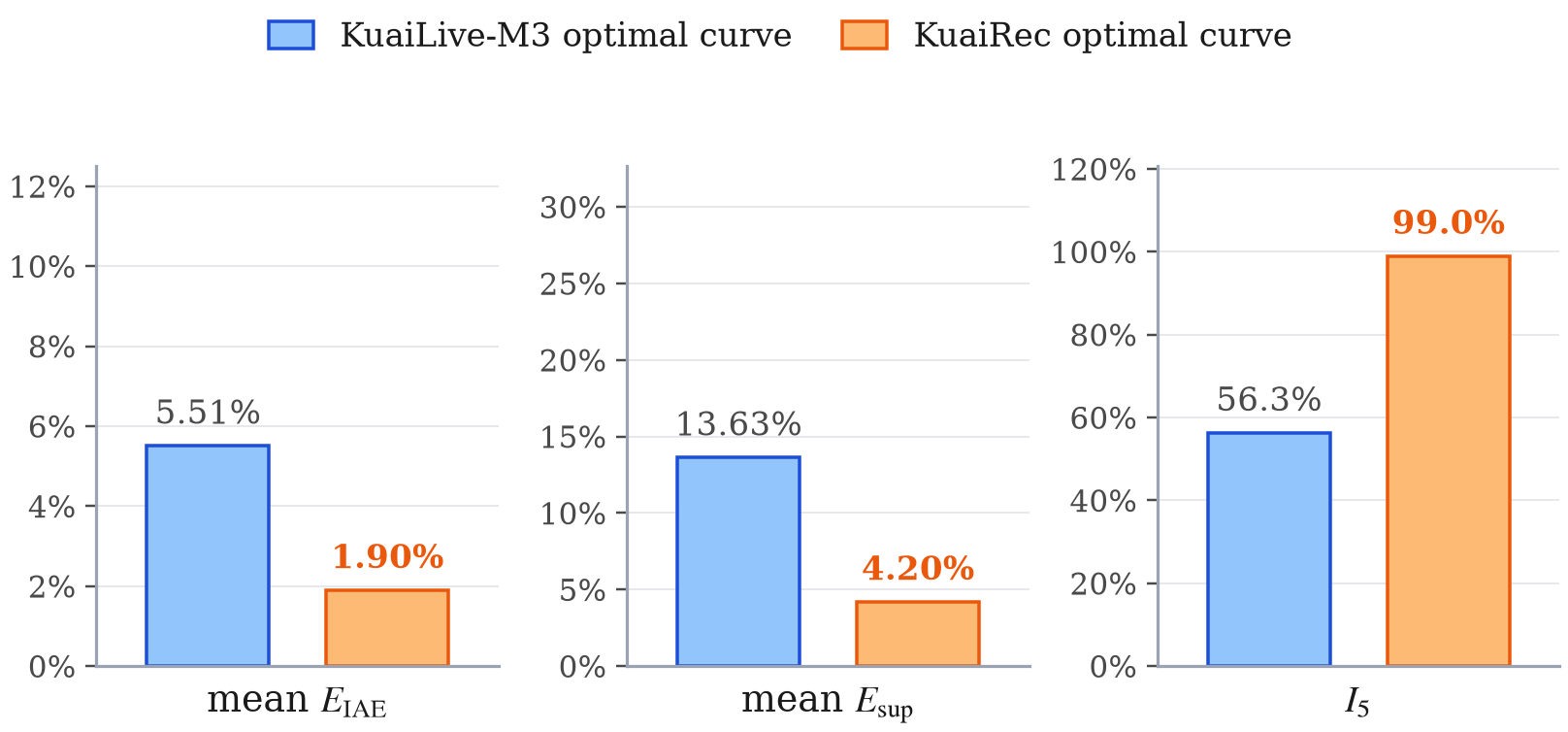}
        \caption{Prediction accuracy of the optimal structured
        curves on their respective datasets.}
        \label{fig:app-o-approx-compare}
    \end{subfigure}
    \hfill
    \begin{subfigure}[t]{0.48\textwidth}
        \centering
        \includegraphics[width=\linewidth]{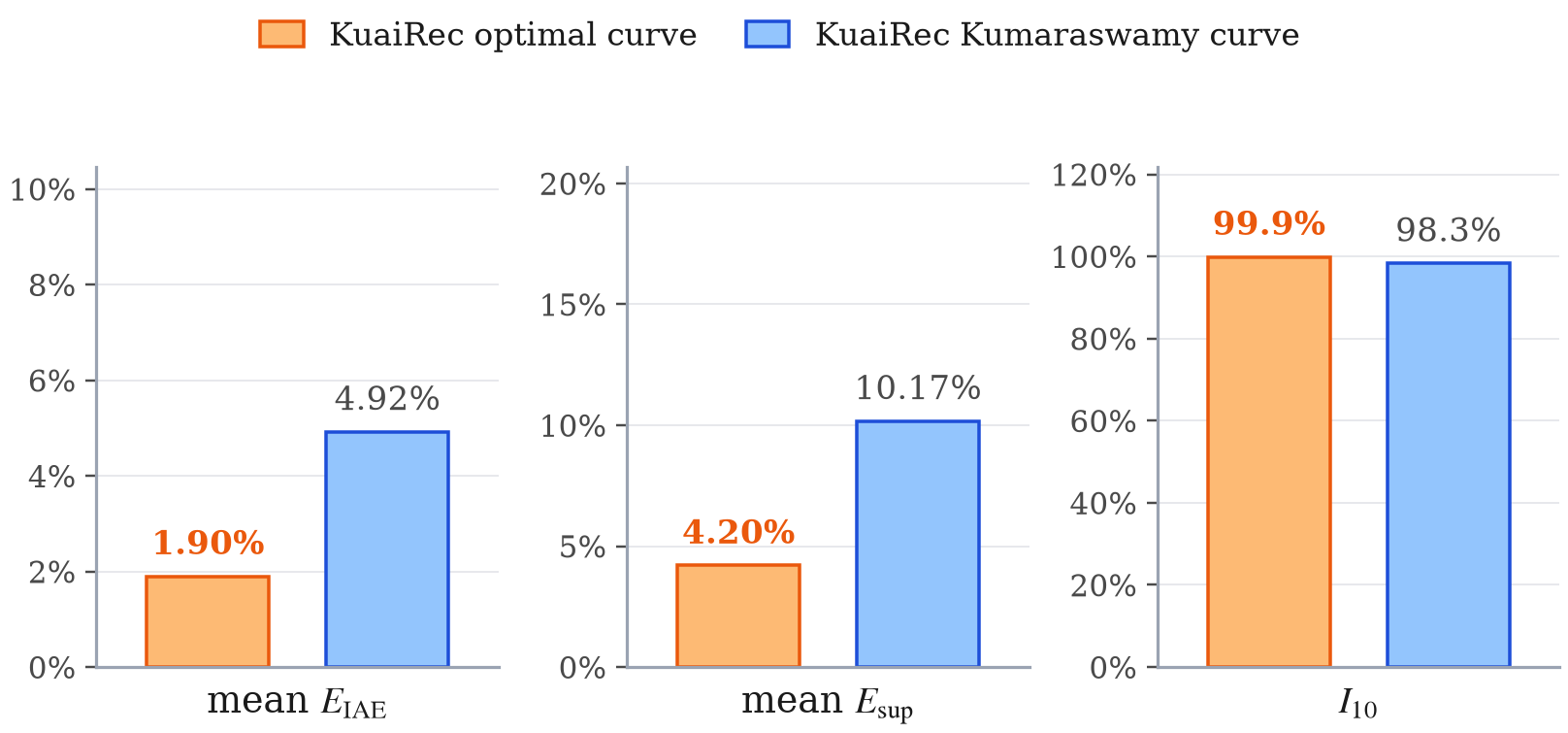}
        \caption{Performance of the KuaiLive-M3 curve family on KuaiRec compared with the selected KuaiRec family.}
        \label{fig:app-kuairec-template-compare}
    \end{subfigure}

    \caption{Differences in engagement dynamics and
    structured curve approximations across KuaiLive-M3
    and KuaiRec.}
    \label{fig:app-curve-comparisons}
\end{figure*}

\paragraph{Different temporal scales.}
KuaiRec contains short-form videos of approximately $10$ seconds,
whereas KuaiLive-M3 consists of interactive live streams with
a mean duration of $6.39$ hours. Figure~\ref{fig:app-o-approx-horizon}
illustrates this substantial difference in prediction horizons.
Consequently, the engagement dynamics represented by the two
datasets operate on fundamentally different temporal scales,
making different curve families appropriate.

\paragraph{Different joining dynamics.}
In KuaiLive-M3, viewers may join a room at arbitrary times,
producing a gradually increasing cumulative joining curve
$J(u)$. In contrast, all viewers of a KuaiRec video \underline{must} begin
watching at $u=0$ (as the videos are non-interactive), so the joining-time distribution is a
Dirac delta at zero, with $J(u)=1$ for $u\geq0$.
Figure~\ref{fig:app-j-join-compare} illustrates this difference.
Thus, KuaiLive-M3 requires modeling both joining and exiting
dynamics, whereas KuaiRec retention is determined entirely
by viewers' departure behavior.

\paragraph{Different approximation accuracies.}
The substantially shorter duration and simpler joining
dynamics of KuaiRec permit more accurate curve approximation.
Figure~\ref{fig:app-o-approx-compare} shows that the selected
KuaiRec family achieves mean $E_{\mathrm{IAE}}=1.90\%$
and $E_{\mathrm{sup}}=4.20\%$, compared with $5.51\%$
and $13.63\%$, respectively, for KuaiLive-M3.
The corresponding $I_{5}$ coverage is $99.0\%$ for
KuaiRec and $56.3\%$ for KuaiLive-M3.
These differences reflect the distinct prediction tasks and should not be interpreted as a direct comparison of model quality across datasets.

\paragraph{Generalization across curve families.}
Importantly, the curve family selected for KuaiLive-M3
also performs reasonably well on KuaiRec, although it
is just not optimal. Figure~\ref{fig:app-kuairec-template-compare}
shows that the cure-Kumaraswamy family achieves
$4.92\%$ mean $E_{\mathrm{IAE}}$, $10.17\%$ mean
$E_{\mathrm{sup}}$, and $98.3\%$ $I_{10}$ coverage on
KuaiRec, compared with $1.90\%$, $4.20\%$, and
$99.9\%$ for the selected KuaiRec family.
Thus, the KuaiLive-M3 family retains high coverage
even outside its original engagement setting.

Overall, dataset-specific curve selection is a feature
of our methodology rather than a limitation: the framework
selects compact functional representations appropriate
to the geometry of each engagement process. \textbf{\textcolor{gray}{Our contribution
is the structured representation and prediction of complete
engagement trajectories, not the claim that one particular
parametric family must be optimal across all datasets.}}

\subsection{On the Methodological Innovations in Structured Curve based Engagement Prediction.}
\label{app:technical-novelty}

Our methodology involves several technical innovations beyond
fitting established parametric curves to engagement data.
These include neural prediction of curve coordinates,
systematic selection of functional representations,
behavioral class conditioning for cross-audience transfer,
and joint optimization of interacting engagement processes.
We summarize these innovations and their empirical importance below.

\paragraph{Direct Neural Prediction of Curve Coordinates.}
A central technical innovation is using neural networks to
predict the coordinates of a selected parametric curve directly,
rather than predicting mixture weights over fixed curve components.
In a conventional neural mixture formulation, the component
parameters $\theta_1,\ldots,\theta_K$ are learned from training
data, while the neural network predicts their mixture weights:
\[
\widehat Y_r(u)
=
\sum_{k=1}^{K}
\pi_{r,k}(u)F(u;\theta_k),
\qquad
\pi_r(u)=\operatorname{softmax}(h_\phi(e_{r,\leq u})).
\]
Our formulation instead predicts the coordinates themselves:
\[
\widehat Y_r(u)
=
F\bigl(u;g_\phi(e_{r,\leq u})+b\bigr).
\]
This distinction is particularly important for nonlinear curve
families whose coordinates include sensitive exponent parameters.
On average, a change of only $\Delta a\approx 0.031$
(or $\Delta b\approx 0.031$) in the cure-Kumaraswamy curve
$K(u;a,b,q)=q+(1-q)(1-u^a)^b$ produces approximately a
$1\%$ change in the mean $E_{\text{IAE}}$. Despite this sensitivity, our GRU successfully
learns these coordinates directly to a high precision, achieving substantially
better prediction accuracy than the neural mixture alternative.

\begin{figure*}[t]
    \centering

    \begin{subfigure}[t]{0.48\textwidth}
        \centering
        \includegraphics[width=\linewidth]{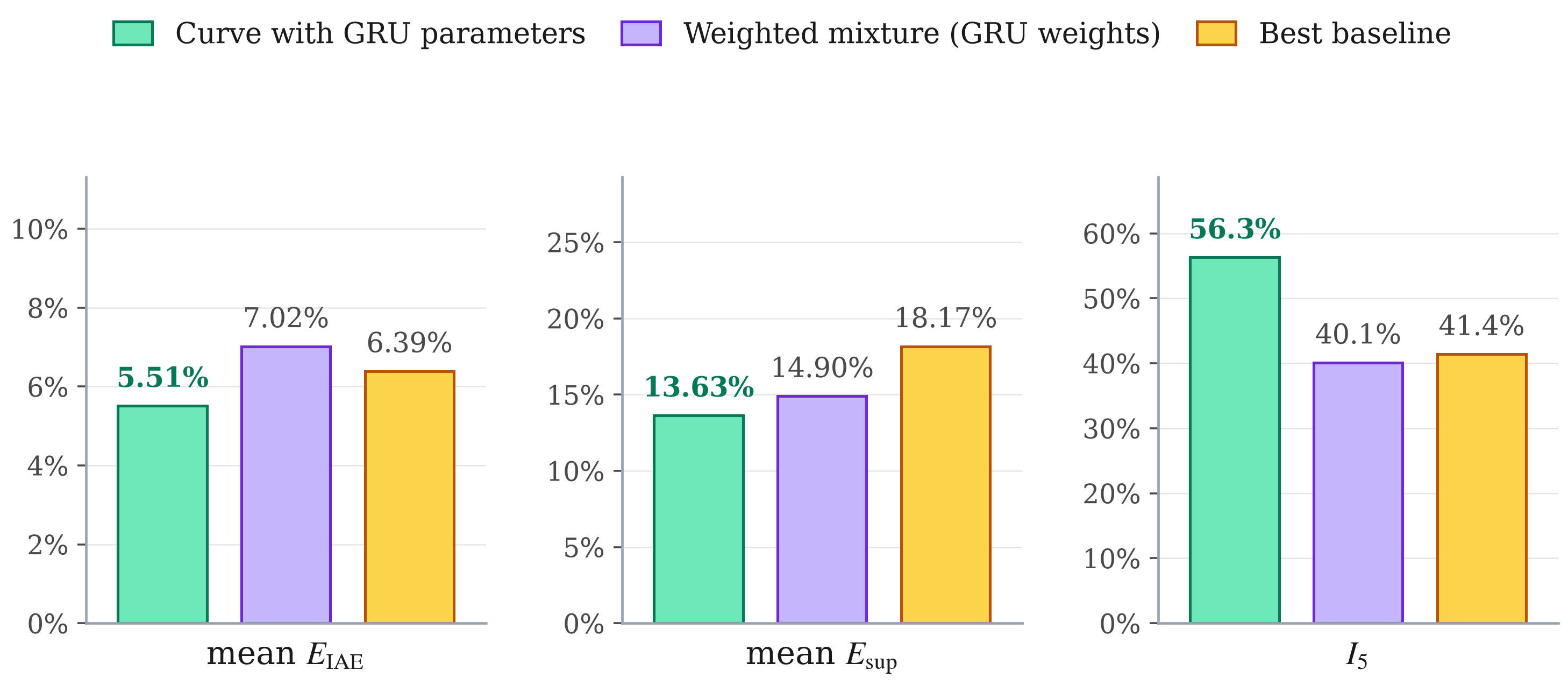}
        \caption{Direct coordinate prediction versus neural mixtures.}
        \label{fig:app-live-kumar-mix}
    \end{subfigure}
    \hfill
    \begin{subfigure}[t]{0.48\textwidth}
        \centering
        \includegraphics[width=\linewidth]{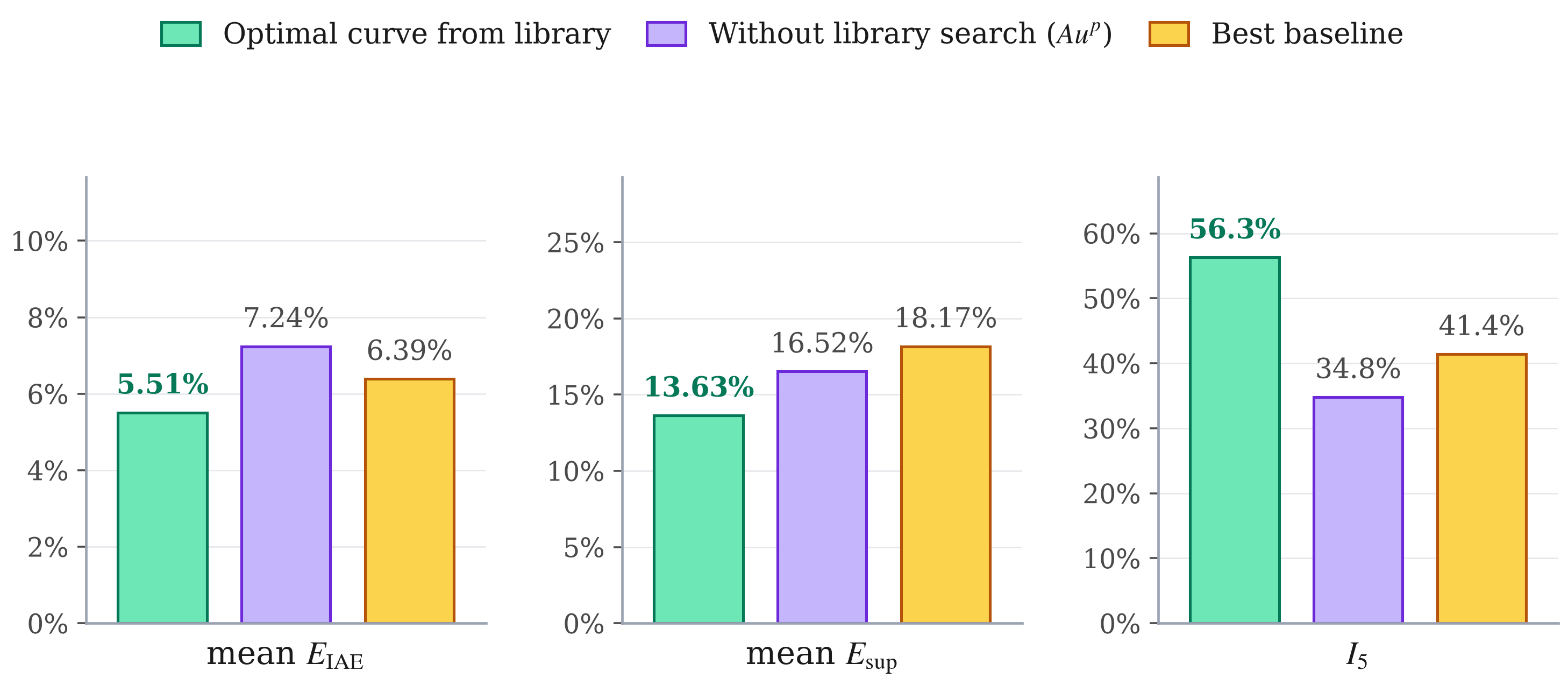}
        \caption{Effect of curve-family selection.}
        \label{fig:app-live-aup}
    \end{subfigure}

    \caption{Empirical importance of functional representation
    selection and direct neural prediction of curve coordinates.}
    \label{fig:app-live-representation-ablations}
\end{figure*}

As shown in Figure~\ref{fig:app-live-kumar-mix}, our approach
achieves $5.51\%$ mean $E_{\mathrm{IAE}}$ and $56.3\%$
$I_5$ coverage, compared with $7.02\%$ and $40.1\%$
for the conventional neural mixture formulation. Notably, the mixture performs worse
than the strongest shared along-curve baseline ($6.39\%$
mean $E_{\mathrm{IAE}}$), whereas direct coordinate prediction
outperforms it. Thus, predicting curve coordinates directly,
rather than merely selecting combinations of fixed curves,
is a key component of our representation.

\paragraph{Library of Functional Representations.}
Another methodological innovation is our library of approximately
$30$ parametric curve families (Appendix~\ref{app:curve-families}),
assembled from classical survival distributions, polynomial
and basis expansions, oscillatory and localized residual
corrections, and hazard-based representations.
Our framework systematically selects appropriate functional
representations instead of assuming a particular curve family.

The importance of this selection is illustrated in
Figure~\ref{fig:app-live-aup}. Since the geometric constraints
require cumulative joining to be bounded in $[0,1]$ and
monotonically nondecreasing, a natural first-guess is the
simple power-law family $Au^p$, with $A\in[0,1]$ and $p>0$. Replacing the selected curve family with this alternative,
while retaining the remaining training procedure, increases
mean $E_{\mathrm{IAE}}$ from $5.51\%$ to $7.24\%$
and reduces $I_5$ coverage from $56.3\%$ to $34.8\%$.
The power-law representation also performs worse than
the strongest baseline.
Thus, neural coordinate prediction alone is insufficient;
selecting a curve family that adequately captures the
geometry of engagement trajectories is equally important step in our methodology.

\paragraph{Behavioral Class Conditioning for Cross-Audience Transfer.}
A further technical innovation is recognizing that behavioral
class conditioning plays fundamentally different roles in
same-audience prediction and cross-audience transfer.
In the former setting, class-specific parameters provide
no meaningful improvement. In the latter, the source
and target audiences may contain different proportions
of viewers exhibiting distinct watching behaviors.
Consequently, representing engagement using shared
watch-style-specific curves allows predictions to adapt
to changes in audience composition.

\begin{figure*}[t]
    \centering

    \begin{subfigure}[t]{0.48\textwidth}
        \centering
        \includegraphics[width=\linewidth]{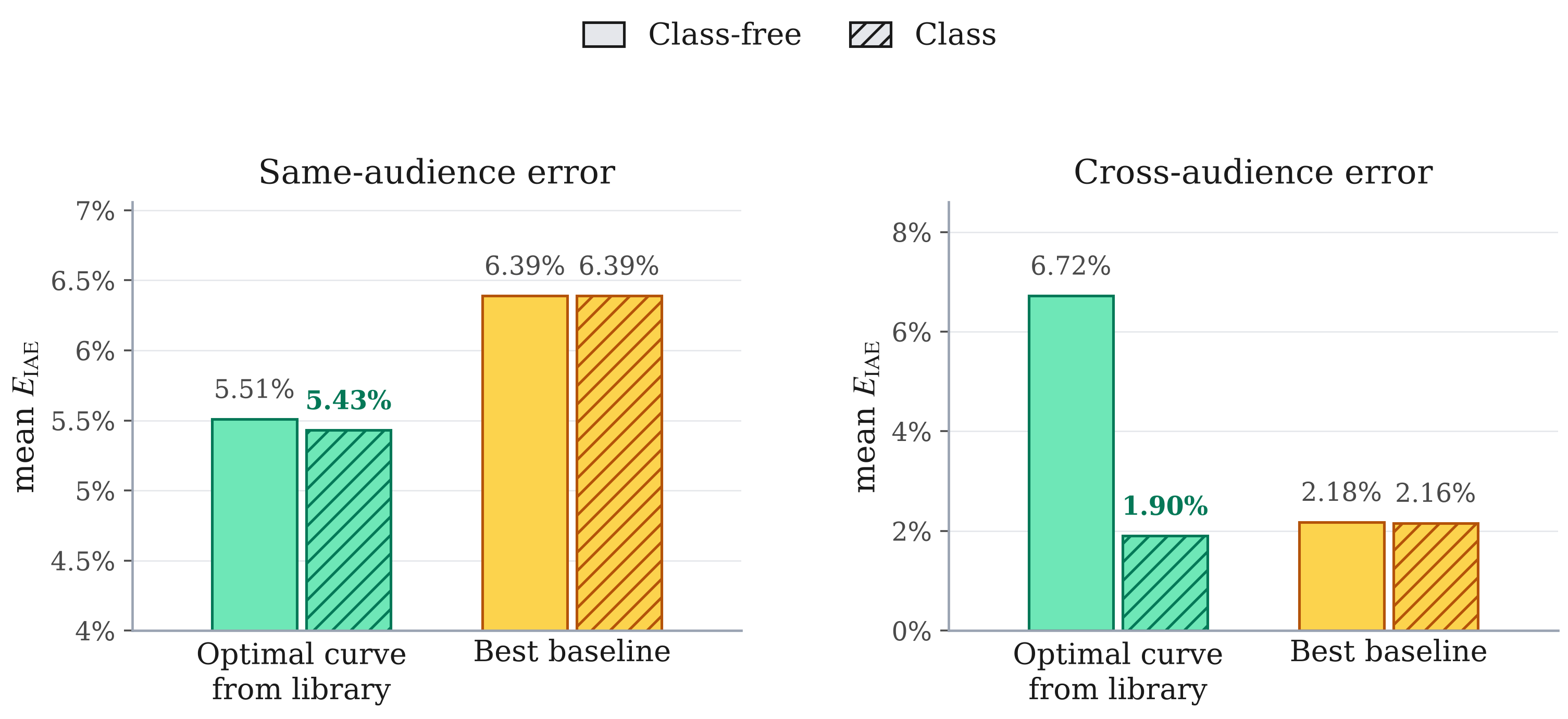}
        \caption{Class conditioning in same-audience
        prediction and cross-audience transfer.}
        \label{fig:app-class-vs-transfer}
    \end{subfigure}
    \hfill
    \begin{subfigure}[t]{0.48\textwidth}
        \centering
        \includegraphics[width=\linewidth]{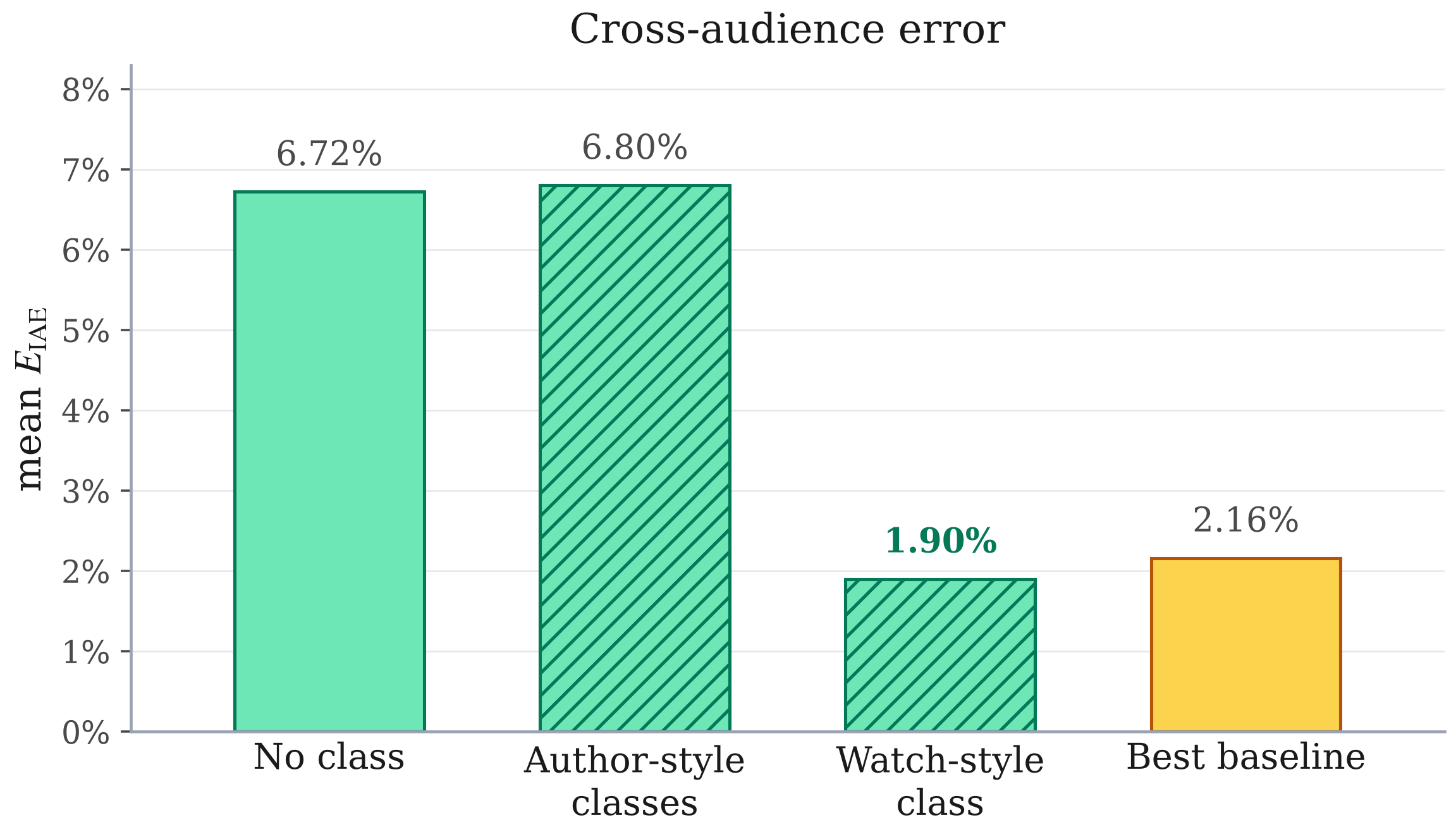}
        \caption{Effect of class definitions on cross-audience transfer.}
        \label{fig:app-cross-audience}
    \end{subfigure}

    \caption{Role of behavioral class conditioning in
    structured engagement prediction and cross-audience transfer.}
    \label{fig:app-class-transfer-comparison}
\end{figure*}

Figure~\ref{fig:app-class-vs-transfer} illustrates this
distinction. Without class conditioning, our structured
model achieves $6.72\%$ mean $E_{\mathrm{IAE}}$ on
cross-audience transfer, worse than the strongest baseline.
Introducing watch-style classes reduces this error to
$1.90\%$, outperforming the competing representations.
Importantly, class conditioning does not yield comparable
systematic improvements for the baselines.

The choice of classes is also essential.
As shown in Figure~\ref{fig:app-cross-audience},
content-creator-based classes perform substantially
worse than behavioral watch-style classes.
The latter achieve $1.90\%$ mean $E_{\mathrm{IAE}}$,
outperforming the strongest baseline, DeepTime ($2.16\%$).
Thus, the improvement is not merely due to partitioning
the training data, but to identifying behavioral categories
that remain meaningful across audience populations.

\begin{figure}[t]
    \centering
    \begin{subfigure}[t]{0.32\textwidth}
        \centering
        \includegraphics[width=\linewidth]{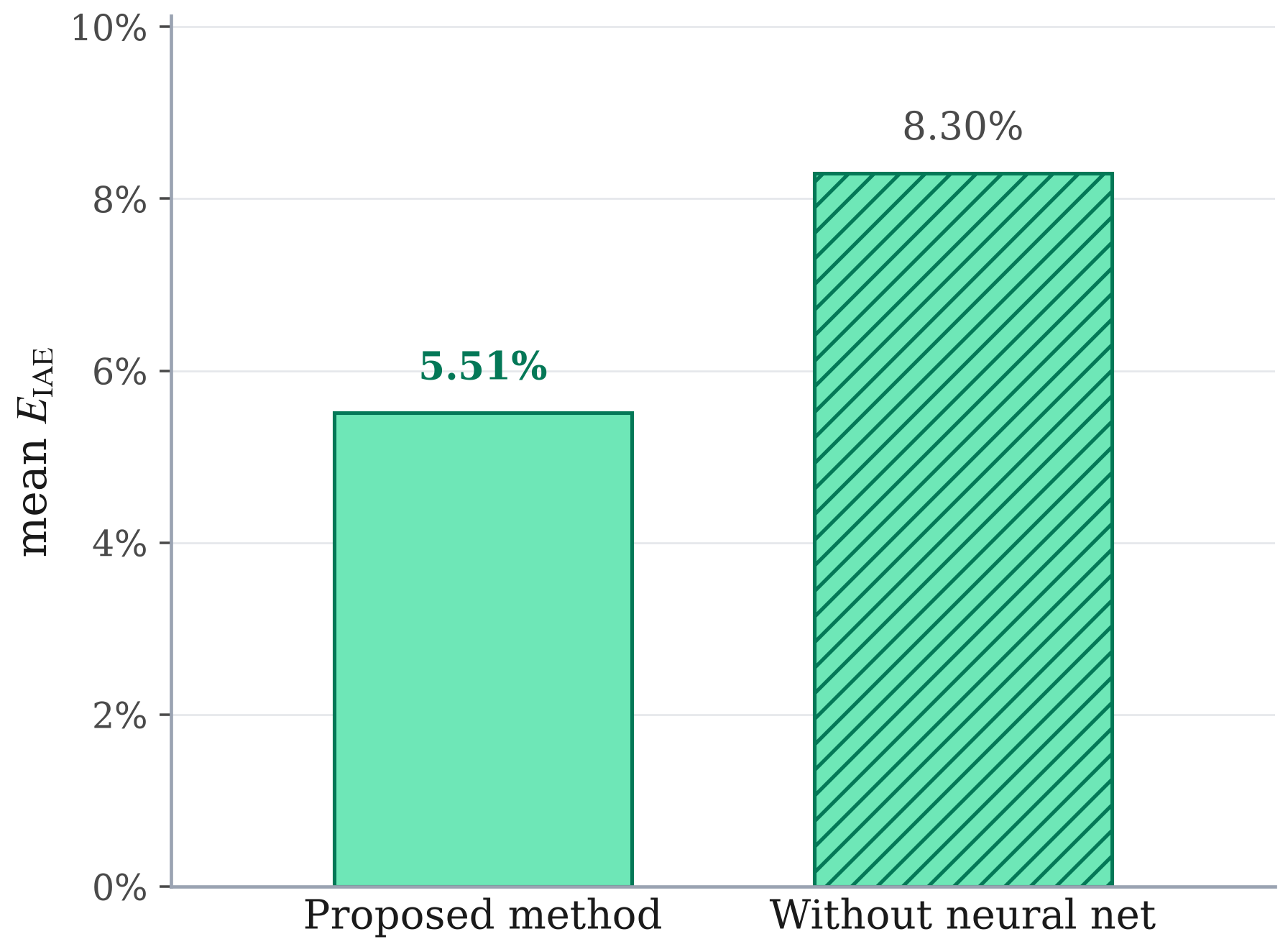}
        \caption{Removing the neural encoder.}
        \label{fig:app-live-no-nn}
    \end{subfigure}
    \hfill
    \begin{subfigure}[t]{0.32\textwidth}
        \centering
        \includegraphics[width=\linewidth]{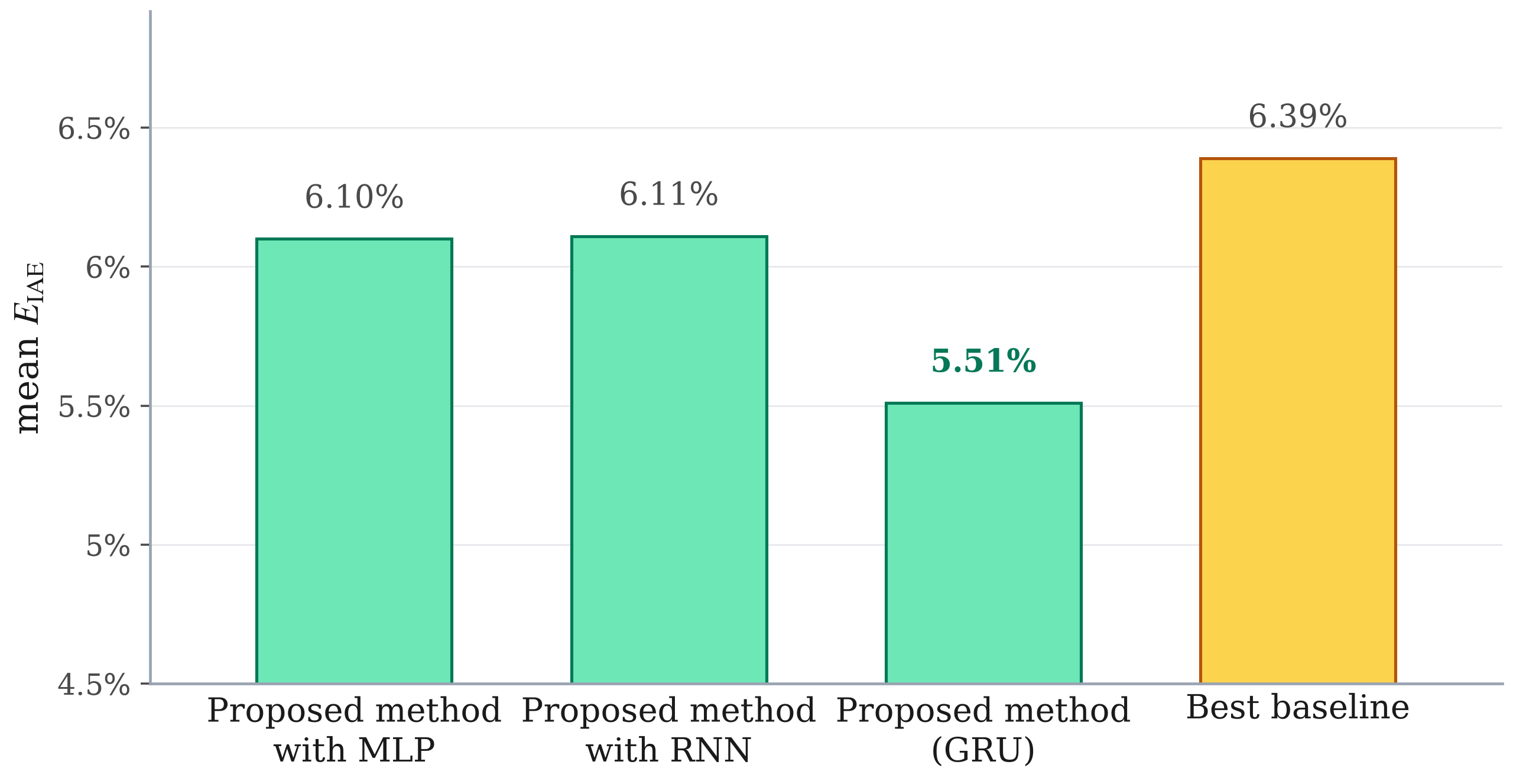}
        \caption{Effect of encoder choice.}
        \label{fig:app-live-encoder}
    \end{subfigure}
    \hfill
    \begin{subfigure}[t]{0.32\textwidth}
        \centering
        \includegraphics[width=\linewidth]{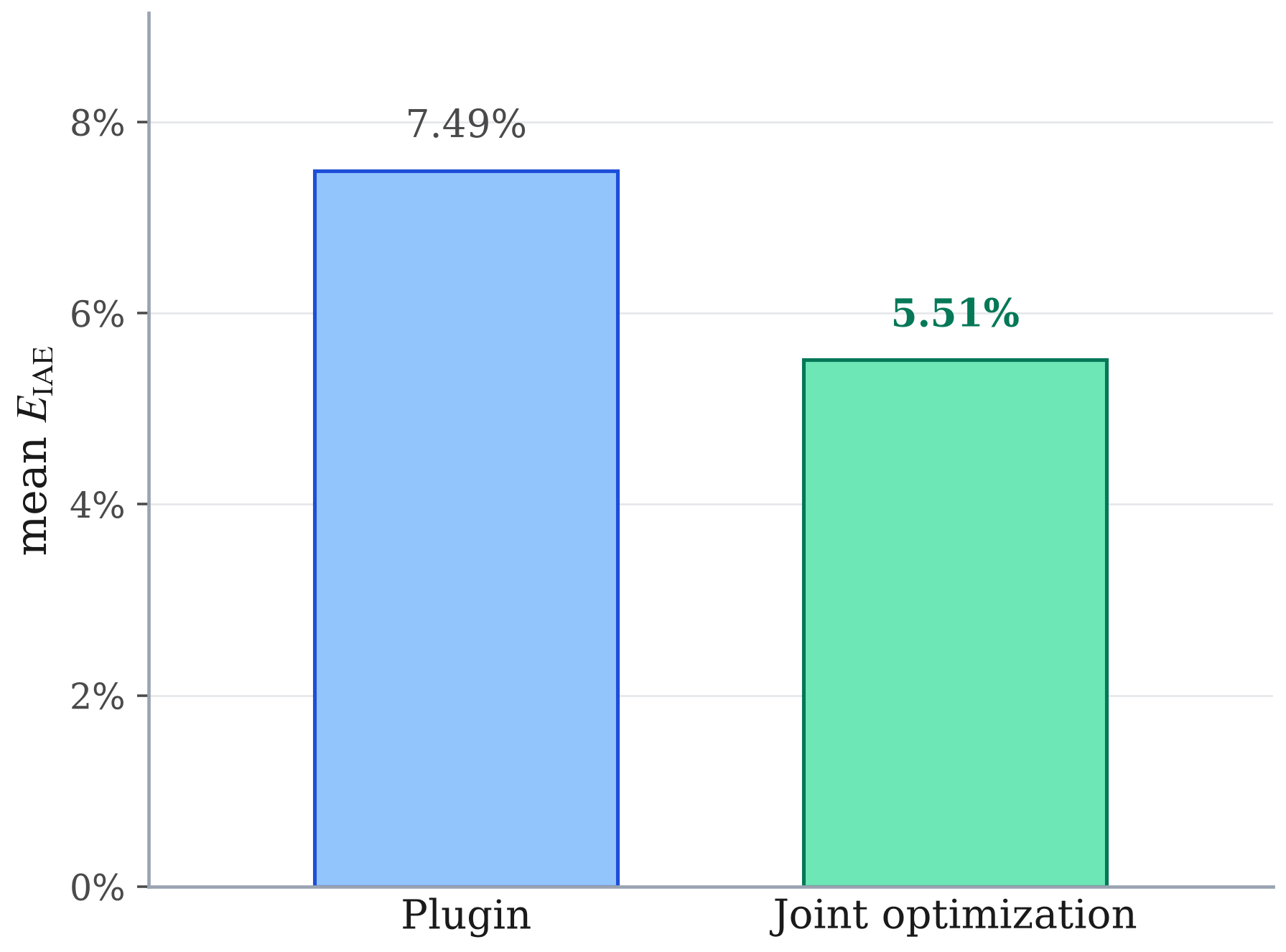}
        \caption{Plugin versus joint optimization.}
        \label{fig:app-live-plugin-joint}
    \end{subfigure}
    \caption{Importance of complementary architectural
    and optimization choices for occupancy prediction.}
    \label{fig:app-live-occupancy-ablations}
\end{figure}

\paragraph{Complementary Architectural and Optimization Innovations.}
The effectiveness of our method also depends on several
complementary design choices. As shown in
Figure~\ref{fig:app-live-no-nn}, removing the neural encoder
and relying on class lookup alone increases occupancy mean
$E_{\mathrm{IAE}}$ from $5.51\%$ to $8.30\%$, which is worse
than the strongest baseline ($6.39\%$).

The choice of neural architecture itself also crucially matters:
replacing the GRU with an MLP or RNN increases mean
$E_{\mathrm{IAE}}$ to $6.10\%$ and $6.11\%$, respectively
(Figure~\ref{fig:app-live-encoder}).
Furthermore, independently fitting joining and exiting
components and composing their predictions gives $7.49\%$
mean $E_{\mathrm{IAE}}$, whereas joint optimization
reduces it to $5.51\%$
(Figure~\ref{fig:app-live-plugin-joint}).

These results establish that the improvement cannot be
attributed to choosing a parametric family alone.
The neural encoder, its architecture, and joint optimization
of the composed occupancy trajectory are all critical
parts of the complete methodology, and hence play a part in the novelty of the approach.

Finally, our extensions to online prediction and session-union occupancy further demonstrate that the combination of structured curve selection, neural coordinate prediction, joint optimization, and behavioral conditioning is effective across distinct prediction settings, beyond conventional parametric curve fitting.

\subsection{On the Well-Posedness of Cross-Audience Transfer Without Target-Audience Covariates.}
\label{app:cross-audience-wellposed}

\begin{figure*}[t]
    \centering
    \includegraphics[width=\textwidth]{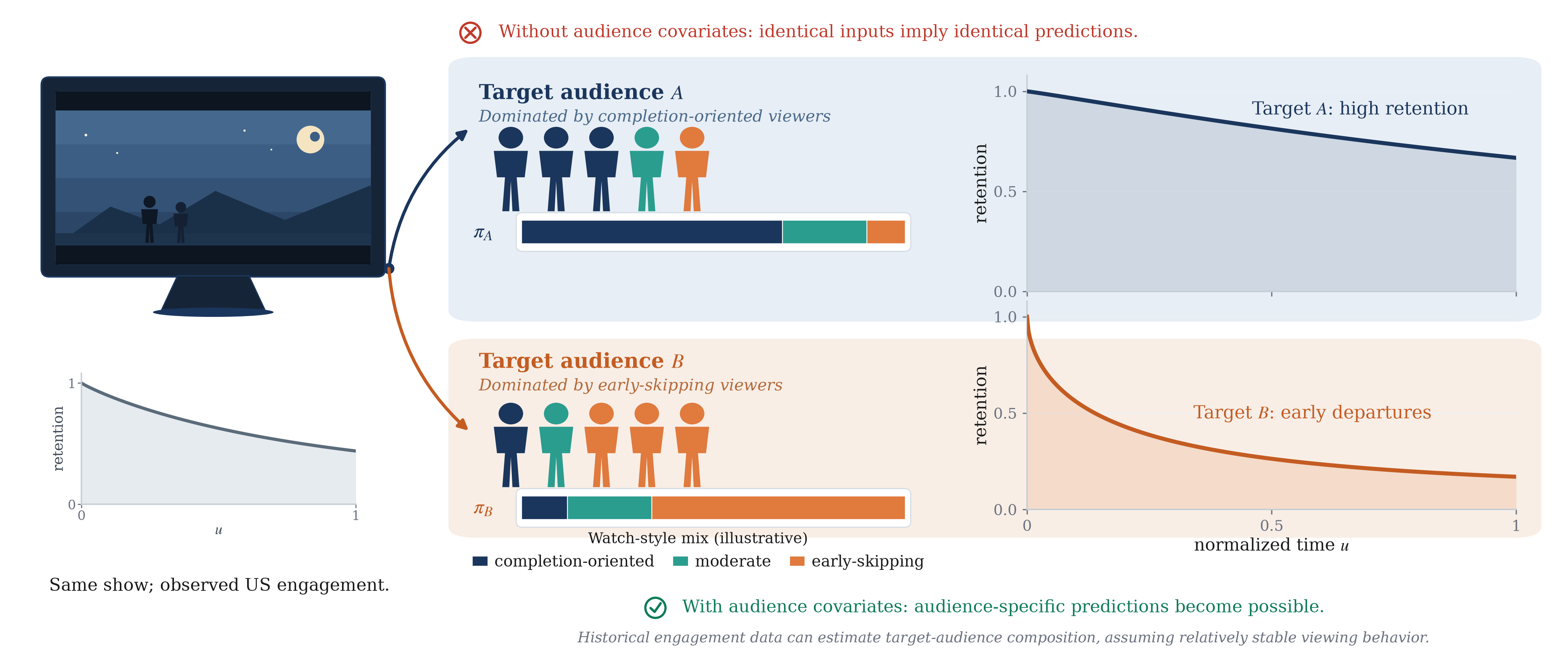}
\caption{Cross-audience transfer with and without target-audience covariates. Behavioral composition enables distinct predictions for different audiences. All data are illustrative.}
    \label{fig:app-cross-audience-wellposed}
\end{figure*}

Consider a video $v$ whose engagement trajectory is observed under
a source audience $S$. Suppose we wish to predict its engagement
under two distinct target audiences $A$ and $B$, whose viewing
behaviors differ. Without target-audience covariates, a deterministic
predictor receives identical inputs for both audiences and must
therefore produce identical predictions:
\[
\widehat O_{v,A}(u)
= f(O_{v,S})(u)
= \widehat O_{v,B}(u).
\]
However, the actual trajectories may differ,
$O_{v,A}(u) \neq O_{v,B}(u)$, as illustrated in
Figure~\ref{fig:app-cross-audience-wellposed}. Thus, the source
engagement trajectory alone does not uniquely determine the
engagement trajectory of an arbitrary target audience.

Our cross-audience transfer formulation addresses this ambiguity
by conditioning on target-audience behavioral composition.
Let $\pi_A$ and $\pi_B$ denote the proportions of viewers belonging
to different watch-style classes in audiences $A$ and $B$.
The resulting predictions are
\[
\widehat O_{v,A}(u) = f(O_{v,S},\pi_A)(u),
\qquad
\widehat O_{v,B}(u) = f(O_{v,S},\pi_B)(u).
\]
Since $\pi_A$ and $\pi_B$ may differ, the predictor can distinguish
the two audiences and produce audience-specific engagement trajectories.

Such behavioral information is practically available on established
streaming platforms, which accumulate viewing statistics from
previously released content. For example, a platform may wish to
predict the engagement of a newly produced show in Canada using
its observed engagement in the United States, together with
historical watch-style statistics for its Canadian audience.
This assumes that the behavioral composition of an established
audience remains relatively stable across previously released
and new content.

Importantly, our formulation does not assume that the target audience
is entirely unobserved; rather, its behavioral composition is
available while the target engagement trajectory is withheld.
Moreover, our target-audience information-budget experiments
(Appendix~C, Figure~\ref{fig:app-kuairec-information}) show that
estimating watch-style proportions using only $250$ target-audience
watches per video achieves $1.97\%$ mean $E_{\mathrm{IAE}}$,
close to the $1.90\%$ obtained with full audience proportions.
These results demonstrate that accurate transfer does not require
complete knowledge of the target audience's behavioral composition.

\end{document}